%% file: main.tex
\pdfoutput=1
\documentclass[10pt,letterpaper]{article}
\ifdefined\pdfminorversion\pdfminorversion=7\fi
\usepackage[T1]{fontenc}
\usepackage{times}
\usepackage[letterpaper,hmargin=0.875in,vmargin=1in,columnsep=0.25in]{geometry}
\usepackage{microtype}
\usepackage{graphicx}
\usepackage{booktabs}
\usepackage{xcolor}
\usepackage{natbib}
\usepackage{algorithm}
\usepackage{algorithmic}
\usepackage{caption}
\usepackage{amsmath,amssymb,mathtools,amsthm}
\usepackage{array}
\usepackage{url}
\usepackage[unicode,hyperfootnotes=false,bookmarksnumbered=true]{hyperref}
\ifdefined\pdftrailerid\pdftrailerid{}\fi
\ifdefined\pdfinfoomitdate\pdfinfoomitdate=1\fi
\ifdefined\pdfsuppressptexinfo\pdfsuppressptexinfo=15\fi
\setcitestyle{authoryear,round,citesep={;},aysep={,},yysep={;}}
\makeatletter
\renewcommand{\section}{\@startsection{section}{1}{\z@}{-9pt plus 2pt minus 1pt}{2pt}{\large\bfseries\raggedright}}
\renewcommand{\subsection}{\@startsection{subsection}{2}{\z@}{-7pt plus 1pt minus 1pt}{1.5pt}{\normalsize\bfseries\raggedright}}
\renewcommand{\paragraph}{\@startsection{paragraph}{4}{\z@}{1.5ex plus .3ex minus .2ex}{-.8em}{\normalsize\bfseries}}
\makeatother
\renewenvironment{abstract}{\par\centerline{\large\bfseries Abstract}\nobreak\smallskip\noindent\ignorespaces}{\par\medskip}
\newtheorem{theorem}{Theorem}[section]
\newtheorem{lemma}[theorem]{Lemma}
\newtheorem{proposition}[theorem]{Proposition}
\newtheorem{corollary}[theorem]{Corollary}
\theoremstyle{definition}

\newcommand{\E}{\mathbb E}
\newcommand{\OPT}{\mathrm{OPT}}

\newcommand{\ind}{\mathbf{1}}
\newcommand{\stage}[2]{\par\noindent\hangindent=1.7em\hangafter=1\makebox[1.7em][l]{\textbf{#1.}}#2\par}

\definecolor{navy}{HTML}{193C59}
\definecolor{pine}{HTML}{006760}
\ifdefined\pdfgentounicode
\input{glyphtounicode}
\pdfglyphtounicode{parenleftbig}{0028}
\pdfglyphtounicode{parenleftBig}{0028}
\pdfglyphtounicode{parenleftbigg}{0028}
\pdfglyphtounicode{parenleftBigg}{0028}
\pdfglyphtounicode{parenrightbig}{0029}
\pdfglyphtounicode{parenrightBig}{0029}
\pdfglyphtounicode{parenrightbigg}{0029}
\pdfglyphtounicode{parenrightBigg}{0029}
\pdfglyphtounicode{bracketleftbig}{005B}
\pdfglyphtounicode{bracketleftBig}{005B}
\pdfglyphtounicode{bracketleftbigg}{005B}
\pdfglyphtounicode{bracketleftBigg}{005B}
\pdfglyphtounicode{bracketrightbig}{005D}
\pdfglyphtounicode{bracketrightBig}{005D}
\pdfglyphtounicode{bracketrightbigg}{005D}
\pdfglyphtounicode{bracketrightBigg}{005D}
\pdfglyphtounicode{floorleftbig}{230A}
\pdfglyphtounicode{floorleftBig}{230A}
\pdfglyphtounicode{floorleftbigg}{230A}
\pdfglyphtounicode{floorleftBigg}{230A}
\pdfglyphtounicode{floorrightbig}{230B}
\pdfglyphtounicode{floorrightBig}{230B}
\pdfglyphtounicode{floorrightbigg}{230B}
\pdfglyphtounicode{floorrightBigg}{230B}
\pdfglyphtounicode{ceilingleftbig}{2308}
\pdfglyphtounicode{ceilingleftBig}{2308}
\pdfglyphtounicode{ceilingleftbigg}{2308}
\pdfglyphtounicode{ceilingleftBigg}{2308}
\pdfglyphtounicode{ceilingrightbig}{2309}
\pdfglyphtounicode{ceilingrightBig}{2309}
\pdfglyphtounicode{ceilingrightbigg}{2309}
\pdfglyphtounicode{ceilingrightBigg}{2309}
\pdfglyphtounicode{braceleftbig}{007B}
\pdfglyphtounicode{braceleftBig}{007B}
\pdfglyphtounicode{braceleftbigg}{007B}
\pdfglyphtounicode{braceleftBigg}{007B}
\pdfglyphtounicode{bracerightbig}{007D}
\pdfglyphtounicode{bracerightBig}{007D}
\pdfglyphtounicode{bracerightbigg}{007D}
\pdfglyphtounicode{bracerightBigg}{007D}
\pdfglyphtounicode{slashbig}{002F}
\pdfglyphtounicode{slashBig}{002F}
\pdfglyphtounicode{slashbigg}{002F}
\pdfglyphtounicode{slashBigg}{002F}
\pdfglyphtounicode{backslashbig}{005C}
\pdfglyphtounicode{backslashBig}{005C}
\pdfglyphtounicode{backslashbigg}{005C}
\pdfglyphtounicode{backslashBigg}{005C}
\pdfglyphtounicode{angbracketleftbig}{27E8}
\pdfglyphtounicode{angbracketleftBig}{27E8}
\pdfglyphtounicode{angbracketleftbigg}{27E8}
\pdfglyphtounicode{angbracketleftBigg}{27E8}
\pdfglyphtounicode{angbracketrightbig}{27E9}
\pdfglyphtounicode{angbracketrightBig}{27E9}
\pdfglyphtounicode{angbracketrightbigg}{27E9}
\pdfglyphtounicode{angbracketrightBigg}{27E9}
\pdfglyphtounicode{hatwide}{0302}
\pdfglyphtounicode{integraldisplay}{222B}
\pdfglyphtounicode{vextendsingle}{007C}
\pdfglyphtounicode{radical}{221A}
\fi

\title{How Feedback Granularity Shapes Sample Thresholds for Average Precision}
\input{authors.tex}
\author{\AuthorNames}
\date{}
\hypersetup{pdftitle={How Feedback Granularity Shapes Sample Thresholds for Average Precision},pdfauthor={\AuthorNames},pdfsubject={Research preprint},pdfkeywords={learning to rank, average precision, minimax sample complexity, random hypergraphs},colorlinks=true,linkcolor=navy,citecolor=pine,urlcolor=navy}
\begin{document}
\twocolumn[
\begin{center}
{\small\sffamily\color{pine}\textbf{PREPRINT}\par}
\smallskip
{\fontsize{17}{20}\selectfont\bfseries How Feedback Granularity Shapes Sample Thresholds\\for Average Precision\par}
\medskip
{\large\bfseries\AuthorLine\par}
\smallskip
{\normalsize\AffiliationLines\par}
\smallskip
\ContactLine
\end{center}
\medskip
]
\begin{abstract}
Two policies can log the same number of positives on average yet reveal different numbers of pairs.
We learn one ranking of \(n\) items from \(m\) independent records and evaluate average precision (AP) on a new record.
Each training record reveals \(R\ge2\) of its \(p\) positives uniformly at random, with \(R\) drawn independently.
With equal marginals and \(m=\lfloor cn\rfloor\) for fixed \(p,c\), the minimax ratio of expected AP to optimal population AP tends to \(b=2/(p+1)\).
The mean pair count per report governs how fast the excess over \(b\) vanishes. Its zero-sample rate is \(1/\log n\).
Both polynomial-time and unrestricted learners can beat this rate exactly when \(c>c_*=1/\E[R(R-1)]\).
The optimal excess then has order \(\log\log\log n/\log\log n\), while our deterministic polynomial-time algorithm guarantees \(\Omega((\log n)^{-1/3})\).
Under equal marginals, unrestricted learners can sustain a constant excess exactly when \(m=\Omega(n\log n)\).
For \(m=\lfloor cn\rfloor\), let \(d\) bound relative marginal deviations from \(p/n\).
When \(c,d>0\) are fixed, counting one uniformly sampled positive per record attains the optimal excess rate \(1/\log\log n\) over \(b/(1+d)\).
For fixed \(c>c_*\), one unrestricted learner attains the optimal rate without knowing \(d\). As \(d\) shrinks, the rate grows as \(\log(1/d)/\log\log n\) up to the balanced rate.
We also prove the conjecture of \citet{ramaswamy2013} that exact AP decoding is NP-hard, even for a known uniform distribution over distinct \(p\)-sets with equal item frequencies.
\end{abstract}

\section{Introduction}

A library ranks \(n\) books for its next visitor. Each visitor marks four books. Should the library record a uniform triple or flip a fresh fair coin to record a uniform pair or all four?

Average precision (AP) is the mean precision at the four marked ranks. Its expectation depends only on item and pair probabilities \citep{ramaswamy2013}.

\begin{figure}[t]
\centering
\includegraphics[width=\columnwidth]{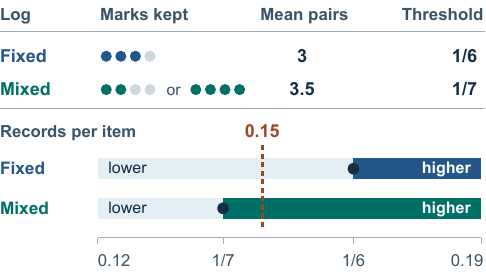}
\caption{Both logs store three marks on average. With four positives and equal marginals, \(0.15\) records per item exceeds the threshold for the mixture alone. The bars show the rate of excess over \(2/5\). At each threshold the lower rate still applies.}
\label{fig:thresholds}
\end{figure}

\paragraph{Same expected storage, different thresholds}
Both policies store three marks on average. If we draw one reported pair uniformly, each original pair has probability \(1/6\) either way. The learner sees the full report. A triple reveals three pairs and the mixture one or six, averaging \(3.5\).

Assume equal popularity and arbitrary dependence. An oracle knows the distribution but must rank before the next visit. Finding its best order is NP-hard (Proposition~\ref{prop:decode}). How much of its expected AP can we attain?

At \(0.15\) visits per book, only the mixture crosses its threshold (Figure~\ref{fig:thresholds}). Both minimax ratios tend to \(2/5\). With triples, even an unrestricted learner cannot beat the zero-sample rate. With the mixture, a polynomial-time learner can. As \(s\to\infty\) with \(s\) hidden groups of size \(s\), the mixture leads at \(0.15\) visits per book and triples at \(0.40\) (Appendix~\ref{app:equal}, Figure~\ref{fig:equal-reversal}).

\paragraph{Why pairs matter}
A size-\(r\) report contains a given book with probability \(r/n\) and links it to \(r-1\) others. At \(c\) visits per book, the branching mean \(c\E[R(R-1)]\) reaches one at \(1/7\) for the mixture and \(1/6\) for triples.

This mean governs a giant-component transition \citep{bjr,bl}. Why should it govern AP? If all sets of four books are equally likely, every ranking has the same expected AP even if a giant component forms. Disjoint blocks of four keep components small.

\paragraph{From pairs to a ranking}
AP weights each pair by the reciprocal of its later rank. A vanishing fraction of items near the top can thus account for a constant share of AP. Up to the threshold, a hidden partition limits the posterior pair weight a learner can place early. Above it, either the baseline suffices or many optimal prefixes contain dense groups. We give groups of different sizes separate rank intervals and study what counts reveal as imbalance shrinks.

\section{Observation Model and Results}\label{sec:experiment}

\paragraph{Records and reports}
Records are iid nonempty sets \(Y\subseteq[n]\) with \(S_Y=|Y|\le p\) for a fixed integer \(p\ge2\). A fixed rule independently reports a nonempty subset \(Z\subseteq Y\) for each record. Write \(Y_i,Z_i\) for membership indicators. Only \(Z\) is observed.

For \(S_Y=p\), draw \(R\) independently of \(Y\) from a fixed distribution \(\nu\) on \(\{2,\ldots,p\}\) and report a uniform \(R\)-subset. This covers full reports and single pairs. The rule may differ for shorter records. A distribution \(\mathcal P\) is admissible if
\begin{equation}\label{eq:balance}
 x_i:=n\E[Y_i/S_Y]=n\E[Z_i/|Z|],\quad i\in[n].
\end{equation}
Averaged over records and reporting, a uniform item from \(Z\) has the same distribution as one from \(Y\). Sampling \(\min(R,S_Y)\) positives uniformly suffices. Pair probabilities can change.

\paragraph{One order for a fresh record}
A permutation \(\pi\) assigns rank \(r_i\) to item \(i\), starting at one. Its population average precision is
\begin{equation}\label{eq:ap}
 A(\pi)=\E_Y\left[\frac1{S_Y}\sum_i\frac{Y_i}{r_i}
                       \sum_{j:r_j\le r_i}Y_j\right].
\end{equation}
The oracle knows \(\mathcal P\) and attains \(\OPT=\max_\pi A(\pi)\) with one order chosen before seeing \(Y\). For \(0\le d\le D_*\) with fixed \(D_*<\infty\), let \(\mathcal C_d\) comprise the admissible laws satisfying \(\max_i|x_i-1|\le d\). The minimax ratio is
\begin{equation}\label{eq:minimax}
 V_d(n,m)=\sup_{\mathcal L}\inf_{\mathcal P\in\mathcal C_d}
                  \frac{\E A(\widehat\pi_{\mathcal L})}{\OPT}.
\end{equation}
Fix the learner before choosing \(\mathcal P\), which may vary with \(n\). The learner may use up to \(m\) reports, random bits and unlimited computation. We average over training, reporting and learner randomness. At \emph{balance} (\(d=0\)), \(x_i=1\) for all \(i\), equivalently \(\Pr(i\in Y)=p/n\) if \(S_Y=p\) almost surely.

\paragraph{Scales}
Set \(b=2/(p+1)\), \(\mu=\E[R(R-1)]\) and \(c_*=1/\mu\). Use \(L=\lceil\log_2(2n)\rceil\), \(\ell=\lceil\log_2(2L)\rceil\), \(u=\lfloor\log_2\ell\rfloor\), \(\gamma_n=u/\ell\) and \(\eta=1/\lceil L^{1/3}\rceil\). Results hold for large \(n\) both on \(\mathcal C_d\) and with \(S_Y=p\) almost surely. Unless noted, constants may depend on \(p,\nu,c,D_*\) uniformly over \(d\) and laws. In \(O_p,\Theta_p\), bounds are deterministic and constants depend only on \(p\).

\begin{theorem}[Balanced sample threshold]\label{thm:stat}
For \(d=0\),
\[
 V_0(n,m)-b=
 \begin{cases}
  \Theta_p(1/L),&0\le m\le\lfloor c_*n\rfloor,\\
  \Theta(\gamma_n),&m=\lfloor cn\rfloor,\ c>c_* .
 \end{cases}
\]
The first line holds uniformly in \(m\), including equality at the endpoint. The second holds for every fixed \(c>c_*\).
\end{theorem}

\begin{corollary}[Right of the endpoint]\label{cor:window}
For every \(m\ge0\),
\[
 V_0(n,m)-b\le C_p/L+C'_p(m\mu/n-1)_+ .
\]
Thus a relative overshoot of \(O(1/L)\) still leaves excess of order \(1/L\).
\end{corollary}

\paragraph{Two sample scales}
Crossing \(c_*\) changes how fast the excess vanishes. At balance, unrestricted learners keep it bounded away from zero if and only if \(m=\Omega(n\log n)\) (Proposition~\ref{prop:gain}).

For \(S_Y=p\), all rules reach \(c_*\) at \(c_* \E[\binom R2]=1/2\) expected pairs per item. For \(p>2\) and fixed \(\E R\), mixing lengths \(2\) and \(p\) minimizes \(c_*\) (Appendix~\ref{app:finite}).

\begin{theorem}[Uniform marginal dependence]\label{thm:robust}
Let
\[
 g_d=1+\min\{u,\log_2^+(1/d)\},\qquad g_0=1+u ,
\]
where \(\log_2^+ z=\max(0,\log_2 z)\). For fixed \(c>c_*\),
\[
 V_d(n,\lfloor cn\rfloor)=\frac b{1+d}+\Theta(g_d/\ell)
\]
uniformly over \(0\le d\le D_*\). One learner attains the lower bound without knowing \(d\).
\end{theorem}

For \(d=2^{-\sqrt u}\), the excess has order \(\sqrt u/\ell\), between \(1/\ell\) at fixed \(d>0\) and \(u/\ell\) at balance.

\begin{corollary}[Fixed imbalance]\label{cor:fixed}
For fixed \(d>0\), with constants allowed to depend on \(d\), the excess over \(b/(1+d)\) has order \(1/L\) at zero samples and \(1/\ell\) at \(\lfloor cn\rfloor\) for \emph{every} fixed \(c>0\). This also holds if the two-sided bound is replaced by \(x_i\le1+d\). In the latter budget regime, observing one uniform positive per record suffices.
\end{corollary}

\begin{theorem}[Polynomial time]\label{thm:poly}
For every fixed \(c>c_*\), one deterministic learner given at most \(\lfloor cn\rfloor\) reports guarantees
\[
 \frac{\E A(\widehat\pi)}{\OPT}\ge\frac b{1+d}+\Omega(\eta)
\]
uniformly for \(0\le d\le D_*\). It runs in worst-case polynomial bit time without knowing \(d\).
\end{theorem}

\paragraph{What the polynomial guarantee matches}
Under equal marginals, \(\eta=o(\gamma_n)\). The rate guarantees differ, yet both models attain \(b+a_n\) for exactly the same fixed multipliers \(c>c_*\) whenever \(a_n>0\), \(1/L=o(a_n)\) and \(a_n=o(\eta)\) (Theorems~\ref{thm:stat} and~\ref{thm:poly}). The algorithm extracts all random bits from reports counted against its budget. Section~\ref{sec:limits} discusses the cost.

\section{From Pair Probabilities to Rankings}\label{sec:related}

\paragraph{Average precision and limited feedback}
\citet{wang} condition on the positive count. We use the AP expansion of \citet[Section~6]{ramaswamy2013}. For \(i\ne j\), define population and report weights
\begin{align}
 w_{ij}&=\frac{n}{p-1}\E[Y_iY_j/S_Y],&
 v_{ij}&=\frac{n\Pr(i,j\in Z)}{p(p-1)} . \label{eq:weights}
\end{align}
Set both diagonals to zero. Write \(T_x=\sum_i x_i/r_i\) and \(P_w=\sum_{i<j}w_{ij}/\max(r_i,r_j)\), and define \(P_v\) analogously. Each pair contributes once at its later rank, so
\begin{equation}\label{eq:pair}
 T_x\le U:=T_x+(p-1)P_v\le nA=T_x+(p-1)P_w .
\end{equation}
We have \(v\le w\) since \(Z\subseteq Y\) and \(S_Y\le p\). If \(S_Y=p\) almost surely, \(v=\mu w/[p(p-1)]\). With shorter records, proportionality can fail but we can still estimate \(U\).

Under equal marginals, only \(P_w\) in \(nA\) depends on the ranking. Can we optimize it efficiently given the pair weights?

\begin{proposition}[Exact AP decoding]\label{prop:decode}
Fix \(p\ge2\). Let the population be uniform on an explicit list of distinct \(p\)-sets with equal item frequencies. Given the list and a rational \(\tau\), deciding whether \(\OPT\ge\tau\) is NP-complete.
\end{proposition}

Appendix~\ref{app:decode} proves the conjecture of \citet{ramaswamy2013}. Exact decoding is hard even without sampling error. Yet at balance, polynomial time suffices to beat the zero-sample rate above \(c_*\). The optimal polynomial-time rate remains open.

Ranking by estimated individual utilities can be suboptimal \citep{calauzenes2020}. With our passive reports, counts alone attain the optimal excess rate for fixed \(c,d>0\). In online ranking, top-one feedback can force linear AP regret \citep[Theorem~13]{topk}.

\paragraph{Branching and recovery}
The factor \(r(r-1)\) arises in random hypergraphs \citep{karo}. The mixture criterion follows from \citet{bjr} for constant kernels. \citet{bl} study layers including uniform cliques, and \citet{lemaire} gives compound Poisson approximations and near-critical progeny bounds.

Our lower bound uses small components as in graph alignment \citep{gan} and block recovery \citep{chin}. A vanishing fraction of items can still carry a constant share of AP. For \(p=2\), place \(k=\lfloor n^\delta\rfloor\) disjoint unit-weight pairs first, with partners adjacent. Then \(P_w\ge H_k/2=\Theta(\log n)\) for fixed \(0<\delta<1\). We bound posterior pair weight after the learner chooses the order.

\paragraph{From a cut to a ranking}
Sampling can certify many densities at once \citep{mcg15,hy26}. One report can supply several edges, so we track which reports generate each set. Local walks \citep{oveis2012,kwok2012} and spectral profile relaxations \citep{rst} target a volume. Our rounding draws on buffered orthogonal separators \citep{mr}. Different targets can yield the same size. Section~\ref{sec:algorithm} recovers enough distinct sizes for AP.

\section{Why the Threshold Governs AP}\label{sec:statproof}

If one item ranks first, moving its partner from rank 20 to rank 2 multiplies their pair contribution by ten. Even a few high-weight pairs can matter near the top.

\subsection{What the Oracle Gains from Pairs}

How much pair weight does a prefix \(B\) keep inside? For \(a=w,v\), let \(e_a(B)\) sum the weights \(a_{ij}\) over unordered pairs in \(B\). Write \(a_v(B)=2e_v(B)/|B|\) for nonempty \(B\). Define
\[
 X(B)=\sum_{i\in B}x_i,\qquad F(B)=X(B)-2e_w(B).
\]
The deficit \(F(B)\) counts crossing \(w\)-weight and missing row mass \(\sum_{i\in B}(x_i-\sum_j w_{ij})\) from short records. Fix an optimal order \(\pi_*\) with prefixes \(S_k\) before sampling. A pair completed at rank \(r\) belongs to every prefix from \(r\) on. Telescoping \(1/r\) gives
\begin{align}
 J_x&:=T_x(\pi_*)/2-P_w(\pi_*)\nonumber\\
    &=\frac{F([n])}{2n}+
              \sum_{k<n}\frac{F(S_k)}{2k(k+1)}. \tag{M1}\label{eq:def}
\end{align}
Write \(H_k=\sum_{j=1}^k1/j\), \(H=H_n\) and \(M=1+d\). A uniform order has mean diagonal score \(H\). Since \(2/\max(r_i,r_j)\le 1/r_i+1/r_j\) and \(\sum_j w_{ij}\le x_i\), we get \(P_w\le T_x/2\) and \(H\le n\OPT\le MH/b\). Using \(n\OPT=T_x(\pi_*)/b-(p-1)J_x\), \(T_x(\pi_*)\le MH\) and \(nA\ge U\) gives
\begin{align}
 &n\OPT\left(\frac{\E A(\widehat\pi)}{\OPT}-\frac bM\right)\nonumber\\
 &\qquad\ge \E U(\widehat\pi)-H+\frac{b(p-1)}M J_x .
 \tag{M2}\label{eq:gain}
\end{align}
At balance \(T_x=H\) for every order. With \(J=J_x\) and \(P_*=P_w(\pi_*)\), the true pair score gives the identity
\begin{equation*}
 \frac{\E A(\widehat\pi)}{\OPT}-b
 =\frac{(p-1)(\E P_w(\widehat\pi)+bJ)}{H+(p-1)P_*}.
 \tag{M3}\label{eq:balanced}
\end{equation*}

Equation~\eqref{eq:gain} gives two ways to beat the baseline. A large deficit lowers the oracle score, so even a uniform ranking can suffice. A small deficit means that the oracle keeps much of the pair weight inside its prefixes. Can the learner find those pairs?

\subsection{How the Reports Hide Useful Pairs}

At balance \(J\ge1/4\) from the first prefix, so any fixed order achieves excess \(\Omega(1/L)\). To show this is sharp up to the threshold, we hide the pairs that let the oracle approach its upper bound.

Hide a uniform partition with public sizes \(h_j=2p+j^{12}\), adding the remainder to the last group. Each record picks group \(j\) with probability \(h_j/n\), then a uniform \(p\)-set there. Within a group of size \(h\), \(w_{ij}=1/(h-1)\) for \(i\ne j\). Listing groups by increasing size shows that \(J=O_p(1)\), hence \(n\OPT=H/b-O_p(1)\).

Each item--report component lies in one group. Can a tree's shape reveal which? For \(k\) items and \(\alpha_r\) reports of size \(r\), \(\sum_r(r-1)\alpha_r=k-1\). In a size-\(h\) group, its factor in the likelihood of the full report sequence is proportional to
\[
 h^{-(k-1)}\prod_r\prod_{i=1}^{r-1}(1-i/h)^{-\alpha_r}.
\]
A path of two binary reports and a single triple both span three items, yet their likelihoods can differ. What matters is that swapping equal-size trees cancels the leading powers of \(h\). Each product lies in \([1,e^p]\) since \(h\ge2p\) and \(k\le h\), so one swap changes the likelihood by at most a constant factor.

Condition on the reports, the learner's coins, all nontree group labels and the counts \(c_{jk}\) of size-\(k\) trees in group \(j\). This fixes the ranking while leaving tree assignments random. Write \(N_k=\sum_jc_{jk}\) and \(f_{jk}=kc_{jk}/h_j\). Retain items in trees of size \(k\le M_j=\lfloor h_j^{1/5}\rfloor\). A swap can change retention, so its indicator stays inside the expectation. For a later item \(i\) in a size-\(k\) tree and an earlier item \(a\) in another component, the conditional expectation of \(\ind_{\{i\text{ retained}\}}w_{ai}\) is at most
\[
                \frac{O_p(1)}{kN_k}\max_{j:M_j\ge k}f_{jk}.
\]
Fix \(a\)'s group and exclude its slot if its tree also has size \(k\). Average over swaps with the remaining size-\(k\) trees. Putting \(i\) early increases \(1/r_i\) but leaves fewer than \(r_i\) choices of \(a\). Summing over these choices offsets \(1/r_i\), and summing over \(kN_k\) possible later items cancels the other denominator.

To bound \(f_{jk}\), compare exploration up to \(M_j\) with a branching process whose offspring count is
\begin{equation*}
 D_z=\sum_{r=2}^p(r-1)N_r,\quad
 N_r\sim\mathrm{Pois}(zr\nu_r).
 \tag{M4}\label{eq:children}
\end{equation*}
The \(N_r\) here are independent. At \(z=m/n\), the mean \(z\mu\) reaches one at the threshold. Up to and including equality, total progeny exceeds \(K\) with probability \(O(K^{-1/2})\). Through \(M_j\), the expected absolute errors between \(f_{jk}\) and the progeny probabilities sum to \(O_p(h_j^{-1/10})\). The choice \(h_j\asymp_p j^{12}\) makes these errors summable across groups, giving
\(\E\sum_k\max_{j:M_j\ge k}f_{jk}=O_p(1)\).
The within-tree and discarded terms also cost \(O_p(1)\). Thus \(\E P_w(\widehat\pi)=O_p(1)\), which gives the upper bound via \eqref{eq:balanced}.

Just above the threshold, the tail bound includes an extra \(O((z\mu-1)_+)\) term. Appendix~\ref{app:endpoint} splits each prefix into retained and discarded items to charge this error once against \(H\) across all groups, proving Corollary~\ref{cor:window}.

\subsection{How Extra Edges Reveal Population Weight}

Above the threshold, new reports often link items that earlier reports have already connected within a low-deficit prefix. These links can accumulate even without a giant component.

Use \(m^{(1)}=\lfloor c_1n\rfloor\) reports in batch 1 with \(c_*<c_1<c\), reserving independent batches for testing, counts, validation and random bits. At balance, fix a \(t\)-item oracle prefix \(B\) before sampling with \(F(B)\le\epsilon t\) for sufficiently small fixed \(\epsilon>0\). For \(j=|Y\cap B|\),
\begin{align*}
 (p-1)F(B)&=n\E[j(p-j)/S_Y],\\
 n\Pr(j=p)&\ge t-(p-1)F(B).
\end{align*}
Thus many full records lie inside \(B\). For analysis alone, retain their batch-1 reports and turn each size-\(r\) report into a star. Removing a spanning forest leaves the \emph{surplus}
\[
 \mathcal B=\sum_r(r-1)X_r-t+|\mathcal C|,
\]
where \(X_r\) counts retained size-\(r\) reports and \(\mathcal C\) contains all components on \(B\), including isolates.

At fixed edge count, smaller components help because each component contributes one to the sum of reciprocal sizes over roots. A root appears in a retained size-\(r\) report with probability at most \(r\nu_r/n\) per trial. Under Poisson sampling, padding each exploration step with independent Poisson increments bounds component sizes from above by the comparison tree in \eqref{eq:children} at \(z=c_1\). For its total progeny \(T\), this gives \(\E|\mathcal C|\ge t\E[1/T]\), taking \(1/\infty=0\).

Let \(Q<1\) be the extinction probability and \(A_0(y)=\sum_r r\nu_r(y^{r-1}-1)\). At zero deficit the generating function bounds expected surplus per item from below by
\begin{align*}
 \zeta&=c_1(\E R-1)-1+\E[1/T]\\
      &=\int_Q^1 [\log y-c_1A_0(y)]\,dy>0 .
\end{align*}
Between the fixed points, \(\exp(c_1A_0(y))<y\). The margin remains positive under small deficits, marginal perturbations and the return to a fixed sample size (Appendix~\ref{app:inputs}).

To connect surplus to a fresh record, expose one report at a time. A retained \(r\)-report meeting \(j'\) old components adds \(r-j'\) surplus edges. At least that many pairs already share a component. Drop the retention condition for an upper bound and use independence of the next report. Since mergers only increase internal weight,
\[
 \zeta t/2\le\E\mathcal B
    \le c_1p(p-1)\E\sum_{C\in\mathcal C}e_v(C).
\]
The sum is at most \(t\) for small perturbations. Thus with constant probability, disjoint components of constant visible density cover a constant fraction of \(B\). They remain connected in the observed graph even when other reports merge them.

The tree formulas of \citet[Lemma 3]{dep} give the reciprocal-progeny identity. Related surplus bounds cover uniform hypergraphs and random intersections \citep{bbr,vr}. For binary reports see \citet[Lemma A.5]{hy26} and \citet{hu}. Here one report can supply several dependent edges, and we need to bound future pair weight.

\section{What Item Frequencies Reveal}\label{sec:marginals}

Unequal marginals make item counts informative, but can also hide which pairs matter. Together these effects explain Theorem~\ref{thm:robust}.

\subsection{How to Hide the Most Valuable Groups}

Seeing a group repeatedly might suggest ranking its items first. We show why this can fail even with full records and known groups. Ordinary groups recur intact, but their lower item weights offset the gain from pairs.

Among \(s=\lfloor n/(p\ell^2)\rfloor\) public groups of size \(p\), choose \(q\) special groups uniformly in secret. Special and ordinary groups appear intact with probabilities \(pM/n\) and \(pf/n\), respectively. Other records of ordinary items span groups.

\begin{figure}[t]
\centering
\includegraphics[width=\columnwidth]{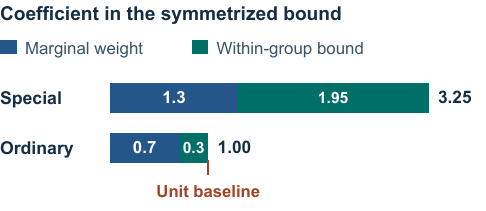}
\caption{How the upper bound hides useful groups. For \(p=4\), \(d=0.3\) and \(1/\ell\le0.2\), we have \(f=0.2\). In the symmetrized bound the pair coefficient \(1.5f\) exactly fills the marginal deficit of an ordinary item. The excess from special groups is hard to locate.}
\label{fig:margin}
\end{figure}

For ordinary items set
\[
 \begin{gathered}
 x_-=1-\min\{d,1-b\},\\
 f=\max\{1/\ell,\min\{2d/(p-1),b\}\}.
\end{gathered}
\]
Bound each pair's later reciprocal rank by the mean of the two reciprocals. For an ordinary item the diagonal and internal pairs then give coefficient \(x_-+(p-1)f/2\) on \(1/r_i\). It exceeds one only if \(f=1/\ell\), and then by \(O_p(1/\ell)\) (Figure~\ref{fig:margin}). Background items absorb the imbalance. Appendix~\ref{app:mask} bounds cross-group terms.

How much does a repeat reveal? Each intact record multiplies its group's likelihood weight by \(M/f\), adding \(h=\log_2(M/f)\asymp g_d\) bits.
Cross-group records rule out every group they touch. Among the \(E\) eligible groups, the posterior weight of a \(q\)-subset is proportional to the product of \((M/f)^{C_j}\) over its members, with \(C_j\) the intact count of group \(j\). This conditional Bernoulli law \citep{chen00,yu12} relates to fixed-support selection \citep{dr23}.

Even the most frequent group is unlikely to be special. Take \(q=\lfloor s\,2^{-(1+\varepsilon)hL/\ell}\rfloor\) for fixed \(0<\varepsilon<1\). Given the special subset, each count is binomial with bounded mean. A union bound gives \(\max_j C_j\le\lceil(1+\varepsilon/2)L/\ell\rceil\) with high probability \citep[cf.][]{ott}. With high probability \(E=\Omega(s)\) as well. Exchanging one group then bounds each inclusion probability by \(q2^{h\max_j C_j}/(E-q)=o(1/\ell)\).

The bound holds for every group, so even a data-dependent ranking cannot reliably identify special groups. When the lower cutoff applies, \(h\ge\log_2\ell\), so \(O_p(1/\ell)=o(h/\ell)\). Thus \(\E[nA]\le H[1+o(h/\ell)]\) under the prior. Placing special groups first gives \(n\OPT\ge MH/b-O(hL/\ell)\) for every assignment, bounding the excess by \(O(g_d/\ell)\).

\subsection{When Counts Suffice}

What can we learn without tracking pairs? Draw one uniform item per report in an independent batch. Item \(i\) has probability \(x_i/n\) by \eqref{eq:balance}. Under a uniform permutation of the weights, posterior means are nondecreasing in counts. A permutation argument adapted from \citet{hofri} and \citet{os15} justifies sorting by decreasing count for \(T_x\). Break positive ties by first appearance. Breaking unseen ties by index costs \(O(1)\) in expectation.

If fewer than \(n\exp(-\Theta(dL/\ell))\) items have \(x_i\ge1+3d/4\), even the best diagonal falls short of \(MH\) by \(\Omega(d^2L/\ell)\). Otherwise the likelihood ratio at counts of order \(L/\ell\) offsets their rarity and favors items of weight above \(1+d/2\). Lemma~\ref{lem:frequency} gives excess \(\Omega(d^2/\ell)\) for \(d\ge L^{-1/8}\), optimal in order for fixed \(c,d>0\).

\subsection{How Pairs Supply the Remaining Gain}\label{sec:unrestricted}

As \(d\) shrinks, counts guarantee less and the target gain grows. For fixed \(c>c_*\), pairs fill the gap. We limit reserved ranks to avoid losing up to \(2dH\) in diagonal score.

For small \(d\), take \(v_*=\min\{u,\lfloor\log_2(1/d)\rfloor\}\), with \(v_*=u\) at zero. Use \(R_*=\Theta(v_*L/\ell)\) scales \(t=2^{L-j}\), \(R_*<j\le2R_*\). A large relative deficit makes nearby prefixes contribute a constant to \eqref{eq:def}. Thus either \(J_x=\Omega(R_*)\) or, with constant probability, \(\Omega(R_*)\) scales have dense witnesses.

The search can succeed in two ways. Large sets can contribute a constant at each of many scales. Small sets from a single scale can fill a long prefix.

Enumerate connected sets in the batch-1 co-occurrence graph. By \eqref{eq:connected-count}, at most \(nC_L^h\) sets of size \(h\) appear in expectation. In batch 2 pad each report to \(p\) positions and draw two uniformly without replacement. A blank counts as a null trial. A given pair has probability \(2v_{ij}/n\), so an \(h\)-set \(C\) gets an internal hit with probability \(ha_v(C)/n\).

For \(h>L\), a threshold of \(\lceil\lambda_{\rm s}h\rceil\) hits with small fixed \(\lambda_{\rm s}>0\) controls false positives by a binomial tail. In increasing \(t\), seek disjoint passing sets of total size in \([\alpha t/4,t]\) with \(\alpha\) from \eqref{eq:weighted-witness}. Skip the scale if none exist. Place only new items of the union in \([2t,4t)\). On success each nonempty union contributes a constant over \([4t,8t)\), even with overlap.

These disjoint intervals cost \(O(d)\) in diagonal score per occupied scale. Only \(O(n2^{-R_*})\) ranks are reserved, so cyclic completions lose \(O(dH2^{-R_*})=o(1)\) elsewhere on average.

For small sets, a linear threshold gives weak control of false positives. The learners count batch-2 hits on different lists, with \(h_0=\lfloor\gamma L\rfloor\) for small fixed \(\gamma>0\).
\[
\begin{array}{@{}cc@{}}
\toprule
\text{Unrestricted \eqref{eq:small-hit-test}} & \text{Algorithm~\ref{alg:poly}, line 4}\\
\text{Co-occurrence graph} & \text{Union of stars}\\
2\le h\le L & 2\le h\le h_0\\
\midrule
k_h=\lceil\lambda_{\rm s}h\rceil+\lfloor L/(1024\ell)\rfloor &
 k_0=\lfloor L/(64\ell)\rfloor\\
\bottomrule
\end{array}
\]
Even dense sets may rarely reach \(k_h\), but one scale can supply many disjoint witnesses. Put \(\beta=2^{-\lceil v_*/2\rceil}\). Below density \(\beta\), each extra hit costs a likelihood factor \(O(2^{-v_*/2})\) relative to a dense witness. Even at the smallest scale \(t\ge n2^{-2R_*}\), low-density sets form only an \(o(1)\) fraction of the greedy packing at the witnessing size. Cyclic shifts give \(P_v=\Omega(\beta L)\), covering \(dH\) and the target gain for small \(d\).

Only the proof uses \(v_*\). The learner tries all admissible indices on batches 1 and 2. It adds the frequency order from batch \(a\) and all cyclic shifts of a fixed order to ensure \(\max U\ge H\). The search may examine exponentially many sets, yet it yields a polynomial list of rankings fixed before validation on batch~3.

To keep a hit at the first few ranks from dominating validation, cap reciprocal ranks using \(Q_i=\max\{r_i,\lceil L^3\rceil\}\). Score each raw report by
\[
 g(Z,\pi)=\sum_{i\in Z}\frac1{|Z|Q_i}
 +\frac1p\sum_{\{i,j\}\subseteq Z}\frac1{\max(Q_i,Q_j)} .
\]
Let \(\widehat U_3(\pi)\) be the batch-3 mean of \(ng(Z,\pi)\). Conditional on the list, its expectation equals \(U\) with \(r_i\) replaced by \(Q_i\), by \eqref{eq:balance} and \eqref{eq:weights}. Maximizing \(\widehat U_3\) costs \(O(\ell)\) in expectation relative to the best listed \(U\) (Lemma~\ref{lem:validation}). Since \(nA\ge U\) and \(\ell=o(R_*)\), \eqref{eq:gain} gives excess \(\Omega(R_*/H)=\Omega(g_d/\ell)\) for small \(d\) (Appendices~\ref{app:stat}--\ref{app:mask}).

\section{A Polynomial Search across Sizes}\label{sec:algorithm}

At balance, placing enough pair weight early lets us beat the zero-sample rate without exact decoding (Proposition~\ref{prop:decode}). Component summaries alone can lose this gain (Appendix~\ref{app:summary}). Algorithm~\ref{alg:poly} enumerates small sets and searches within large components.

\subsection{When Can We Trust a Dense Set?}

For \(d\ge L^{-1/8}\), the frequency gain \(\Omega(d^2/\ell)\) dominates \(\eta\). For smaller \(d\), when does a dense sample set carry substantial population weight?

Without access to the prefix, the learner builds a multigraph \(G\) from batch 1. Each nonsingleton report forms a star centered at its smallest index. Let \(m_G(B)\) count edges in \(B\) with multiplicity. A connected \(h\)-set needs at least \(h-1\) edges. Surplus edges signal density.

\begin{lemma}[Counting false witnesses]\label{lem:flag}
Fix \(D\ge1\), \(A'>0\) and \(\xi>0\). For \(d\le\bar d\) as in Appendix~\ref{app:inputs}, there exists \(\alpha>0\) such that in each fixed domain \(S\), the expected number of connected \(h\)-sets \(B\subseteq S\) with
\[
 \Delta(G[B])\le D,\quad m_G(B)\ge h-1+\xi h,\quad
 a_v(B)<\alpha
\]
is at most \(|S|2^{-A'h}\) for \(h\ge2\).
\end{lemma}

One report can supply both tree and surplus edges. For triples \(\{i,j,z_k\}\) centered at \(i\), reaching every leaf can require every report despite the repeated edge \(ij\).

To account for this dependence, the proof fixes the parent before reading each distinct report. Each report adds at most \(p-1\) surplus edges, so a linear surplus forces \(\Omega(h)\) reports to hit a second known item. At low density and bounded degree these hits are rare enough to offset the number of encodings (Appendix~\ref{app:inputs}).

We enumerate through size \(h_0\) with a cap of \(n^4\) sets. Overflow has probability \(o(1)\). For \(h>h_0\), sum Lemma~\ref{lem:flag} with \(S=[n]\) and \(A'>4/\gamma\). With high probability all qualifying sets have \(a_v\ge\alpha\), even those selected after seeing the graph.

\begin{algorithm}[t]
\caption{One ranking from \(\lfloor cn\rfloor\) reports, \(c>c_*\)}
\label{alg:poly}
\begin{algorithmic}[1]
\REQUIRE Reports, \(n,p\), budget, report-size distribution
\STATE Split reports into batches \(1,2,a,3\) and comparison pools (Appendix~\ref{app:inputs}).
\STATE List the batch-\(a\) frequency order and every cyclic shift of the index order.
\STATE In batch-1 graph \(G\), list all connected sets of sizes \(2,\ldots,h_0\) in \(\mathcal S\). On overflow go to line 16.
\STATE For each size, greedily pack disjoint sets from \(\mathcal S\) with at least \(k_0=\lfloor L/(64\ell)\rfloor\) batch-2 pair hits inside each. Add cyclic block orders.
\STATE Form chunks, remove their trees and contract. Mark exceptions and a maximal disjoint packing of dense unions of allowed chunks from all of \(\mathcal S\).
\FOR{each target \(t\) and dyadic volume guess \(t'\)}
 \STATE Restore initial marks. Sweep for dense blocks.
 \IF{newly swept volume reaches \(\delta t'\)}
  \STATE Use the union of the new blocks.
 \ELSE
  \STATE Freeze marks. Solve one SDP over all walk regions. Pool small levels, keep a moderate one or round an oversized one at multiple thresholds.
 \ENDIF
 \STATE On failure try the next guess. Expand each \(\mathcal U\) free of initial marks if \(G_{\rm c}(\mathcal U,\mathcal U)\ge4\lambda m(\mathcal U)>0\).
\ENDFOR
\STATE Reserve ranks for one set per eligible size bucket. Fill unused ranks by all cyclic shifts.
\STATE Fix the list. On the original batch-3 reports, \textbf{return} a maximizer of \(\widehat U_3\) (Section~\ref{sec:unrestricted}).
\end{algorithmic}
\end{algorithm}

Line 5 forms connected chunks of bounded size from bounded-degree items. For a union \(B\) of \(j\) chunks with \(h\) items, the trees supply \(h-j\) internal edges. Since \(G_{\rm c}\) counts each remaining edge twice, including loops, there are \(G_{\rm c}(B,B)/2\) more. Splitting a chunk cuts a tree edge.

The volume \(m(B)\) is the sum of coarse row masses. Line 13, with \(\lambda=2^{-16}\), ensures dense components carry a constant share of the volume. By maximality of the packing each expands past \(h_0\) and meets the surplus bound in Lemma~\ref{lem:flag} (Appendix~\ref{app:assemble}).

\begin{figure*}[t]
\centering
\includegraphics[width=.98\textwidth]{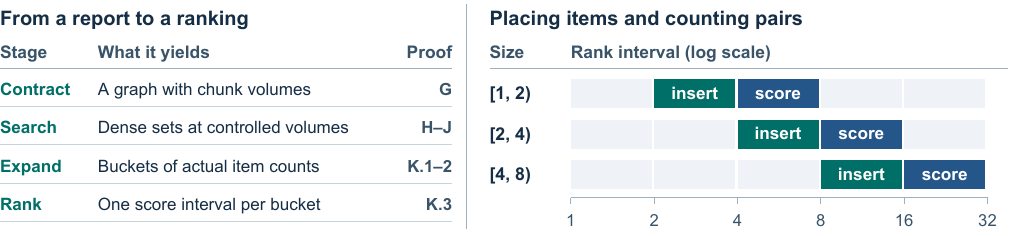}
\caption{Algorithm~\ref{alg:poly} groups sets by size after expansion. In each row, the green interval holds new items and the blue interval counts pairs in the entire set. Blue intervals are disjoint. Sizes and ranks use the first bucket's lower endpoint as the unit.}
\label{fig:scales}
\end{figure*}

\subsection{Why the Search Needs Different Sizes}

A dense set of \(h\) items carries \(\Omega(h)\) pair weight. Placing it in the first \(O(h)\) ranks offsets the rank discount and contributes \(\Omega(1)\) to \(P_v\). Since sets can compete for the same ranks, line 15 counts one gain per size bucket (Figure~\ref{fig:scales}). Ignoring cutoffs, sizes 130 and 200 share \([128,256)\). Size 300 gets its own interval even if the sets overlap.

\textbf{Why many targets exist.} By \eqref{eq:gain} the baseline suffices unless the oracle deficit \(J_x\) is small. Set \(R_s=\lfloor L/65536\rfloor\).

For \(t=2^{L-i}\), \(R_s<i\le2R_s\), a witness is an oracle prefix \(S_k\) with \(t\le k<2t\) and \(F(S_k)\le\epsilon_0\eta t/2\). Each missing witness costs at least \(\epsilon_0\eta/8\) in \eqref{eq:def} by telescoping. If \(J_x<R_s\epsilon_0\eta/32\), at least \(3R_s/4\) targets have witnesses.

With constant probability, either small sets suffice or \(\Omega(L)\) targets each yield a hidden union \(Q\) of chunks inside \(S_k\) (Appendices~\ref{app:coarse}, \ref{app:assemble}). One dyadic guess \(t'\asymp t\) in line 6 gives \(t'\le V=m(Q)<2t'\), boundary at most \(\eta t'\) and initially marked volume in \(Q\) at most \(17\cdot2^{-24}V\).

\textbf{What if sweeps stall?} Line 7 sweeps walk scores and marks dense blocks to prevent reuse. Walks can cross marks, since deletion could cut through \(Q\). At volume \(\delta t'\), \(\delta=2^{-24}\), return the new blocks together. Otherwise little of \(Q\) is marked. Mass on paths with few marked visits must spread out or another sweep would succeed.

The proof reflects walks inside \(Q\) by turning exits into self-loops. Its small boundary makes exits rare at stationarity. Once the walks spread out, little relative entropy remains to dissipate across edges. Summing over seeds before averaging over time gives one time \(u\) of low total energy (Appendix~\ref{app:walk}).

Line 11 needs neither \(Q\) nor this time as input. The proof discards paths whose likelihood increases too much under reflection. Each truncated profile \(h_v\) then lies in a region \(I_{u,v}\) of high walk density from seed \(v\) on the observed graph. One semidefinite program (SDP) covers \emph{all} seeds and candidate times. Blocks \(h_vh_v^\top\) at time \(u\), zero elsewhere, certify feasibility \eqref{eq:joint-program}. Their sum \(X\) has weighted trace at least \(9/10\). On frozen marks \(\mathsf H\),
\[
 \sum_{i\in\mathsf H}m_iX_{ii}\le m(Q\cap\mathsf H)/V\le 2^{-14}.
\]

\textbf{Why any feasible solution works.} The energy bound limits edge loss, while the bound on \(m^\top Xm\) controls the rounded volume's second moment. Excluding marked and previously selected chunks, we scan all nonzero blocks and find at least one diagonal level satisfying \eqref{eq:diagonal-level}. Pool disjoint small levels or keep a moderate one. If its volume \(\omega\) exceeds \(2^{4K_0}t'\), use \(K_0=\lfloor2^{-25}/\eta\rfloor\) thresholds to obtain several sizes.

For analysis, project unit Gram vectors onto one standard Gaussian vector. Threshold \(\sqrt a\) keeps expected volume \(q_a\omega\), where \(q_a=\Pr\{N(0,1)\ge\sqrt a\}\). Edges of correlation at least \(1-2^{24}\eta\) survive with probability at least \(q_a/16\). Pairs of correlation at most \(\eta\) survive with probability \(O(q_a^2)\) \citep{savage62}. This keeps expected edge weight proportional to expected volume and limits fluctuations.

For each \(1\le a\le K_0\), try dyadic \(s\). When \(s/2<q_a\omega\le s\), the edge reward minus volume penalties averages above \(11\tau s/8\), \(\tau=16\lambda\). Conditional expectations \citep[cf.][]{mh99} lose at most \(\tau/8\). A payoff above \(\tau s\) guarantees a dense set of volume \(\Theta(q_a\omega)\) (Appendices~\ref{app:round}--\ref{app:bit}).

\subsection{From Distinct Sizes to One Ranking}\label{sec:count}

Line 13 checks every output, including those from guesses without a witness. Each accepted \(\mathcal U\) expands to \(A\) with \(|A|\asymp m(\mathcal U)\). With high probability \emph{all} these sets satisfy \(e_v(A)\ge c'|A|\) for a fixed \(c'>0\) (\hyperlink{subsection.K.1}{Appendix~K.1}). Thus line 15 can keep any representative per bucket.

Fix one witnessing \(t'\asymp t\) per successful target. Sweeps, pooled levels and moderate levels give ordinary outputs with bucket \(j=\lfloor\log_2|A|\rfloor=\log_2t+O(K_0)\).

An oversized level yields \(|A|\asymp q_a\omega\) for each \(a\). Since \(q_{a+1}/q_a\le e^{-1/2}\), only \(O(1)\) thresholds share a bucket at that target. Each walk region has volume at most \(2^{2f}t'\), where \(f=\lceil1024\eta T\rceil\) for walk horizon \(T=\Theta(L)\) \eqref{eq:graph-parameters}. Thus \(t'\le q_a\omega\le2^{2f}t'\), so only \(O(f)\) targets share a bucket.

If \(\Omega(L)\) targets yield large sets, one case covers at least half. Count its distinct pairs \((t,j)\), then divide by the maximum number of targets per bucket.
\[
\begin{array}{@{}lccc@{}}
\toprule
\text{Case}&\text{Pairs }(t,j)&\text{Targets per }j&\text{Buckets}\\
\midrule
\text{Ordinary}&\Omega(L)&O(K_0)&\Omega(L/K_0)\\
\text{Oversized}&\Omega(LK_0)&O(f)&\Omega(LK_0/f)\\
\bottomrule
\end{array}
\]
The two bounds scale as \(\eta L\) and \(\eta^{-2}\). Balancing them at \(\eta\asymp L^{-1/3}\) guarantees \(B'=\Omega(L^{2/3})\) distinct buckets.

For large \(n\) the buckets meet \(2^j\ge\lceil n^{1/4}\rceil\) and \(2^{j+3}\le n/L^3\). Visit them in increasing \(j\). Place only new items in \([2^{j+1},2^{j+2})\). Shared items already occupy earlier ranks. Each prefix in \([2^{j+2},2^{j+3})\) thus contains the whole set (Figure~\ref{fig:scales}). Telescoping adds at least
\[
 c'2^j(2^{-j-2}-2^{-j-3})=c'/8
\]
to \(P_v\) per disjoint scoring interval. The diagonal loss is at most \(d\) per bucket. Reserving \(O(n/L^3)\) ranks costs \(O(H/L^3)\) elsewhere on average over cyclic completions. Hence some order satisfies
\[
 U-H\ge\big((p-1)c'/8-d\big)B'-O(H/L^3).
\]
Since \(d<L^{-1/8}\), this gives \(\Omega(L^{2/3})\).

When small sets suffice, the \(k_0\) test in line 4 yields a packing at one size with almost all blocks of density \(\Omega(L^{-1/10})\). Some cyclic shift thus gives \(P_v=\Omega(L^{9/10})\), outweighing the diagonal loss \(dH=O(L^{7/8})\).

Even if the graph search fails, the cyclic orders in line 2 give \(\max U\ge H\). When \(J_x<R_s\epsilon_0\eta/32\), at least one branch succeeds with constant probability. A single validation (Lemma~\ref{lem:validation}) therefore gives
\[
 \E U(\widehat\pi)-H\ge c''L^{2/3}-O(\ell)
\]
for some \(c''>0\). Otherwise the \(J_x\) term in \eqref{eq:gain} already gives \(\Omega(L^{2/3})\) before the \(O(\ell)\) validation loss. Since \(\ell=o(L^{2/3})\) and \(n\OPT=O(L)\), \eqref{eq:gain} yields Theorem~\ref{thm:poly}.

\section{Interpretation and Limits}\label{sec:limits}

\paragraph{The library's choice}
At \(c=0.15\), both ratios in Figure~\ref{fig:thresholds} tend to \(2/5\), but the mixture's excess decays more slowly. On \(\mathcal C_0\), \(m=o(n\log n)\) implies \(V_0\to b\) (Proposition~\ref{prop:gain}).

\paragraph{When triples win}
A lower threshold need not imply higher AP. With \(s\) hidden groups of \(s\) books (\(n=s^2\)), each visitor marks a uniform \(p\)-set in a uniformly chosen group. The minimax ratio tends to \([4+(p-1)\theta(c)]/(p+3)\), with survival probability \(\theta(c)\) from \eqref{eq:children} at \(z=c\). For \(p=4\), the mixture leads for \(1/7<c<c_\times\) and triples for \(c>c_\times=4\log(2)/9\) (Appendix~\ref{app:equal}).

\paragraph{Reporting assumptions}
We assume independent draws of report sizes. A fixed quota changes the model. Biased reports can violate \eqref{eq:balance} (Appendix~\ref{app:biased}). With five positives and three reports, triples can yield higher Bayes AP yet identify the partition less often (Appendix~\ref{app:finite}).

\paragraph{Computational limits}
Even \(K_0\ge1\) requires \(L>(2^{25}-1)^3\). The search allows \(n^{64+o(1)}\) binary visit patterns per seed and \(O(n^{78})\) iterations per feasibility call. The best polynomial-time rate near balance and the statistical rate as \(c\) approaches \(c_*\) remain open.

\label{bodyend}
\clearpage

\section*{Impact Statement}
The results concern a shared ranking and a worst-case average over records. A better average can mask differences in utility across groups of users. Logging co-occurring marks can reveal sensitive associations, even if the expected number of stored marks stays fixed. The model provides no privacy guarantee. A decision about collecting additional feedback would require a separate assessment of consent, data retention and risks to individuals.

\section*{AI Disclosure Statement}
We used OpenAI Codex agents to help formulate and refine research questions, work through mathematical derivations, revise proofs, and search for counterexamples and related work. Codex also assisted with drafting and typesetting and generated code for the figures and the exact finite-sample calculation. Claude and Gemini provided feedback on earlier proof drafts and individual sections. Checks included rederiving results in separate model sessions, inspecting cited formulas, and using exact arithmetic on finite examples. Two implementations of the finite calculation used different recursions for training observations and different forms of the ranking objective. These checks did not constitute formal verification. We analyzed the full polynomial-time learner without implementing it. The learning rules themselves use no language models.

\input{main.bbl}
\clearpage
\appendix
\numberwithin{equation}{section}
\renewcommand{\theequation}{\thesection\arabic{equation}}
\renewcommand{\theHequation}{appendix.\Alph{section}.\arabic{equation}}
\onecolumn
\setlength{\parskip}{5pt plus 0.4pt minus 0.3pt}

\section{Guide to the Proofs}\label{app:guide}

All guarantees use the population score~\eqref{eq:ap}. For fixed \(p,\nu,c,D_*\), constants are uniform in \(n\), the law and the radius unless a result fixes \(d>0\). Subscripts indicate allowed dependence, so \(O_p(1)\) is a deterministic bound depending only on \(p\). Logs are natural unless indicated.

\begin{center}
\begin{tabular*}{\linewidth}{@{\extracolsep{\fill}}ll@{}}
\toprule
Claim & Proof route\\
\midrule
Theorem~\ref{thm:stat} up to \(c_*\), Corollary~\ref{cor:window} & Bound posterior pair weight in Appendix~\ref{app:endpoint} and apply \eqref{eq:balanced}.\\
Theorem~\ref{thm:stat} above \(c_*\) & Set \(d=0\) in Appendices~\ref{app:stat}--\ref{app:mask}. Appendix~\ref{app:inputs} supplies the sampling lemmas.\\
Theorem~\ref{thm:robust} & Combine Appendix~\ref{app:stat} with Lemma~\ref{lem:frequency}. Appendix~\ref{app:mask} bounds full observation.\\
Corollary~\ref{cor:fixed} & Appendix~\ref{app:robust} compares counts to zero samples under a one-sided cap.\\
Theorem~\ref{thm:poly} & Contract (\ref{app:coarse}), localize (\ref{app:walk}), round (\ref{app:round}--\ref{app:bit}), order and validate (\ref{app:assemble}).\\
Limits and examples & Appendices~\ref{app:summary}--\ref{app:equal} treat component summaries, bias and hidden groups.\\
Propositions~\ref{prop:gain} and~\ref{prop:decode} & See Appendix~\ref{app:gain} for constant gain and Appendix~\ref{app:decode} for exact decoding.\\
\bottomrule
\end{tabular*}
\end{center}

\paragraph{Which objects are observed?}
Only batch 1 supplies the graph. The population fixes a witness prefix before sampling. The proof isolates reports from full-size records inside that prefix. The learner sees these reports without labels identifying them. Batch 2 tests sets using pairs from padded reports, batch \(a\) supplies single items and batch 3 scores fixed orders on raw reports.

For every law,
\[
 \sum_{j\ne i}v_{ij}\le \sum_{j\ne i}w_{ij}
    =\frac n{p-1}\E\!\left[\frac{Y_i(S_Y-1)}{S_Y}\right]\le x_i .
\]
The prefix identity \eqref{eq:def} uses population weights \(w\). For selection, the learner estimates \(U=T_x+(p-1)P_v\) using report weights \(v\) from \eqref{eq:weights}. We write \(F(B)=X(B)-2e_w(B)\) for the deficit and \(a_v(B)=2e_v(B)/|B|\) for visible density.

\begin{center}
\begin{tabular*}{\linewidth}{@{\extracolsep{\fill}}lll@{}}
\toprule
Scope & Symbols & Meaning in this part of the proof\\
\midrule
Model & \(d,\ D_*,\ V_d\) & Marginal radius, fixed radius cap and minimax AP ratio.\\
Scores & \(H,\ M,\ m,\ m^{(i)}\) & Harmonic sum \(H_n\), cap \(1+d\), report budget and batch sizes.\\
\ref{app:inputs}, \ref{app:mask}, \ref{app:robust} & \(Q\), \(s,q\), \(V\) & Extinction probability, public and special group counts, distinct items seen.\\
\midrule
\ref{app:coarse}--\ref{app:assemble} & \(G,\ G_{\rm c},\ D\) & Star multigraph, contracted adjacency and degree cutoff.\\
\ref{app:coarse} & \(s,\ B,\ m_i,\ m(U)\) & Chunk size bounds, coarse row mass and volume \(\sum_{i\in U}m_i\).\\
\ref{app:coarse} & \(t,\ k,\ Q,\ V\) & Outer scale, prefix size \(t\le k<2t\), hidden chunks and volume \(V=m(Q)\).\\
\ref{app:coarse}--\ref{app:round} & \(t',\ \mathsf M,\ \mathsf H,\ \mathsf F\) & Volume guess (\(t'\le V<2t'\) for one guess), mass matrix, marks and \(2^f\).\\
\ref{app:walk}--\ref{app:round} & \(I_{u,v},\ h_v,\ X\) & Walk region at time \(u\) from seed \(v\), truncated profile and summed SDP blocks.\\
\ref{app:round}--\ref{app:bit} & \(\omega,\ q_a,\ s\) & Level volume, Gaussian tail and dyadic guess for \(q_a\omega\).\\
\ref{app:assemble} & \(A,\ j,\ B'\) & Expanded item set, bucket \(\lfloor\log_2|A|\rfloor\) and number of retained buckets.\\
\midrule
\ref{app:summary}.6--\ref{app:summary}.7 & \(D,\ B\) & Number of disjoint pairs and later block rank.\\
\ref{app:equal} & \(s\) & Both the number of groups and the size of each group (\(n=s^2\)).\\
\ref{app:decode} & \(B,\ s,\ D,\ M\) & Arrangement threshold, group size, item frequency and number of records.\\
\bottomrule
\end{tabular*}
\end{center}

\section{The Balanced Endpoint and a Bound to its Right}\label{app:endpoint}

Write \(\varepsilon=(m\mu/n-1)_+\). For \(n\ge 2p+1\) and every \(m\ge0\), we prove
\begin{equation}\label{eq:critical-bound}
 \frac{p-1}{(p+1)^2H}\le V_0(n,m)-b\le C_p(H^{-1}+\varepsilon).
\end{equation}
Both bounds hold uniformly over the report-size distribution, even if some sizes have zero probability. For the lower bound, the first prefix in \eqref{eq:def} gives \(J\ge1/4\). Use \(P_w\ge0\) and \(n\OPT\le H/b\) in \eqref{eq:balanced}. For the upper bound it suffices to consider \(m\le n\), since \(\mu\ge2\) and the ratio is at most one. Give the learner all \(m\) reports, allowing it to ignore any suffix.

\subsection{A Hidden Partition with a Small Optimal Deficit}

Use the largest \(q\) for which groups of sizes \(h_j=2p+j^{12}\), \(1\le j\le q\), fit into \([n]\). Add the remainder to \(h_q\). Since that remainder is less than \(2p+(q+1)^{12}\), we have \(j^{12}\le h_j\le C_p j^{12}\) throughout. In particular,
\[
                   \sum_j h_j^{-1/10}H_{h_j}=O_p(1).
\]
Draw a uniform partition into labeled groups of these public sizes and fix it for the experiment. Each record chooses group \(j\) with probability \(h_j/n\) and a uniform \(p\)-subset within it. Thus \(x_i=1\), and \(w_{ia}=1/(h_j-1)\) for distinct items in group \(j\), with zero weight across groups. Conditional on the group and length the report is uniform by symmetry. A specified \(r\)-set within a group of size \(h\) has probability
\[
                 a_r(h)=\frac{\nu_r h}{n\binom hr}
                        =\frac{\nu_r r!}{n\prod_{i=1}^{r-1}(h-i)}.
\]
A report crossing groups has probability zero.

Let \(g_j=\sum_{\ell\le j}h_\ell\). Listing whole groups in this order gives pair score at least \(\sum_j h_j/(2g_j)\). The first group has bounded size. For \(j\ge2\),
\[
 0\le H_{g_j}-H_{g_{j-1}}-\frac{h_j}{g_j}
 \le\frac{h_j^2}{g_{j-1}g_j}=O_p(j^{-2}),
\]
since \(g_{j-1}\ge(j-1)^{13}/13\). Thus \(J=O_p(1)\) for every partition in the prior.

\subsection{Tree Frequencies at and Near Criticality}

Use the incidence graph with one vertex per item and one per trial, even for repeated reports. Every component lies in one group. Let \(c_{jk}\) count trees with \(k\) items in group \(j\), including isolated items. Set \(f_{jk}=kc_{jk}/h_j\) and \(M_j=\lfloor h_j^{1/5}\rfloor\). We first fix the partition and average over the reports.

Compare a uniform root in group \(j\) with a branching process started from one item. Each item independently has offspring \(\sum_r(r-1)D_r\), where the \(D_r\) are independent Poisson variables of means \(\theta_r=mr\nu_r/n\). Let \(T\) be total progeny and \(\tau_k=\Pr(T=k)\). This law is common to all groups. We claim that, writing \(h=h_j\) and \(K=M_j\),
\[
              \sum_{k\le K}|\E f_{jk}-\tau_k|=O_p(K^2/h).
\]

Process items in queue order, testing every unseen trial for a hit on the current item. Stop at a collision with another discovered item, more than \(K\) discovered items, or an empty queue. After processing \(s\) items and revealing \(t\) hits, unseen trials are independently conditioned to avoid the processed items. Indeed, each test concerns a single trial and the next item depends only on the answers so far. The lengths of unseen trials are still hidden. The probability of a hit of length \(r\) on the next item is
\[
 x_{sr}=\frac{r\nu_r}{n}
 \frac{\binom{h-1-s}{r-1}/\binom{h-1}{r-1}}
 {1-(h/n)\sum_u\nu_u[1-\binom{h-s}u/\binom hu]} .
\]
Before an active step \(s,t\le K\), since each collision-free hit adds an item. The denominator is at least \(1-ps/n\), and the binomial ratio in the numerator differs from one by at most \((r-1)s/(h-1)\). For large \(h\) the vector of hit counts couples to fresh independent \(D_r\) with error at most
\[
 (m-t)\Big(\sum_r x_{sr}\Big)^2+\sum_r|(m-t)x_{sr}-\theta_r|
       =O_p(K/h).
\]
For this coupling replace each hit indicator of mean \(x=\sum_r x_{sr}\) by a Poisson variable of mean \(x\), at cost \(x(1-e^{-x})\le x^2\). Mark its occurrences independently with probabilities \(x_{sr}/x\) when \(x>0\). Poisson splitting gives independent counts by length. Couple each mean to \(\theta_r\) by adding an independent increment to the smaller variable.

Given the hits and lengths, reveal the other items of each hit uniformly without replacement outside the processed items and the parent, independently across hits. The conditional collision probability is at most \((r-1)K/(h-s-1)\) per inspection. Even if the final step has many hits, at most \(K\) are inspected through the first stop. There are also at most \(K\) processing steps. With matching counts and no collision the two queues agree up to extinction or overflow. Grouping cycles and overflow into one extra outcome proves the claim by a union bound, since a uniform root lies in a size-\(k\) tree with probability \(\E f_{jk}\). Increasing the constant covers bounded \(h\).

Replacing one trial changes \(c_{jk}\) by at most \(2(p+1)\), since removal or insertion splits or joins at most \(p\) components. A change requires the old or new trial to lie in group \(j\), an event of probability at most \(2h/n\). The Efron--Stein inequality gives \(\operatorname{Var}(c_{jk})=O_p(mh/n)=O_p(h)\). Hence
\[
 \Delta_j=\sum_{k\le M_j}|f_{jk}-\tau_k|,\qquad
 \E\Delta_j=O_p(K^2/\sqrt h+K^2/h)=O_p(h^{-1/10}).
\]
With empty maxima equal to zero,
\begin{equation}\label{eq:retained-trees}
 \E\sum_k\max_{j:M_j\ge k} f_{jk}
 \le\sum_k\tau_k+\sum_j\E\Delta_j=O_p(1).
\end{equation}

Call items in trees of size at most their group's cutoff \emph{retained}. Write \(G_0\) for these items, \(B_0\) for the others, and \(d_j\) for the number of others in group \(j\). To control \(d_j\), put \(y=\E e^{-T/K}\), with the integrand zero at infinity. The zero-offspring event gives \(y>0\). Writing \(z=1-y\), the branching recursion yields
\[
 -\log y=K^{-1}+\sum_r\theta_r(1-y^{r-1}),\qquad
 z^2/2\le-\log y-z\le K^{-1}+\varepsilon z.
\]
Thus \(z\le2\varepsilon+\sqrt{2/K}\) and \(\Pr(T>K)\le z/(1-e^{-1})=O(K^{-1/2}+\varepsilon)\), including at equality \(m\mu/n=1\). For each realization,
\[
 \frac{d_j}{h_j}=1-\sum_{k\le M_j}f_{jk}
 \le C(\varepsilon+h_j^{-1/10})+\Delta_j .
\]

\subsection{One Exchange Suffices for Each Pair}

Condition on the time-ordered reports, independent learner coins, assignments of all nontree components and all counts \(c_{jk}\), including counts above the cutoffs. Denote this information by \(\mathcal F\). The ranking is now fixed. We leave each tree's group and retention status unspecified. Every assignment of the distinct trees respecting the counts preserves capacities and determines one labeled partition. The posterior weights of these assignments are proportional to the products of their report probabilities.

A tree \(T'\) on \(k\) items satisfies \(\sum_{e\in T'}(r_e-1)=k-1\), where \(e\) runs over its trial vertices and \(r_e\) is the observed length. Its likelihood in a group of size \(h\ge k\) is
\[
 L_{T'}(h)=\left(\prod_{e\in T'}\frac{\nu_{r_e}r_e!}{n}\right)
 h^{-(k-1)}\exp S_{T'}(h),\qquad
 S_{T'}(h)=\sum_{e\in T'}\sum_{i=1}^{r_e-1}-\log(1-i/h).
\]
All observed lengths have positive mass almost surely. Since \(h\ge2p+1\),
\(0\le S_{T'}(h)\le\sum_e r_e(r_e-1)/h\le p\). Equal-size trees can have different length profiles, so their allocations need not be uniform. Swapping two of them cancels all factors outside the exponentials. The posterior mass ratio is therefore at most \(e^{2p}\) in either direction, even across a cutoff.

Charge each pair at its later item \(i\). Suppose \(i\) lies in a tree \(T'\) of size \(k\), and an earlier item \(a\) lies in another component. Further condition on \(a\) being in group \(j\). Put \(N_k=\sum_\ell c_{\ell k}\) and let \(\delta=1\) if \(a\) is in a second size-\(k\) tree, zero otherwise. Exclude that second tree when present. For each of the \(N_k-\delta\) remaining trees \(T''\), swapping it with \(T'\) maps the event \(T'\to j\) bijectively to \(T''\to j\) within this conditional space. Averaging over these choices, including the identity, gives
\[
 \Pr(T'\to j\mid\mathcal F,a\to j)
 \le e^{2p}\frac{c_{jk}-\delta}{N_k-\delta}
 \le e^{2p}\frac{c_{jk}}{N_k}.
\]
Exactly \(c_{jk}-\delta\) eligible trees occupy group \(j\) in every assignment. Removing the extra conditioning and imposing retention of \(i\) gives
\begin{equation}\label{eq:posterior-exchange}
 \E[\ind_{\{i\in G_0\}}w_{ai}\mid\mathcal F]
 \le e^{2p}\max_{j:M_j\ge k}\frac{c_{jk}}{N_k(h_j-1)}
 \le\frac{2e^{2p}}{kN_k}\max_{j:M_j\ge k} f_{jk}.
\end{equation}
There are fewer than \(r_i\) earlier partners, canceling the rank denominator. Summing over all \(kN_k\) items of this size cancels the remaining denominator. Summing \eqref{eq:posterior-exchange} over sizes with \(N_k>0\) and applying \eqref{eq:retained-trees} bounds the expected charge across components by \(O_p(1)\). Within a retained tree, each item has at most \(M_j\) partners. The total charge within such trees is at most \(\sum_j M_j H_{h_j}/(h_j-1)=O_p(1)\). Thus the score \(P_{\to G_0}\) for pairs with retained later item has bounded expectation.

\subsection{Charging the Discarded Items across All Groups}

For each group in each prefix let \(a,d'\) be the numbers of retained and discarded items. The inequality
\[
 \binom{a+d'}2\le2\binom a2+2\binom{d'}2+(a+d')/2
\]
has slack \((a-d')^2/2\). Divide by \(h_j-1\) and sum over groups and prefixes with the reciprocal-rank coefficients from \eqref{eq:def}. If \(P_{B_0B_0}\) counts pairs with both items discarded, using their original ranks, this gives
\[
 P_w(\widehat\pi)\le 2P_{\to G_0}+2P_{B_0B_0}
                     +\frac12\sum_j\frac{H_{h_j}}{h_j-1}.
\]
Each discarded item in group \(j\) has at most \(d_j\) earlier discarded partners there. Writing \(I_j\) for group \(j\),
\[
 P_{B_0B_0}
 \le\sum_j\frac{d_j}{h_j-1}\sum_{i\in B_0\cap I_j}\frac1{r_i}
 \le 2C\varepsilon H+2\sum_j(C h_j^{-1/10}+\Delta_j)H_{h_j}.
\]
The term proportional to \(\varepsilon\) uses the reciprocal-rank sum over all groups only once. Consequently \(\E P_w(\widehat\pi)=O_p(1+\varepsilon H)\) under the prior. Apply \eqref{eq:balanced} for each fixed partition, using \(n\OPT\ge H\) and \(J=O_p(1)\), then average. Some fixed partition achieves at most this average excess against the given learner. Taking the supremum over learners proves \eqref{eq:critical-bound} even on the subclass \(S_Y=p\). Since \(H\asymp L\), this gives Corollary~\ref{cor:window} for every budget and the first line of Theorem~\ref{thm:stat} when \(\varepsilon=0\).

\section{Sampling, Surplus and Connected Sets}\label{app:inputs}

Fix \(c>c_*=1/\mu\). Sampling and validation work throughout \(0\le d\le D_*\). The graph bounds below use a fixed \(\bar d\in(0,1/2)\) and \(d\le\bar d\). All sets called fixed in these bounds are chosen before observing the data.

\subsection{Independent Samples within the Report Budget}

Let \(J_0=\operatorname{lcm}(1,\ldots,p,\binom p2)\), \(b_0=\lceil\log_2 J_0\rceil\), and \(B_p=1+32b_0\). Choose rational \(c_1>c_*\) and \(c_2,c_a,c_3>0\) with \(c_1+B_p(c_2+c_a)+c_3<c\). For \(i\in\{1,2,a,3\}\), set \(m^{(i)}=\lfloor c_i n\rfloor\). Use separate batches of these sizes and independent comparison pools. Batches 1 and 3 use raw reports. Batches 2 and \(a\) each use one uniform integer in \(\{0,\ldots,J_0-1\}\) per report. The total cost is
\[
             m^{(1)}+B_p(m^{(2)}+m^{(a)})+m^{(3)}\le\lfloor cn\rfloor.
\]
The conversion in batch \(a\) can also run alone for any fixed \(c>0\) by taking \(B_pc_a<c\).

To generate \(q\) integers, use \(16q\) trials of \(b_0\) lexicographic comparisons of disjoint pairs of reports. Every report atom has mass at most \(\max_i\Pr(i\in Y)\le pM/n\) because reports are nonempty. Thus a tie has probability at most \(pM/n\). Conditional on no tie, the comparison gives a fair bit by exchangeability. Accept a trial if all comparisons avoid ties and the binary integer is below \(J_0\). Its success probability is at least \((1-pM/n)^{b_0}J_0/2^{b_0}\ge1/4\) eventually. Take the first \(q\) successes. If there are too few, return a fixed order, an event of probability \(e^{-\Omega(q)}\) by a binomial tail bound. Given the success pattern, accepted integers are independent uniform and independent of the untouched batches. We work conditional on sufficient successes. The failure probability \(e^{-\Omega(n)}\) changes expected scores bounded by \(MH/b\) by \(o(1)\).

In batch 2, sort each report and pad it to \(p\) positions with blanks. Use the integer modulo \(\binom p2\) to select an unordered pair of positions. Record a null if either position is blank. Each genuine pair \(\{i,j\}\) has probability \(2v_{ij}/n\). Thus, given batch 1, the internal hit count of a fixed candidate \(A\) of size \(h\) has law
\[
                 \operatorname{Bin}\big(m^{(2)},a_v(A)h/n\big).
\]
Disjoint candidates occupy separate multinomial cells. Null outcomes count toward the sample size. In batch \(a\), use the integer modulo \(|Z|\) to select one of the sorted items. It equals \(i\) with probability \(\E[Z_i/|Z|]=x_i/n\). Both reductions are exact by divisibility. With fixed tie rules these operations require no external random bits.

\begin{lemma}[Validation]\label{lem:validation}
Freeze a nonempty list \(\mathcal L\) of at most \(n^{O(1)}\) orders independently of batch 3. Raw reports from batch 3 suffice to select an order satisfying
\[
               \E U(\widehat\pi)\ge \E\max_{\pi\in\mathcal L}U(\pi)-O(\ell).
\]
\end{lemma}
\begin{proof}
Put \(B_{\rm val}=\lceil L^3\rceil\) and \(Q_i=\max(B_{\rm val},r_i)\). For each order compute
\[
 g(Z,\pi)=\sum_{i\in Z}\frac{1}{|Z|Q_i}
       +\frac1p\sum_{\{i,j\}\subseteq Z}\frac1{\max(Q_i,Q_j)},\qquad
 \widehat U_3(\pi)=\frac n{m^{(3)}}\sum_{Z\ {\rm in\ batch}\ 3} g(Z,\pi).
\]
Conditional on the list, the mean for each fixed order is \(U_{\rm cap}\), obtained from \(U\) by replacing \(r_i\) by \(Q_i\). This uses marginal preservation and the definition of \(v\). Write \(\phi_i=1/r_i-1/Q_i\). The reciprocal loss for a pair is \(\min(\phi_i,\phi_j)\le(\phi_i+\phi_j)/2\). Since \(\sum_jv_{ij}\le x_i\),
\[
 0\le U-U_{\rm cap}\le \frac1b\sum_i x_i\phi_i\le MH_{B_{\rm val}}/b=O(\ell).
\]
This controls only truncation. The additional gap \(nA-U=(p-1)(P_w-P_v)\) may be larger.

We have \(0\le g\le1/(bB_{\rm val})\). Each scaled summand is \(O(1/B_{\rm val})\), so the sum of variances is \(O(H/B_{\rm val})\) by \(U_{\rm cap}\le MH/b\). Bernstein's inequality and a union bound give error at most one for all orders except with probability \(\exp[-\Omega(L^2)]\). Maximize \(\widehat U_3\) with fixed ties. On the good event the selected \(U\) is at least the best \(U_{\rm cap}\) minus two. On failure the loss is at most \(MH/b\). Taking expectations proves the claim. For large \(n\), \(m^{(3)}p!\,n!\) is a common denominator, of bit length \(O(n\log n)\).
\end{proof}

\subsection{Surplus on a Fixed Set}

Fix \(S\subseteq[n]\) of size \(k\ge1\), with \(F(S)\le\epsilon_G k\). We choose \(\bar d,\epsilon_G>0\) below. Write \(j=|Y\cap S|\). The definitions give
\[
 X(S)=n\E[j/S_Y],\qquad (p-1)F(S)=n\E[j(p-j)/S_Y].
\]
For analysis alone, retain a trial of batch 1 when \(j=p\) and use its actual report as a hyperedge on \(S\). Since \(j/S_Y\le j(p-j)/S_Y\) for \(j<p\), the retention probability \(a_S\) satisfies
\begin{equation}\label{eq:full-record-mass}
 [1-\bar d-(p-1)\epsilon_G]k\le X(S)-(p-1)F(S)
          \le n a_S\le X(S)\le(1+\bar d)k.
\end{equation}
Conditional on retention, the report-size distribution is \(\nu\). The probability of retaining an \(r\)-edge containing a specified item \(i\) is at most \(\nu_r(r/p)\Pr(i\in Y,S_Y=p)\le r\nu_r(1+\bar d)/n\).

After \(s\) trials let \(N_r(s)\) count retained \(r\)-edges with multiplicity, and let \(\mathcal C_s\) be their components on \(S\), including isolates. Define
\[
               \mathcal B_s=\sum_r(r-1)N_r(s)-k+|\mathcal C_s|.
\]
This surplus starts at zero. A retained \(r\)-edge meeting \(j'\) old components adds \(r-j'\), and all other trials add zero. Replacing each retained report by a star with the same center rule as in the observed graph preserves the components and the surplus.

\subsection{Comparison by Two Queues}

For analysis take \(N'\sim\operatorname{Pois}(c_1n)\) trials, independently of the records. Poisson splitting gives independent counts for all distinct possible retained sets. Explore the component of one fixed root. At each processed item reveal the counts of all previously untested incident sets. Untested counts remain independent with their initial laws, by induction since the next tests are determined by the previous answers.

Put \(z=c_1(1+\bar d)\). Conditional on the history the new incident counts by length are independent Poisson, with means at most \(zr\nu_r\). Pad each by an independent Poisson increment up to this mean. The resulting vector has the same product law conditional on every history, including earlier padding. Thus successive vectors are independent. Start a second queue with one item. At every real processing step remove one item from each queue and append \(\sum_r(r-1)D_r\) items to the second, where \(D_r\) are the padded counts. The real queue appends at most that many, since repeats and previously discovered items add nothing. Inductively the second queue is at least as long until the real queue empties. Continue the second with fresh vectors thereafter.

The second queue processes the total progeny \(T_z\) of a branching process with independent \(D_r\sim\operatorname{Pois}(zr\nu_r)\) at each item. Use \(1/\infty=0\) and put \(\psi(z)=\E[1/T_z]\). The component of the root has size at most \(T_z\). Summing reciprocal sizes over roots gives
\begin{equation}\label{eq:component-bound}
                      \E|\mathcal C_{N'}|\ge k\psi(z).
\end{equation}
The comparison is separate for each root. Also, \(\psi(z+\delta)\ge\psi(z)-p\delta\) for \(\delta\ge0\). Indeed, add independent Poisson increments of means \(\delta r\nu_r\) at every item of the original tree. Conditional on a finite tree of size \(t\), the chance of any increment is at most \(tp\delta\), and the reciprocal loss is at most \(1/t\). An infinite tree has zero loss.

\subsection{A Positive Margin and its Consequences}

Write \(A_0(y)=\sum_r r\nu_r(y^{r-1}-1)\), \(f(y)=\exp(c_1 A_0(y))\), and \(\bar r=\E R\). Since \(f(0)>0\), \(f(1)=1\), and \(f'(1)=c_1\mu>1\), strict convexity gives a smaller fixed point \(Q\in(0,1)\) with \(f'(Q)<1\). Iteration from zero identifies it as the extinction probability. The finite-progeny series \(y(s)=\E[s^{T_{c_1}}\ind_{\{T_{c_1}<\infty\}}]\) satisfies \(y=sf(y)\) and \(y(1)=Q\). On \([0,Q]\), \(c_1 y A_0'(y)\le f'(Q)<1\). Integrate the nonnegative series and substitute \(s=y/f(y)\) to obtain
\[
 \psi(c_1)=\int_0^1\frac{y(s)}s\,ds
          =\int_0^Q[1-c_1 y A_0'(y)]\,dy
          =Q-c_1\sum_r(r-1)\nu_r Q^r .
\]
Integration by parts using \(\log Q=c_1 A_0(Q)\) gives
\begin{equation}\label{eq:positive-surplus}
 \zeta:=c_1(\bar r-1)-1+\psi(c_1)
       =\int_Q^1[\log y-c_1 A_0(y)]\,dy>0,
\end{equation}
since \(f(y)<y\) for \(Q<y<1\). A rational lower bound needs only a rational \(0<g<c_1\mu-1\). With \(C_0=4+c_1p(p-1)(p-2)\), the integrand has second derivative at least \(-C_0\) on \([1/2,1]\), vanishes at one and has derivative less than \(-g\) there. At \(1-t\) it is at least \(gt/2\) for \(0<t\le t_0=\min(1/2,g/C_0)\). Thus \(1-t_0>Q\) and \(\zeta\ge gt_0^2/4\).

Use the same infinite record sequence for the two trial counts \(N'\) and \(m^{(1)}\). Only extra retained trials change the surplus, so
\[
 \E|\mathcal B_{N'}-\mathcal B_{m^{(1)}}|
 \le(p-1)a_S\E|N'-m^{(1)}|=O(k/\sqrt n)
\]
by \eqref{eq:full-record-mass} and the Poisson variance. The error after division by \(k\) is uniform even for small sets. Combining \eqref{eq:full-record-mass}--\eqref{eq:positive-surplus} with the bound on \(\psi\) gives
\[
 \frac{\E\mathcal B_{m^{(1)}}}{k}
 \ge c_1(\bar r-1)[1-\bar d-(p-1)\epsilon_G]-1
      +\psi(c_1(1+\bar d))-O(n^{-1/2})
 \ge \zeta/2
\]
eventually. Choose fixed \(\bar d<1/2\) and \(\epsilon_G<1/4\) so that
\(c_1[(p-1)(\bar d+(p-1)\epsilon_G)+p\bar d]<\zeta/4\). All choices can use strict rational slack. Replacing one trial changes the surplus by at most \(p-1\), by comparing the two possible additions to the graph without it. Hence for fixed \(0<\sigma<\min(1/4,\zeta/4)\), bounded differences give
\[
              \Pr(\mathcal B_{m^{(1)}}<\sigma k)\le\exp[-\Omega(k^2/n)].
\]

For the statistical search put \(W_s=\sum_{C\in\mathcal C_s}e_v(C)\). Each surplus increment is at most the number of pairs in the new report lying together in old components, since \(\binom l2\ge l-1\) for \(l\ge1\). Dropping the retention condition in this upper bound, using independence of the next trial and monotonicity of \(W_s\), gives
\[
 \zeta k/2\le\E\mathcal B_{m^{(1)}}
 \le\frac{p(p-1)}n\sum_{s<m^{(1)}}\E W_s
 \le c_1p(p-1)\E W_{m^{(1)}} .
\]
Fix \(0<\alpha<\min(1/32,\zeta/[8c_1p(p-1)])\). Since \(W_{m^{(1)}}\le (1+\bar d)k/2\le k\), it reaches \(2\alpha k\) with probability at least \(\alpha\). Components with \(a_v(C)<\alpha\) contribute at most \(\alpha k/2\) together. Each remaining one has at least two items and contributes at most its size. The components are disjoint and connected in the observed co-occurrence graph, which joins items reported together in batch 1. Extra reports may merge them there. In particular,
\begin{equation}\label{eq:weighted-witness}
  \Pr\left(\sum_{C\in\mathcal C_{m^{(1)}}}
              |C|\ind_{\{a_v(C)\ge\alpha\}}\ge\alpha k\right)\ge\alpha .
\end{equation}

\subsection{Counting Candidates in the Observed Graph}

Use all reports of batch 1, treating singletons as empty for graph construction. Write \(Z'_s\) for the resulting sets. They are independent, have size at most \(p\), and satisfy
\begin{equation}\label{eq:report-probabilities}
 \Pr(i\in Z'_s)\le p(1+\bar d)/n,\qquad
 \Pr(i,j\in Z'_s)=p(p-1)v_{ij}/n\quad(i\ne j).
\end{equation}
The first bound uses \(Z\subseteq Y\) and \(S_Y\le p\). Replace each nonempty report by a star centered at its smallest item to form a multigraph \(G\). Write \(m_G(A)\) for its internal edge count on \(A\), and \(v(i,A)=\sum_{j\in A}v_{ij}\).

Fix any domain \(S\subseteq[n]\) and \(2\le h\le n\). Reports may extend outside \(S\). The expected number of \(h\)-sets \(A\subseteq S\) connected in the co-occurrence graph is at most
\begin{equation}\label{eq:connected-count}
            |S| C_L^h,\qquad C_L=2^{p+2}\max\{1,c_1p(1+\bar d)\}.
\end{equation}
This includes every set connected in \(G\). For \(\delta>0\), decay exponent \(A'>0\) and integer \(D\ge1\), let \(N_h(S)\) count \(h\)-sets \(A\subseteq S\) for which \(G[A]\) is connected and
\[
 \Delta(G[A])\le D,\qquad m_G(A)\ge h-1+\delta h,\qquad e_v(A)<a h.
\]
Degrees count edge copies. There is a fixed \(a>0\), uniform in the law, such that
\begin{equation}\label{eq:false-witness}
                         \E N_h(S)\le |S|2^{-A'h}.
\end{equation}
To specify it, put \(B=\lceil1+\delta\rceil\), \(\kappa_L=\delta/[2(p-1)]\) and
\(C_\delta=2^{1+B+(p+1)B}\max\{1,c_1p(1+\bar d)\}^{B}\).
Choose a dyadic \(0<\rho<1\) with \(C_\delta\rho^{\kappa_L}\le 2^{-A'}\). Take
\begin{equation}\label{eq:collision-levels}
                \theta=\rho/(p-1),\qquad a=\frac{\delta\theta}{4D(p-1)} .
\end{equation}
Any smaller positive \(a\) works. The condition on \(e_v\) is equivalent to \(a_v(A)<2a\). The learner need not know these weights.

\subsection{Encoding by Distinct Report Indices}

For \eqref{eq:connected-count} root a spanning tree of the co-occurrence graph on \(A\). Choose one supporting report for each tree edge, then discard duplicate indices. This selects \(q\le h-1\) distinct trials, even when one report supports several edges. Process items in a queue starting at the root. At each parent process all still unused selected reports containing it, in increasing trial order. Append every undiscovered member of the intersection with \(A\) in increasing item order. Mark an item discovered when it enters the queue. Induct on depth in the spanning tree. When a tree parent is processed, the report supporting each child edge is processed then or has already been used. In either case that child is discovered by then. Hence all items are reached, and every selected report is eventually processed.

Encode the root, the counts \(d_1,\ldots,d_h\) of reports processed at successive parents, the ordered list of \(q\) distinct trial indices, and one \(p\)-bit mask per index specifying which sorted positions to append. The decoder rejects queue underflow, a missing parent in a report, a mask pointing past its length, any repeated append, or an incorrect final size. Each successful code determines at most one set for the given observations.

For a fixed code the next parent is determined before revealing the indicated trial. The decoder reads no other trials. By independence and \eqref{eq:report-probabilities}, success has probability at most \([p(1+\bar d)/n]^q\). Sum over codes without conditioning on how any actual witness chose its supports. There are at most \(|S|\) roots and \(\binom{2h-1}{h}\le 2^{2h}\) count vectors with sum at most \(h-1\), by adding one slack coordinate. For each vector there are at most \((m^{(1)})^q 2^{pq}\) choices of indices and masks. This proves \eqref{eq:connected-count}.

\subsection{Using Surplus to Exclude Low Density}

For a witness to \eqref{eq:false-witness}, start with the distinct reports supporting a spanning tree in \(G[A]\). Each selected star has center in \(A\) and contributes exactly \(|Z'_s\cap A|-1\ge1\) internal edges. Count all its internal edges. If the total is below \(h-1+\delta h\), add other contributing reports until reaching the threshold. The initial number of reports is at most \(h-1\), and just before the last addition their number is at most the current edge count. Thus \(q\le Bh\). The same induction on the original tree reaches all items, and every added report meets an item in \(A\).

Just before processing trial \(s\), write \(U_s\) for the discovered set, \(i_s\) for the parent, \(b_s=|Z'_s\cap(A\setminus U_s)|\), and \(l_s=|Z'_s\cap U_s|-1\). Over the selected trials,
\begin{equation}\label{eq:surplus-hits}
 |Z'_s\cap A|-1=b_s+l_s,\qquad
 \sum_s b_s=h-1,\qquad \sum_s l_s\ge\delta h.
\end{equation}
As \(l_s\le p-1\), at least \(2\kappa_L h\) reports hit a second discovered item. A parent need not be the star center. It is incident to an internal edge of each report processed there, since the center lies in \(A\). Distinct trials supply distinct edge copies, so \(d_i\le D\) at every parent.

Call an item heavy if \(v(i,A)>\theta\). Since \(\sum_{i\in A}v(i,A)=2e_v(A)<2ah\), heavy items process at most \(2Dah/\theta=\kappa_L h\) trials. Flag each report hitting a second discovered item with a nonheavy parent. There are at least \(\kappa_L h\) flags.

Add one bit per report to specify the flags. A flagged step requires
\[
 v(i_s,U_s)\le\theta,\qquad i_s\in Z'_s,\qquad
 Z'_s\cap(U_s\setminus\{i_s\})\ne\varnothing .
\]
The witness satisfies the first test since \(U_s\subseteq A\). For a fixed code this test uses only the history and the fixed population matrix. If it passes, \eqref{eq:report-probabilities} and a union bound give conditional probability at most
\begin{equation}\label{eq:flagged-trial}
             \frac{p(p-1)}n v(i_s,U_s)\le\frac{p(1+\bar d)}n\rho .
\end{equation}
No future item or collision partner needs to be named. A code with \(f\) flags thus succeeds with probability at most \([p(1+\bar d)/n]^q\rho^f\).

There are at most \(\binom{(1+B)h}h\le2^{(1+B)h}\) count vectors. For each, there are at most \((m^{(1)})^q\) index lists and \(2^{(p+1)q}\) mask and flag patterns. Sum over codes with \(f\ge\kappa_L h\). Every witness has a successful code, so
\[
           \E N_h(S)\le |S| C_\delta^h\rho^{\kappa_L h}
                        \le |S|2^{-A'h}.
\]
This proves \eqref{eq:false-witness}, treating the entire star of a report in one step.

\section{Achieving the Uniform Statistical Rate}\label{app:stat}

We prove the lower bound of Theorem~\ref{thm:robust}, including the supercritical lower bound of Theorem~\ref{thm:stat} at \(d=0\). Fix \(c>c_*\) and use the split
\(c_1+B_p(c_2+c_a)+c_3<c\) of Appendix~\ref{app:inputs}. We work conditional on successful comparison pools. Failure costs \(O(He^{-\Omega(n)})\) in expected scaled score. The learner enumerates all connected sets of size at least two in the batch-1 co-occurrence graph. Its computation is unrestricted. It tests sets using batch 2, also forms one frequency order from batch \(a\), and reserves batch 3 for validation. It resolves all choices by fixed rules and uses a fixed fallback for initial \(n\) with invalid ranges.

\subsection{How Many Prefixes Can Supply Dense Sets?}

Take \(\bar d,\epsilon_G,\alpha,C_L\) from \eqref{eq:weighted-witness} and \eqref{eq:connected-count}, reducing \(\epsilon_G\) below \(1/4\) if needed. Choose rational \(0<\lambda_{\rm s}<c_2\alpha/16\) and then \(0<\rho<\alpha\) so small that
\(C_L(\mathrm e c_2\rho/\lambda_{\rm s})^{\lambda_{\rm s}}<2^{-4}\).
For an integer \(v_0\) chosen below, restrict the analysis for now to
\[
 0\le d\le d_0,\qquad
 0<d_0\le\min\{\bar d,2^{-v_0},(p-1)\rho\alpha/128\}.
\]
Define the analysis index \(v_*=\min\{u,\lfloor\log_2(1/d)\rfloor\}\), taking \(v_*=u\) at zero. The learner runs every index \(v_0,\ldots,u\) on the same batches. We analyze the run at \(v_*\), with
\begin{equation}\label{eq:scale-grid}
 K=\Big\lfloor\frac L{1024\ell}\Big\rfloor,\qquad
 R_*=\lfloor v_* K/32\rfloor,\qquad
 \beta=2^{-\lceil v_*/2\rceil},\qquad
 t=2^{L-j}\quad(R_*<j\le 2R_*,\ j\in\mathbb Z).
\end{equation}
Eventually \(v_0\le v_*\le u\), \(d\le2^{-v_*}\) and
\[
 R_-:=\lfloor v_0 K/32\rfloor\asymp L/\ell,\qquad
 R_-\le R_*\asymp Lg_d/\ell,\qquad
 R_*/(\beta L)=O(u/\sqrt\ell)=o(1).
\]
In particular \(R_*=o(L)\) and \(n2^{-2R_*}\le t<2n2^{-R_*}\), so \(8t\le n\) eventually.

Fix the population optimum and its prefixes \(S_k\) before sampling. If \(F(S_t)>\epsilon_G t\), inclusion gives
\(F(S_k)\ge F(S_t)-(1+\bar d)(t-k)\ge\epsilon_G t/2\)
for \(t-\epsilon_G t/4\le k<t\). Each such interval has at least \(\epsilon_G t/8\) integer indices and contributes at least \(\epsilon_G^2/32\) to \eqref{eq:def}. These intervals are disjoint. Thus either
\begin{equation}\label{eq:prefix-deficit}
 J_x\ge\epsilon_G^2 R_*/128
\end{equation}
or at least \(3R_*/4\) scales satisfy \(F(S_t)\le\epsilon_G t\).

In the latter case call such a scale successful if disjoint connected sets \(C\subseteq S_t\) of size at least two with \(a_v(C)\ge\alpha\) cover at least \(\alpha t\) items. By \eqref{eq:weighted-witness} the number of successes has expectation at least \(3\alpha R_*/4\). Since it is at most \(R_*\), it reaches \(\alpha R_*/4\) with probability at least \(\alpha/2\), without independence across scales. For analysis, fix one witnessing family per success using the law and batch 1 alone. A success is large if witnesses of size \(>L\) cover at least \(\alpha t/2\) items. Otherwise witnesses of sizes \(2,\ldots,L\) cover that many and we call the success small. Disjointness is required within each family. The learner never uses the population prefixes, witnesses or classification.

\subsection{Testing Large Sets and Reserving Ranks}

For a candidate \(C\) of size \(h\), count the batch-2 pairs internal to \(C\). Given batch 1 the count has law
\(\operatorname{Bin}(m^{(2)},a_v(C)h/n)\), counting nulls among the trials. For \(h>L\) accept at count \(\lceil\lambda_{\rm s} h\rceil\) or above. By the binomial upper tail and \eqref{eq:connected-count}, the expected number accepted with \(a_v(C)<\rho\) is at most \(n\sum_{h>L}2^{-4h}=o(1)\).
Conversely each large witness has conditional mean at least \(c_2\alpha h/2\), so its rejection probability is \(\exp[-\Omega(h)]\). At each large success the expected number of witness items lost is at most \(t\exp[-\Omega(L)]\). By Markov's inequality and a union bound over the \(R_*\) scales, at least \(\alpha t/4\) items survive at every large success with probability \(1-o(1)\).

At every scale seek a disjoint family of accepted large sets with total size in \([\alpha t/4,t]\). Let \(U_t\) be its union, empty if none exists. On the preceding events every large success gives a nonempty union, and every nonempty union has \(e_v(U_t)\ge\rho\alpha t/8\). In increasing \(t\), place the as yet unassigned items of \(U_t\) into ranks \([2t,4t)\). These intervals are disjoint. Fill the remaining ranks with all cyclic shifts of the remaining items, one order per shift. If \(s\) unions are nonempty, every such order satisfies
\begin{equation}\label{eq:large-score}
 P_v\ge\sum_{t:U_t\ne\varnothing}\frac{\rho\alpha t}{8}
                \sum_{k=4t}^{8t-1}\frac1{k(k+1)}
       =\frac{\rho\alpha}{64}s.
\end{equation}
Indeed, in the prefix expansion of \(P_v\) each prefix in the indicated range contains \(U_t\), and the summation intervals are disjoint even if different unions overlap.

The reserved ranks have reciprocal sum at most \(s\), so their diagonal loss relative to unit weights is at most \(ds\). The number \(m'\) of reserved ranks satisfies
\(m'\le\sum_t t<4n2^{-R_*}\) by \eqref{eq:scale-grid}. At each unreserved rank the average weight over shifts is at least \(1-dm'/(n-m')\), since the reserved items have total weight at most \((1+d)m'\). The additional diagonal loss is at most
\begin{equation}\label{eq:cyclic-loss}
 \frac{dm'H}{n-m'}\le 8d_0 H\,2^{-R_-}=o(1)
\end{equation}
uniformly. By \eqref{eq:large-score} and the choice of \(d_0\), some shift attains \(U\ge H+\Omega(R_*)\) whenever there are at least \(\alpha R_*/8\) large successes.

\subsection{Testing and Packing Small Sets}

If a small success exists, fix one before using batch 2. For some common \(2\le h\le L\), at least \(M_h\ge\alpha t/(2Lh)\) disjoint witnesses have size \(h\), by grouping them by size. The learner tests all small sizes using the same batch as for large sets. Accept a set at count at least \(k_h\), where
\begin{equation}\label{eq:small-hit-test}
 k_h=\lceil\lambda_{\rm s} h\rceil+K,\qquad
 p_h=\Pr\{\operatorname{Bin}(m^{(2)},\alpha h/n)\ge k_h\}.
\end{equation}

\paragraph{Witness pass probability.}
Uniformly for \(2\le h\le L\), \(p_h\ge n^{-1/16}\) eventually. Write \(w'=m^{(2)}\alpha h/n\), so \(k_h\le w'/8+K+1\). If \(w'\ge4(K+1)\), a lower tail bound gives \(p_h\ge1/2\). Otherwise \(k_h\le2K+2\). Decrease the binomial mean to \(z'=\min(w',k_h)\) and use the mass at \(k_h\). Since \(\binom{m^{(2)}}{k_h}\ge(m^{(2)}/k_h)^{k_h}\) and \(z'/m^{(2)}\le1/2\), this mass is at least \((z'/k_h)^{k_h}e^{-2k_h}\). With \(w'\ge c_2\alpha\), this gives
\[
 -\log_2 p_h\le(2K+2)\bigl[\log_2((2K+2)/(c_2\alpha))+2\log_2\mathrm e\bigr]
 \le(1/512+o(1))L .
\]

\paragraph{Low-density passes.}
Put \(D_v=v_*/2-\log_2(1/\alpha)\). Choose \(v_0\) large enough that for every \(v_*\ge v_0\)
\[
 D_v\ge v_*/4,\qquad
 \lambda_{\rm s} D_v-2c_2\alpha\log_2\mathrm e\ge1+\log_2 C_L,\qquad
 2^{-\lfloor v_*/2\rfloor}\le(p-1)/8 .
\]
For \(a_v(C)<\beta\), increase the density to \(\beta<\alpha\) and compare the binomial masses with those at \(\alpha\) for every count at least \(k_h\). Since \(D_v K\ge8R_*\),
\begin{equation}\label{eq:small-error}
 \frac{\Pr(C\text{ passes}\mid\text{batch 1})}{p_h}
 \le(\beta/\alpha)^{k_h}(1-\alpha h/n)^{-m^{(2)}}
 \le 2^{-D_v k_h+2c_2\alpha h\log_2\mathrm e}
 \le 2^{-8R_*-h}C_L^{-h}.
\end{equation}
Taking expectation over batch 1 and using \eqref{eq:connected-count} bounds the expected number of these passes by \(np_h2^{-8R_*-h}\). Markov's inequality and summation over sizes bound their number by \(np_h2^{-4R_*}\) at every small size simultaneously except with probability \(o(1)\).

\paragraph{Disjoint packing.}
Conditional on batch 1 the disjoint witness counts occupy distinct multinomial cells. Given one count, another has a binomial law with a fixed rescaled probability and fewer trials as the first count grows. Thus their pass indicators have nonpositive covariance \citep{dr98}. This argument concerns only the disjoint witnesses. The number passing has variance at most its mean, which is at least \(M_h p_h\). Chebyshev's inequality leaves at least \(M_hp_h/2\) passing witnesses except with probability at most \(4/(M_hp_h)=o(1)\), uniformly since \(t\ge n2^{-2R_*}\) and \(R_*=o(L)\).

At each size greedily pack a maximal disjoint family of passing sets. Every passing witness meets a selected set and each selected set meets at most \(h\) disjoint witnesses. Thus at the witnessing size the number \(q_h\) packed satisfies
\begin{equation}\label{eq:successful-packing}
 q_h\ge\frac{M_hp_h}{2h}\ge\frac{\alpha np_h2^{-2R_*}}{4L^3}
 \ge n^{4/5}.
\end{equation}
By \eqref{eq:small-error}--\eqref{eq:successful-packing} the fraction of packed sets there with density below \(\beta\) is at most \(4L^3 2^{-2R_-}/\alpha=o(1)\).

Skip empty packings. For each other size list every cyclic shift of its packed blocks at the front, with fixed orders inside blocks and for all remaining items. A block of density at least \(\beta\) in position \(j\) contributes at least \(\beta h/(2jh)\) to \(P_v\). Averaging over shifts gives an order at the witnessing size with \(P_v\ge(1-o(1))\beta H_{q_h}/2\ge\beta H/4\). Since \(d/\beta\le 2^{-\lfloor v_*/2\rfloor}\le(p-1)/8\), even \(T_x\ge(1-d)H\) gives \(U\ge H+\Omega(\beta L)\), sufficient by \eqref{eq:scale-grid}.

\subsection{One Validation Step for All Radii}

Freeze the large- and small-set orders for every index, the single order \(\pi_F\) of Lemma~\ref{lem:frequency} from batch \(a\), and all cyclic shifts of a fixed permutation. The last shifts average to \(H\) in \(T_x\), so the maximum of \(U\) is always at least \(H\). The list size is \(O((u+1)n(L+2))\) regardless of the number of sets searched. By Lemma~\ref{lem:validation}, selection on batch 3 loses \(O(\ell)\) in expectation relative to the largest listed \(U\). The comparison is for the visible score. We only use \(nA\ge U\) for conversion to AP.

For \(d\le d_0\), if \eqref{eq:prefix-deficit} holds the baseline suffices in \eqref{eq:gain}. Otherwise with probability at least \(\alpha/2-o(1)\) at least \(\alpha R_*/4\) scales succeed and the testing bounds hold. Here we combine the failure probabilities by a union bound, without conditioning either test on the other. Either at least \(\alpha R_*/8\) successes are large or some success is small. Thus the list attains \(H+\Omega(R_*)\) with fixed positive probability in this case. Since \(\ell=o(R_-)\), \eqref{eq:gain} and \(n\OPT\le MH/b\) give excess \(\Omega(R_*/H)=\Omega(g_d/\ell)\) in both cases.

For \(d>d_0\), eventually \(d\ge L^{-1/8}\). Lemma~\ref{lem:frequency} and \(U\ge T_x\) give excess at least \(\Omega(d_0^2/\ell)-O(\ell/H)=\Omega(1/\ell)\) after validation. Here \(g_d\) is bounded in terms of \(d_0\). All constants, including \(v_0\) and then \(d_0>0\), were fixed before taking \(n\) large. Thus the same learner and a common starting \(n\) work for every \(d\in[0,D_*]\). Together with Appendix~\ref{app:mask} this proves the uniform rate.

\section{An Upper Bound from Hidden Groups}\label{app:mask}

Fix any \(c>0\) and give the learner \(m=\lfloor cn\rfloor\) complete records. It can simulate the reports from these data and independent coins. We construct laws with \(S_Y=p\) satisfying the two-sided marginal constraint. All estimates are uniform over \(0\le d\le D_*\).

\paragraph{Choosing the group probabilities.}
Write
\begin{equation}\label{eq:ordinary-weights}
 z=\min\{d,1-b\},\qquad x_-=1-z,\qquad
 f=\max\{1/\ell,\min\{2d/(p-1),b\}\},\qquad
 h=\log_2(M/f).
\end{equation}
For large \(n\), \(f\le b\le x_-\) and \(\log_2(1/b)\le h\le\log_2\ell+O_{D_*}(1)\).
In fact \(h\asymp_{p,D_*}g_d\). When \(f=1/\ell\), \(d=O_p(1/\ell)\) and \(h=\log_2\ell+O(1)\). When \(f=b\), \(d\ge 1-b\) and both factors are bounded above and away from zero. In between, \(f=2d/(p-1)\) gives \(h=\log_2(1/d)+O_{p,D_*}(1)\). The choice of \(f\) limits the value of an ordinary group even when intact records of that group are frequent.

Fix \(0<\varepsilon<1\). Publicly partition the items into \(s=\lfloor n/(p\ell^2)\rfloor\) groups of size \(p\) and \(N=n-ps\) background items. Choose a uniform set \(T\) of
\[
 q=\left\lfloor s\,2^{-(1+\varepsilon)hL/\ell}\right\rfloor
\]
groups once. Thus \(q=n^{1-o(1)}\), \(q/s=o(1)\) and \(s-q\ge p\) eventually. Call the groups in \(T\) special and the others ordinary. Conditional on \(T\), each independent record has the following law, where
\(x_{\rm bg}=1+p[(s-q)z-qd]/N\).
\begin{center}
\begin{tabular*}{\linewidth}{@{}l@{\extracolsep{\fill}}r@{}}
\toprule
Record & Probability \\
\midrule
One specified special group, intact & \(pM/n\) \\
One specified ordinary group, intact & \(pf/n\) \\
One uniform item independently from each of \(p\) distinct & \\
\quad uniformly chosen ordinary groups & \(p(s-q)(x_--f)/n\) \\
A uniform \(p\)-subset of the background & \(Nx_{\rm bg}/n\) \\
\bottomrule
\end{tabular*}
\end{center}
The probabilities sum to one. An ordinary item has inclusion probability \(pf/n+p(x_--f)/n\), so the three marginal weights are \(M,x_-,x_{\rm bg}\).
For \(d>0\), \(d/z\) is bounded and \(q/s=o(1)\). Thus
\(1\le x_{\rm bg}\le 1+psd/N\le M\), also at \(d=0\), and \(x_{\rm bg}=1+O_{D_*}(\ell^{-2})\).

\paragraph{Value of knowing the groups.}
Place the special groups consecutively first, followed by the background and then the ordinary groups. Each special pair has weight \(M/(p-1)\), so the \(j\)th special group contributes at least \(M/(2j)\) to \(P_w\).
The AP expansion \citep{ramaswamy2013} gives, for every \(T\),
\begin{equation}\label{eq:special-oracle}
 n\OPT\ge MH_{pq}+H_{pq+N}-H_{pq}+(p-1)MH_q/2
 \ge H+(M/b-1)H_q-O(\ell^{-2}),
\end{equation}
using \(H-H_{pq+N}=O(\ell^{-2})\) and \(H_{pq}\ge H_q\).

\paragraph{Conditioning on all records.}
Call a group eligible if no record spanning several groups contains an item from it. Let \(E\) count eligible groups and \(C_j\) count intact records of group \(j\). Given the ordered data \(\mathcal D\), every eligible \(q\)-subset gives the same likelihood to the cross-group records, since \(s-q\) is fixed. Background probabilities also agree. Thus
\[
 \Pr(T=T'\mid\mathcal D)\ \propto\ \prod_{j\in T'}(M/f)^{C_j}
 \quad\text{on eligible \(q\)-subsets \(T'\)}.
\]
If \(x_-=f\), no cross-group records occur and \(E=s\). In general each ordinary group is disqualified in one trial with probability \(p^2(x_--f)/n\le p^2/n\).
Hence \(\E[E\mid T]\ge(s-q)(1-p^2/n)^m=\Omega(s)\).
Replacing one trial changes at most \(2p\) eligibility indicators. Bounded differences give \(E\ge a s\) for some fixed \(a>0\) except with probability \(\exp[-\Omega(s^2/n)]\).

We need only the upper tail at the familiar maximum occupancy scale \citep{ott}. Here the cell probabilities can differ. With \(k=\lceil(1+\varepsilon/2)L/\ell\rceil\), a binomial union bound gives
\begin{equation}\label{eq:maximum-count}
 \Pr\{\max_j C_j>k\mid T\}
 \le n\bigl(\mathrm e cp(1+D_*)/k\bigr)^k
 \le 2^{-(\varepsilon/2-o(1))L}.
\end{equation}
The inclusion estimate for a fixed-size product law is standard \citep{chen00,yu12}. For completeness, on \(E\ge as,\ \max_j C_j\le k\), replace a given eligible group \(j\) in every hypothesis containing it. Each such hypothesis has \(E-q\) replacements, each with weight at least \(2^{-hk}\) times the original. Each hypothesis omitting \(j\) has \(q\) reverse choices. Summing weights gives
\begin{equation}\label{eq:inclusion-odds}
 \max_j\Pr(j\in T\mid\mathcal D)
 \le \frac{q}{E-q}\,2^{hk}
 \le 2^{-(\varepsilon/2-o(1))hL/\ell}=o(1/\ell).
\end{equation}
Ineligible groups have posterior probability zero.

\paragraph{Converting the posterior bound to an AP bound.}
Fix the data and the learner's coins. Bound each later reciprocal rank by the average of the two reciprocals. In the diagonal and within-group part of \(nA\) the coefficient of \(1/r_i\) is then \(M/b\) in a special group. In an ordinary group it is
\[
 x_-+(p-1)f/2\le 1+\frac{p-1}{2\ell}\ind_{\{f=1/\ell\}},
\]
because \((p-1)b/2=1-b\). Pairs from distinct ordinary groups have weight
\((x_--f)/[p(s-q-1)]\), by sampling both groups and then both items.
There are at most \(ps\) possible later endpoints, each with fewer predecessors than its rank. Thus these pairs contribute \(O(1)\) in total. Background pairs of weight \(x_{\rm bg}/(N-1)\) likewise contribute \(O(1)\), and all remaining cross-group weights vanish.

When \(f=1/\ell\) we have \(h\ge\log_2\ell\). Thus \eqref{eq:inclusion-odds}, the background bound and \(nA\le MH/b\) on exceptional data give \(\E[nA]\le H[1+o(h/\ell)]\) under the prior. Also
\(\log_2(n/q)=(1+\varepsilon)hL/\ell+O_p(\log\ell)\), so
\((H-H_q)/H=(1+\varepsilon+o(1))h/\ell\).
Divide by the common lower bound \eqref{eq:special-oracle} to bound the prior mean ratio. Some fixed \(T\) has ratio at most that mean. Taking the supremum over learners, then the uniform limit superior for each fixed \(\varepsilon\) and finally \(\varepsilon\downarrow0\), gives
\begin{equation}\label{eq:uniform-upper}
 (M/b)V_d(n,\lfloor cn\rfloor)-1
 \le (1+o(1))(1-b/M)h/\ell .
\end{equation}
This proves the upper bounds in Theorems~\ref{thm:stat} and~\ref{thm:robust} and the positive-budget upper bound in Corollary~\ref{cor:fixed}.

\section{What the Item Frequencies Alone Guarantee}\label{app:robust}

Only \(\sum_i x_i=n\) and \(0\le x_i\le M=1+d\) are needed for the marginal assumptions in this appendix. Items of weight zero are allowed. The argument applies whenever each independent nonempty report satisfies \(\E[Z_i/|Z|]=x_i/n\), even if every report is a singleton.

\begin{lemma}[Frequency order]\label{lem:frequency}
Let \(c_a>0\) be fixed. From \(m^{(a)}=\lfloor c_a n\rfloor\) independent draws with probabilities \(x_i/n\), order the items by decreasing count. Break positive ties by first appearance and list unseen items last by index. Uniformly for \(L^{-1/8}\le d\le D_*\), the resulting order \(\pi_F\) satisfies
\begin{equation}\label{eq:frequency-gain}
 \frac{\E T_x(\pi_F)}{n\OPT}\ge \frac bM+\Omega_{p,c_a,D_*}(d^2/\ell).
\end{equation}
\end{lemma}

\begin{proof}
Write \(m_a=m^{(a)}\) and \(C_i\) for the counts. We first compare the count order with uniform ties, including among the unseen, to randomized rules based on the counts. The comparison adapts the counter-scheme exchange argument \citep{hofri} and permutation averaging in distribution estimation \citep{os15} to reciprocal ranks. It concerns only \(T_x\).

Fix the multiset of weights and assign it uniformly to labels. Given \(C\), the posterior is proportional to \(\prod_i x_i^{C_i}\), with \(0^0=1\). If \(C_i\ge C_j\), pair assignments with \(x_i=a\ge z=x_j\) and their transpositions. Up to nonnegative common factors, their contribution to the difference in posterior means is
\[
 (a-z)(a^{C_i}z^{C_j}-z^{C_i}a^{C_j})\ge0.
\]
Thus posterior means follow count order, and an adjacent swap shows that ordering by these means maximizes posterior expected \(T_x\). For any rule whose output distribution relabels with the data, expected \(T_x\) is constant on the permutation orbit of \(x\). Consequently the count order with uniform ties dominates every such rule at each fixed \(x\), including the uniform order with mean \(H\).

Conditional on the counts, every compatible sample word is equally likely. Permuting labels with the same positive count preserves this law, giving uniform first-appearance orders within those ties. If \(V\) items occur, reordering the unseen suffix costs at most \(M(H-H_V)\). Since \(m_a^2\le V\sum_i C_i^2\),
\begin{equation}\label{eq:unseen-loss}
 \E[H-H_V]\le \E[n/V]\le
 \frac{n}{m_a^2}\E\sum_i C_i^2
 =\frac n{m_a}+\Bigl(1-\frac1{m_a}\Bigr)\frac{\sum_i x_i^2}{n}
 \le 2/c_a+M .
\end{equation}
The stated tie rule therefore loses at most \(O_{c_a,D_*}(1)\) in the comparison.

For analysis only, set
\[
 \begin{gathered}
 a=1+3d/4,\qquad z=1+d/2,\qquad \lambda_0=1/[8(1+D_*)],\\
 K_{\rm F}=\lfloor L/(64\ell)\rfloor,\qquad N_0=n\exp(-\lambda_0dK_{\rm F}),\qquad
 p_t=\Pr\{\operatorname{Bin}(m_a,t/n)\ge K_{\rm F}\}.
 \end{gathered}
\]
Uniformly in the stated range, \(dK_{\rm F}/\log L\to\infty\), \(d^2K_{\rm F}\to\infty\) and \(N_0=n^{1-o(1)}\).

\paragraph{Many high weights.}
Suppose at least \(N_0\) items have \(x_i\ge a\). Select items whose count reaches \(K_{\rm F}\). The mass at \(K_{\rm F}\), using \(\binom{m_a}{K_{\rm F}}\ge(m_a/K_{\rm F})^{K_{\rm F}}\), gives
\[
 p_a\ge (c_a/(2K_{\rm F}))^{K_{\rm F}}\exp[-2c_a(1+D_*)]\ge n^{-1/32},
\]
since \(K_{\rm F}\log_2 K_{\rm F}=(1/64+o(1))L\). Comparing masses at every count at least \(K_{\rm F}\) and using \(\log(a/z)\ge(a-z)/a\ge2\lambda_0d\) gives
\begin{equation}\label{eq:count-ratio}
 p_z/p_a\le(z/a)^{K_{\rm F}}(1-a/n)^{-m_a}\le C\exp(-2\lambda_0 dK_{\rm F}).
\end{equation}
The number selected with \(x_i\ge a\) has mean at least \(N_0p_a\ge n^{9/10}\) and variance at most its mean. Indeed, threshold indicators of distinct multinomial cells have nonpositive covariance \citep{dr98}. Given one count, the other count is binomial with a fixed rescaled probability and fewer trials as the given count increases.

By Chebyshev's inequality at least \(N_0p_a/2\) such items are selected except with probability \(4/(N_0p_a)\) or less. By \eqref{eq:count-ratio} and Markov's inequality at most \(N_0p_a e^{-\lambda_0 dK_{\rm F}/2}\) selected items have \(x_i\le z\), except with probability \(O(e^{-\lambda_0 dK_{\rm F}/2})\). Together the failure probability is \(o(d)\). On success the selected mean is at least \(1+d/3\), since the low fraction is \(o(d)\).

Compare with the rule that places a uniform ordered sample of \(q_0=\lfloor n^{3/4}\rfloor\) selected items first, then shuffles the rest uniformly. If too few qualify, shuffle all items. This rule commutes with relabeling. After any \(q_0\) items have been placed, the remaining mean is at least \(1-dq_0/(n-q_0)\). Thus on success the conditional expected diagonal score of the comparison rule is at least \(H+(d/3)H_{q_0}-o(1)\). On failure use nonnegativity. By \eqref{eq:unseen-loss}, \(\E T_x(\pi_F)\ge H+\Omega(dH)\), which implies \eqref{eq:frequency-gain} since \(n\OPT\le MH/b\) and \(d\) is bounded.

\paragraph{Few high weights.}
Otherwise every order satisfies
\[
 T_x\le MH-\tfrac d4(H-H_{\lceil N_0\rceil}),
 \qquad H-H_{\lceil N_0\rceil}\ge\lambda_0dK_{\rm F}-O(1).
\]
Hence \(n\OPT\le [MH-\Omega(d^2K_{\rm F})]/b\). The comparison with the uniform order gives \(\E T_x(\pi_F)\ge H-O(1)\). Subtracting \((b/M)n\OPT\) leaves \(\Omega(d^2K_{\rm F})\). Dividing by \(n\OPT\le MH/b\) proves \eqref{eq:frequency-gain}.
\end{proof}

\subsection{Proof of Corollary~\ref{cor:fixed}}

\paragraph{Positive linear budgets.}
For fixed \(c>0\), choose fixed \(c_a>0\) with \(B_pc_a<c\). The comparison pool of Appendix~\ref{app:inputs} supplies the draws of Lemma~\ref{lem:frequency} from the ordered reports. The fallback on pool failure costs at most \(O(He^{-\Omega(n)})\) on the \(nA\) scale. This gives a deterministic polynomial-time rule given the reports, using only extraction, counting and sorting. Since \(nA\ge T_x\), it attains excess \(\Omega(1/\ell)\) uniformly for any fixed \(0<\delta\le d\le D_*\), with constants allowed to depend on \(\delta\). Equation~\eqref{eq:uniform-upper} gives the reverse bound there, even with full records from the smaller two-sided class and \(S_Y=p\) almost surely.

\paragraph{No observations.}
For the first item \(i\) of an optimal order, the \(k=1\) term of \eqref{eq:def} gives \(J_x\ge x_i/4\). Thus
\[
 MH/b-n\OPT\ge (M-x_i)/b+(p-1)x_i/4\ge(p-1)M/4 .
\]
A uniform random order has \(\E[nA]\ge H\), giving excess at least \(b^2(p-1)/(4MH)\) over \(b/M\).

Conversely, take \(q=\lfloor n/(2pM)\rfloor\) disjoint groups of size \(p\). Return each intact with probability \(pM/n\), otherwise a uniform \(p\)-subset of the remaining items. The group weights are \(M\), and the remaining weights \(1-pqd/(n-pq)\) are nonnegative and at least \(1-d\). Placing the groups first gives
\[
 n\OPT\ge MH_{pq}+(p-1)MH_q/2\ge MH/b-O_{p,D_*}(1).
\]
Relabel uniformly. With no observations the learner's order is independent of this relabeling. The mean diagonal weight is one and every off-diagonal entry of \(w\) has mean \(1/(n-1)\), since the row sums equal \(x_i\) for full-size records. Hence
\[
 \E[nA]=H+(p-1)\frac{n-H}{n-1}\le H+p-1.
\]
The optimum is invariant under relabeling, so some fixed relabeling gives ratio at most \(b/M+O_{p,D_*}(1/H)\). This proves the no-observation claim. The positive-budget argument requires a positive lower bound on \(d\) for its \(1/\ell\) rate and makes no claim about sublinear budgets.

\section{Contracting the Sample Graph}\label{app:coarse}

We prove Theorem~\ref{thm:poly} for the learner in Algorithm~\ref{alg:poly}. Uniformly over \(0\le d\le D_*\), the target is
\begin{equation}\label{eq:bit-guarantee}
 \frac{\mathbb E A(\widehat\pi)}{\mathrm{OPT}}\ge \frac bM+\Omega_{p,\nu,c,D_*}(\eta),
 \qquad \eta=1/\lceil L^{1/3}\rceil .
\end{equation}
The learner uses the same searches without knowing \(d\), the marginal vector or an optimal prefix. We use the independent batches and comparison pools of Appendix~\ref{app:inputs}. All searches have finite budgets even on inputs with no witness. Skip a failed target. Use the first-appearance rule of Lemma~\ref{lem:frequency} for positive frequency ties and fixed index orders for all remaining ties.

\subsection{The Polynomial Construction}
\stage{1}{Build the batch-1 star multigraph, centering each nonsingleton report at its lowest-index item and retaining edge multiplicities. Enumerate connected sets up to the logarithmic size cutoff. On list overflow, skip both graph branches and retain the frequency and cyclic baseline orders.}
\stage{2}{For the large-set search, contract connected chunks after removing a spanning tree from each. Mark exceptional chunks and a packing of small dense unions, keeping marked rows in the walk. At each volume guess, generate candidates by sweeps or semidefinite search. Expand accepted sets before bucketing by item count. Reserve ranks for bucket representatives and complete the ranking by cyclic shifts.}
\stage{3}{For the small-set search, test the original list on padded pairs from batch 2, counting null trials. For each size, greedily pack disjoint passing sets. Produce an order for each cyclic shift of these sets.}
\stage{4}{Include the frequency order \(\pi_F\) from batch \(a\) and all cyclic shifts of the index order. Select among all candidate rankings on the original batch-3 reports using Lemma~\ref{lem:validation}.}

\subsection{Scale Parameters}
Set
\[
 \begin{gathered}
 L=\lceil\log_2(2n)\rceil,\quad \ell=\lceil\log_2(2L)\rceil,\quad
 \eta=1/\lceil L^{1/3}\rceil,\quad R_s=\lfloor L/65536\rfloor,\\
 k_0=\lfloor L/(64\ell)\rfloor,\qquad
 \beta=2^{-\lfloor(\log_2 L)/10\rfloor}.
 \end{gathered}
\]
For \(d\ge L^{-1/8}\) the frequency order suffices, as shown in Appendix~\ref{app:assemble}. In the graph analysis suppose \(d<L^{-1/8}\), so eventually \(d\le\bar d\) from Appendix~\ref{app:inputs}. The outer scales are \(t=2^{L-i}\), \(R_s<i\le2R_s\). A scale has a witness if some prefix \(S=S_k\) of a fixed population optimum \(\pi_*\) with \(t\le k<2t\) has
\begin{equation}\label{eq:prefix-witness}
              F(S)=X(S)-2e_w(S)\le(\epsilon_0/2)\eta t .
\end{equation}
Here \(0<\epsilon_0\le\min(1,\epsilon_G)\) will be reduced after the graph constants are chosen. The proof fixes the shortest such prefix before training. The learner knows only its scale \(t\). A failed scale contributes at least \(\epsilon_0\eta/8\) to \(J_x\) in \eqref{eq:def}, since \(\sum_{j=t}^{2t-1}1/[j(j+1)]=1/(2t)\). These intervals are disjoint. If \(J_x\ge R_s\epsilon_0\eta/32\), the cyclic baseline and \eqref{eq:gain} suffice after validation. Otherwise at least \(3R_s/4\) scales have witnesses.

\subsection{Surplus and Boundary Size on a Fixed Domain}
Fix such a prefix \(S\), and use its actual size \(k\) for all volume and boundary estimates. For sufficiently large \(n\),
\begin{equation}\label{eq:active-prefix}
                  k\ge n^{9/10},\qquad F(S)\le\epsilon k,\qquad
                  \epsilon=\epsilon_0\eta .
\end{equation}
The algorithm uses all visible stars. Each report contains item \(i\) with probability at most \(p x_i/n\), and contains \(i,j\) with probability \(p(p-1)v_{ij}/n\) for \(i\ne j\). It contributes at most \(p-1\) to the degree of each reported item and zero elsewhere. Its expected degree sum on \(S\) is at most \(p(p-1)Mk/n\). Since \(v\le w\) entrywise and \(w\) has row sums bounded by \(x_i\), the expected number of crossing star edges per trial is at most
\[
 \frac{p(p-1)}n\sum_{i\in S,j\notin S}v_{ij}
 \le\frac{p(p-1)}n F(S)\le\frac{p(p-1)}n\epsilon k .
\]
For either contribution \(Z\) from one report, \(0\le Z\le2(p-1)\), so \(\operatorname{Var}(Z)\le\mathbb E Z^2\le2(p-1)\mathbb E Z\). Applying Bernstein's inequality across independent reports gives total degree at most \(Ck\) and total crossing at most \(C\epsilon k\) with failure at most \(e^{-\Omega(k)}+e^{-\Omega(\epsilon k)}\), for a fixed sufficiently large \(C\) independent of \(\epsilon_0\). Degrees count multiplicity.

For the surplus estimate, consider the auxiliary subgraph formed from trials with \(S_Y=p\) and \(Y\subseteq S\). Let the number of such reports of length \(r\) be \(N_r=N_r(m^{(1)})\), and denote the components on \(S\), including isolated items, by \(\mathcal C=\mathcal C_{m^{(1)}}\). Replacing each report by its star preserves components. By the surplus bound of Appendix~\ref{app:inputs}, with failure at most \(\exp[-\Omega(k^2/n)]\),
\begin{equation}\label{eq:prefix-surplus}
       \mathcal B_{m^{(1)}}=\sum_{r=2}^p(r-1)N_r-k+|\mathcal C|
                  \ge\sigma k,\qquad 0<\sigma<1/4.
\end{equation}
Together these events have probability at least a fixed \(\kappa>0\) for each witness. Their definition uses information unavailable to the learner.

Use the star-graph counting bound \eqref{eq:false-witness} with a fixed maximum degree \(D\) chosen below. For any fixed \(0<\xi<1\) and large fixed \(N\), take \(\alpha>0\) small enough that the expected number of connected \(h\)-sets \(A\subseteq S\) of induced maximum degree at most \(D\), having at least \(h-1+\xi h\) internal star edges but \(a_v(A)<\alpha\), is at most \(|S|2^{-Nh}\). The threshold includes an extra edge even when \(0<\xi h<1\). By \eqref{eq:connected-count}, the expected total number of connected \(h\)-sets in the star graph is at most \(n C_L^h\). Indeed, each such set is connected in the co-occurrence graph.

Choose \(0<\gamma<1\) with \(\gamma\log_2 C_L<1/32768\), and put \(h_0=\lfloor\gamma L\rfloor\). List connected sets of sizes 2 through \(h_0\) by adding one neighbor at a time, starting from singletons and deduplicating at each size. Stop before storing more than \(n^4\) distinct sets in total. This explores every eligible set unless the cap is reached, by taking a tree order on the set. The uncapped expected list size is at most \(n2^{L/8192}\) eventually, so overflow has probability \(o(1)\). In that event skip the graph branches only.

For the \(\xi,\chi>0\) specified in the packing argument below, take \(N>4/\gamma\) large enough that \(\sum_{h\ge2} h2^{-Nh}<\kappa\chi/8\). Then, except with probability \(o(1)\), all eligible connected sets larger than \(h_0\) have \(a_v\ge\alpha\) by \eqref{eq:false-witness} with domain \([n]\), since \(n\sum_{h>h_0}2^{-Nh}=o(1)\). At each fixed \(S\), except with probability at most \(\kappa/8\), the sum of the sizes of violating smaller sets inside \(S\) is at most \(\chi k\) by Markov's inequality. Only the large-set density event is simultaneous over the full graph.

\subsection{Forest Removal and Contraction}

Use the graph constants
\[
 \mu_0=2^{-21},\quad\delta=2^{-24},\quad M_0=2^{30},\qquad
 \rho=\sigma\,2^{-24}.
\]
Take an integer \(D\) so large that, except with probability at most \(\kappa/8\) for fixed \(S\), the total degree in \(S\) of items of degree above \(D\) is below \(\rho k\). This follows from Markov since each degree is dominated by \( (p-1)\operatorname{Bin}(m^{(1)},p(1+\bar d)/n)\), with uniformly bounded exponential moment. Increase \(D\) to at least \(M_0\).

Choose an integer \(s>100M_0/\rho\) and set \(B=1+Ds\). Place high-degree items in singleton chunks. In every component of the induced graph of low-degree items, partition into connected chunks of sizes between \(s\) and \(B\), with at most one shorter chunk per component. To do so, root a spanning tree and process it from leaves to root. Combine a node with its child remainders (each of size below \(s\)) and finalize when size reaches \(s\). A possible root remainder gives the shorter chunk. Use fixed tie rules throughout.

Choose a spanning tree inside each chunk. Remove each such tree edge \textbf{once}, then contract its chunk. In the coarse matrix \(G_{\mathrm c}\), each remaining edge between chunks contributes one unit in both orientations. A remaining within-chunk edge contributes \textbf{two} to the diagonal of its chunk. Let \(m_i\) be the row sum, discarding zero rows from the walk. Total mass is at most \(2(p-1)c_1n\). Mark as forbidden all high-degree singletons, all short chunks and all chunks with \(m_i<M_0\). Positive-mass allowed chunks have
\begin{equation}\label{eq:chunk-masses}
             M_0\le m_i\le DB,\qquad s\le |C_i|\le B .
\end{equation}
Keep marked rows of positive mass and all transitions into them.

For a witness as in \eqref{eq:active-prefix}, write \(Q\) for the positive-mass chunks contained wholly in \(S\). If a chunk is split by \(S\), its internal tree uses a crossing edge, so there are \(O(\epsilon k)\) such chunks. They contain only low-degree items and have total degree \(O(\epsilon k)\). In the forest removed from the graph, the number of edges arising from the auxiliary subgraph is at most \(k-|\mathcal C|\). Each such edge is within one component of \(\mathcal C\) and the removed edges form a forest. Thus at least \(\sigma k\) auxiliary edges survive by \eqref{eq:prefix-surplus}, apart from the \(O(\epsilon k)\) incident to split chunks. Each surviving internal edge adds two to the volume, including an edge stored as a diagonal entry of weight two. Thus \(V\ge 2(\sigma k-O(\epsilon k))\ge\sigma k\) eventually. Zero rows contribute nothing. It follows that
\begin{equation}\label{eq:contracted-boundary}
 \sigma k\le V=m(Q)\le Ck,\qquad
                V-G_{\mathrm c}(Q,Q)=O(\epsilon k).
\end{equation}
The second inequality loses only original crossing edges and edges into split chunks. Because the multiplier in this O-bound can be large, impose the \textbf{final} witness condition \eqref{eq:active-prefix} with a fixed \(\epsilon_0>0\) sufficiently small that \(V-G_{\mathrm c}(Q,Q)\le\eta\sigma k/4\). All earlier choices of constants were uniform under this tightening.

\subsection{Small Witnesses or a Usable Coarse Set}
Low-mass chunks meeting the size cutoff in \(Q\) contribute at most \(M_0k/s<\rho k\). High-degree singletons in \(Q\) contribute at most \(\rho k\). We next treat short chunks in \(Q\).

Fix \(B_1>100DB/\rho\). Low-degree components meeting \(S\) but not contained in it number at most the number of crossing edges, so the degree of their one possible short chunk per component is \(O(DB\epsilon k)=o(k)\) in total. For low-degree components inside \(S\) of size above \(B_1\), the same total is at most \(DBk/B_1<\rho k\). It remains to consider low-degree components inside \(S\) of size at most \(B_1\). Among them, if there is short-chunk mass at least \(10\rho k\), then their total original connected excess is at least \(3\rho k\). Indeed the incident edges to high-degree vertices total at most \(\rho k+O(\epsilon k)\), by splitting the high-degree endpoints inside/outside \(S\). Within each such component of size \(h\), after removing the chunk trees there are precisely
\[
 E_{\rm int}-h+\#\mathrm{chunks}
 = [E_{\rm int}-(h-1)] +(\#\mathrm{chunks}-1)
 \le [E_{\rm int}-(h-1)]+h/s
\]
remaining edges, contributing twice to the mass. This proves the excess bound. Thus the components with at least \(\rho h\) excess cover at least \(\rho k/D\) items, since excess is at most \(Dh\). They are disjoint and listed for large \(n\). Otherwise the total initially forbidden mass inside \(Q\) is at most \(16\rho k\).

Independently of these cases, greedily pack disjoint connected sets of allowed chunks \(\mathcal U\) with \textbf{expanded} size \(\le h_0\) and \(G_{\mathrm c}(i,\mathcal U)\ge\mu_0 m_i\) for all \(i\in \mathcal U\), including singleton coarse vertices with loops. Such objects are enumerable by the original small list. A connected set of chunks expands to a connected original set using its trees. Test unions of whole chunks and their internal rows explicitly. Mark this additional union \(\mathsf{H}_0\) without changing the matrix. In the case of initially forbidden mass at most \(16\rho k\), if \(m(\mathsf{H}_0\cap Q)\ge\rho k\), intersect each packed set with \(Q\) and split into residual connected components. Their total ordered internal mass is at least
\[
           \mu_0 m(\mathsf{H}_0\cap Q)-[V-G_{\mathrm c}(Q,Q)].
\]
Put \(v_0=m(\mathsf{H}_0\cap Q)\ge\rho k\). Ignoring pieces of ordered density below \(\mu_0/2\) costs at most \(\mu_0 v_0/2\). Thus the remaining ordered mass is at least \(\mu_0 v_0/2-[V-G_{\mathrm c}(Q,Q)]\ge\mu_0\rho k/4\) eventually by \eqref{eq:contracted-boundary}. For every remaining connected piece \(U\) with \(j\) chunks and \(h\) original items, \(m(U)\ge M_0 j,\ h\le Bj\). Its original internal edge count is at least
\begin{equation}\label{eq:tree-surplus}
             h-j+G_{\mathrm c}(U,U)/2\ \ge h-j+\mu_0 M_0j/4\ \ge h-1+h/B .
\end{equation}
The total size of these pieces is at least \(\mu_0\rho k/(4D)\), since the ordered residual mass is at most \(D\) times the number of items.

Now specify \(\xi=\min(\rho,1/B)\) for the list bound above, and \(\chi=\mu_0\rho/(100D)\). In either small-witness case the small-violation bound leaves at least \(\chi k\) original items covered by disjoint connected sets in \(S\) of sizes from 2 to \(h_0\), with \(a_v\ge\alpha\). Instead of checking the unknown density against \(\alpha\), the learner tests the full list of small sets on fresh pairs (Appendix~\ref{app:assemble}). Unless the list overflows, it performs both the coarse construction and the small-list test, without knowledge of \(Q\).

In the remaining case the combined forbidden mass in \(Q\) is at most \(17\rho k\). By maximality, any nonempty set of allowed chunks outside \(\mathsf{H}_0\) of expanded size at most \(h_0\) has \(G_{\mathrm c}(U,U)<2\mu_0 m(U)\). Otherwise iteratively prune a row below \(\mu_0 m_i\), which removes less than \(2\mu_0 m_i\) ordered mass, and take a surviving connected component. A loop is counted once in the row matrix, so the argument includes singleton chunks.

\subsection{Returning to Dyadic Targets}
Use the outer sizes from \eqref{eq:prefix-witness}, \(t=2^{L-i}\) for \(R_s<i\le2R_s\). When \eqref{eq:prefix-witness} holds use its actual prefix size \(k\in[t,2t)\) for \eqref{eq:active-prefix}--\eqref{eq:tree-surplus}. At each outer size the learner tries all dyadic targets
\[
                t'\in[\sigma t/2,2Ct].
\]
There are a bounded number of them. In the absence of a small witness, in the analysis take \(t'=2^{\lfloor\log_2 V\rfloor}\). Since \(\sigma k\le V\le Ck\) and \(t\le k<2t\), this choice lies in the stated range and satisfies \(t'\le V<2t'\). The learner enumerates the range without observing \(V\). For each target restart from the frozen coarse graph and initial marks, including \(\mathsf{H}_0\). Use the initial set of marks as \(\mathsf{H}\). The population set \(Q\) has
\begin{equation}\label{eq:volume-witness}
       t'\le V=m(Q)<2t',\qquad V-G_{\mathrm c}(Q,Q)\le\eta t',\qquad
       m(Q\cap\mathsf{H})/V\le17\rho/\sigma .
\end{equation}
Here \eqref{eq:contracted-boundary} was tightened to \(\eta\sigma k/4\). The unknown \(k\) and \(V\) are used only in the analysis. At a witnessing guess, the chain of inequalities is
\[
 t\le k<2t,\qquad \sigma k\le V\le Ck,\qquad t'\le V<2t',
 \qquad \frac{\sigma}{2}\le \frac{t'}{t}\le 2C .
\]
All enumerated guesses satisfy the last inequality, whether or not a witness exists.

\subsection{Choice of Constants and Scales}
First fix \(p,\nu,c,D_*\) and the four batch coefficients, then \(C,\sigma,\kappa\) for the fixed-prefix event. Take the degree bound \(D\), chunk bounds \(s,B,B_1\) and \(\rho\)-dependent cut tolerances as above, where \(\rho=\sigma 2^{-24}\) is fixed before \(D\). Use \eqref{eq:connected-count} for \(C_L,\gamma\), then \(\xi,\chi\) for \(N\), then \eqref{eq:false-witness} for \(\alpha\). Shrink \(\epsilon_0\) after these fixed choices. All constants used by the algorithm can be fixed rationally, taking conservative bounds in the strict inequalities. No real-valued channel probabilities or population weights are needed at run time. The outer endpoint \(t\), actual prefix size \(k\), and guessed volume \(t'\) play different roles. Since \(t\le2^{L-R_s}\), even \(2Ct\le n\) eventually.

\subsection{The Graph Used for Localization}
Use the guess \(t'\) throughout Appendices~\ref{app:walk}--\ref{app:bit}. Let \(\mathcal V\) be the set of positive rows of \(G_{\mathrm c}\). Write \(m_i\) for row mass, \(\mathsf{M}=\operatorname{diag}(m)\) on \(\mathcal V\) and \(m(U)=\sum_{i\in U}m_i\). The sans-serif symbols \(\mathsf{M},\mathsf{H},\mathsf{F}\) denote the mass matrix, the marked set and the expansion factor, respectively. In the deterministic search \(U\) denotes a set of chunks and \(v\) a seed when used as an index. The masses are integers at least one and sum to \(O(n)\). The weighted inner product is \(\langle a,b\rangle=\sum_i m_i a_i b_i\), with associated weighted 1- and 2-norms. A diagonal entry counts once in \(G_{\mathrm c}(U,U)=\sum_{i,j\in U}(G_{\mathrm c})_{ij}\). Define
\begin{equation}\label{eq:graph-parameters}
 \begin{gathered}
 \lambda=2^{-16},\quad\tau=2^{-12},\quad \delta=2^{-24},\qquad
 a_0=\lceil\log_2(2/\eta)\rceil,\qquad T=4\lceil16L+a_0/\eta\rceil,\\
 \theta=\eta T,\quad f=\lceil1024\theta\rceil,\quad \mathsf{F}=2^f,\qquad K_0=\lfloor2^{-25}/\eta\rfloor .
 \end{gathered}
\end{equation}
Here \(T=\Theta(L),\ f=\Theta(L^{2/3})=o(L)\), \(\log T=o(\theta)\) and \(\mathsf{F}^{2^{24}}\le t'\le n\) eventually. Here \(n\) always counts the original items.

\subsection{Two Possible Outputs}
The procedure in Appendix~\ref{app:walk} either returns newly swept chunks of volume between \(\delta t'\) and \((\delta+4/\lambda)t'\), or constructs small regions for a single semidefinite feasibility problem in Appendix~\ref{app:round}. This second procedure returns one or several sets of chunks. Only outputs passing the following tests enter the large-set list. Check positive mass, absence of initial marks and \(G_{\mathrm c}(U,U)\ge4\lambda m(U)\) on every output. On failure at a target continue to the next target. The proof only requires successful searches at the promised targets.

\section{Localizing a Set While Retaining Marked Vertices}\label{app:walk}

Let \(W=\mathsf{M}^{-1}G_{\mathrm c}\) be the non-lazy walk and \(K=(I_{\rm id}+W)/2\). Retain all rows, including marks. These operators are reversible and contract the weighted 1- and 2-norms. Restart from the prescribed marks at every new target.
For the current partition \(U=\mathcal V\setminus \mathsf{H},\mathsf{H}\) use coordinate projections \(\Pi_U,\Pi_{\mathsf{H}}\). Write \(w\) for a walk vector and \(\mathbf e_v\) for the coordinate vector of seed \(v\). From every seed \(v\in\mathcal V\) enumerate the projected prefixes
\[
 w=\Pi_{\sigma_j}W \Pi_{\sigma_{j-1}}\cdots W \Pi_{\sigma_0}\delta_v,\quad
 \delta_v=\mathbf e_v/m_v,\qquad 0\le j<T,\quad \sigma_i\in\{U,\mathsf{H}\}.
\]
The binary visit pattern, or word, records whether each vertex visited is marked, starting with the seed. At a prefix ending in \(U\), test \(g=\Pi_U W w\) for
\begin{equation}\label{eq:sweep-test}
 \|g\|_2^2\ge128\lambda\|w\|_2^2,\qquad
 \|g\|_2^2>\|w\|_1^2/t'.
\end{equation}
On success add a block \(C\subset U\) from the sweep below to \(\mathsf{H}\), restart, and stop either when newly swept volume reaches \(\delta t'\) or when there are no successes. The block satisfies
\begin{equation}\label{eq:swept-block}
 0<m(C)<4t'/\lambda,\qquad
 G_{\mathrm c}(i,C)\ge4\lambda m_i\quad (i\in C),\qquad
 G_{\mathrm c}(C,C)\ge 15\lambda m(C).
\end{equation}
Here \(G_{\mathrm c}(i,C)=\sum_{k\in C}(G_{\mathrm c})_{ik}\). If connected blocks are needed one may choose one connected component attaining at least the final average in \eqref{eq:swept-block}.

Indeed, set \(r=\|g\|_2/\|w\|_2>0\) locally and \(u=rw+g\). The row bound and reversibility give
\[ r\le1,\qquad \|u\|_1\le2\|w\|_1 . \]
Also \(\|g\|_2^2\le\|u\|_2^2\le4\|g\|_2^2\) and
\[
 \langle u,W u\rangle\ge 2r\|g\|_2^2\ge (r/2)\|u\|_2^2 .
\]
For \(Y_z=\{i:u_i^2\ge z\}\), \(z>0\), Cauchy--Schwarz on the smaller and larger factors of \(u_i u_k\) gives
\[
 \int_0^\infty G_{\mathrm c}(Y_z,Y_z)\,dz
  =\sum_{ik}(G_{\mathrm c})_{ik}\min(u_i^2,u_k^2)
  \ge\frac{\langle u,W u\rangle^2}{2\|u\|_2^2}
  \ge16\lambda\|u\|_2^2 .
\]
The integrated weight of levels of mass at least \(4t'/\lambda\) is bounded by their integrated vertex mass. Such levels have \(\sqrt z\le c_{\rm lev}=\lambda\|u\|_1/(4t')\), so this cost is at most
\(\sum_i m_i\min(u_i^2,c_{\rm lev}^2)\le c_{\rm lev}\|u\|_1<\lambda\|u\|_2^2\) by \eqref{eq:sweep-test}. Thus a smaller nonempty level has ordered density at least \(15\lambda\). Repeatedly delete a vertex of current internal row less than \(4\lambda m_i\). Each deletion costs less than \(8\lambda m_i\) in ordered mass, so a nonempty remainder obeys \eqref{eq:swept-block}. A first deletion strictly increases the surplus over \(15\lambda\) times the remaining mass, ruling out deletion of the whole set.

Each of at most \(n\) restarts examines polynomially many words. The vectors have polynomial rational bit sizes by common-denominator multiplication. Level sorting compares rational numbers plus rational multiples of the same square root \(r\), by signs and squaring. All block tests use rational entries.

If newly swept volume reaches \(\delta t'\), return the union of the new blocks. Each is disjoint and has \eqref{eq:swept-block}. Otherwise freeze \(\mathsf{H}\), including the newly swept blocks. For a promised target in \eqref{eq:volume-witness},
\begin{equation}\label{eq:residual-witness}
 t'\le V<2t',\quad V-G_{\mathrm c}(Q,Q)\le\eta t',\qquad
 m(Q\cap \mathsf{H})/V\le 17\rho/\sigma+\delta<2^{-14}.
\end{equation}
In this case the proof uses the full walk, including transitions through marked vertices.

At termination let \(R_j\) be the sum of the word operators of length \(j\) transitions containing at most \(j/4\) symbols \(\mathsf{H}\) among \textbf{all \(j+1\) positions}. Reversal preserves that constraint, so \(R_j\) is self-adjoint. For every \(T/4\le j\le T\) and every \(v\in\mathcal V\),
\begin{equation}\label{eq:walk-decay}
                         \|R_j\delta_v\|_2\le(T+1)/\sqrt{t'}.
\end{equation}
To see this, group paths by their first \(U\)-to-\(U\) transition for which \(\|g\|_2\le\|w\|_1/\sqrt{t'}\). Each such path is assigned once, at its first qualifying transition. For one prefix through that child, the sum over allowed suffixes is dominated entrywise by \(W^l g\), with \(l\) steps remaining. Its norm is at most \(\|w\|_1/\sqrt{t'}\) since \(W\) contracts the 2-norm. At a given depth the eligible parents have total 1-norm at most one, by domination by the full column of \(W\) at that depth and weighted 1-norm contraction. Summing all depths costs at most \(j/\sqrt{t'}\).

In each remaining word at least \(j/2\) of its transitions are \(U\)-to-\(U\). Failure of \eqref{eq:sweep-test} makes each of these contract the 2-norm by at most \(\sqrt{128\lambda}\), and all other steps are contractions. Each seed has norm \(m_v^{-1/2}\le1\). The triangle inequality bounds the combined contribution by
\[
 2^{j+1}(128\lambda)^{j/4}
 \le 2^{2-5j/4}\le 2^{2-4L}\le1/\sqrt{t'} .
\]
Here \(j\ge T/4\ge16L\). This proves \eqref{eq:walk-decay}, including words that visit \(\mathsf{H}\) and then leave it.
Define
\[
                 N=\sum_{j=T/4}^{T}2^{-T}\binom{T}{j}R_j .
\]
For every \(s\in\mathbb Z_{\ge0}\), \eqref{eq:walk-decay}, reversibility of \(K\), and its row bound imply
\begin{equation}\label{eq:walk-convolution}
 \frac{(N^2K^s)(v,i)}{m_i}\le (T+1)^2/t'.
\end{equation}
Indeed \(N^2(v,i)/m_i=\langle N\delta_v,N\delta_i\rangle\), and right multiplication by \(K^s\) preserves the density bound. This step does not require commutation of \(N\) with \(K\).

A word of \(j\le T\) transitions has its last parent at depth at most \(T-1\), covered by \eqref{eq:sweep-test}. Each of the two factors \(N\) uses only words of length at most \(T\). For the remaining \(s\) steps, the identity \(\sum_i m_i K^s(i,k)=m_k\) preserves the bound for every nonnegative integer \(s\).

\subsection{A Chain Used Only in the Proof}
On the unknown witness \(Q\) set
\[
 \varepsilon_i=1-K(i,Q),\qquad \widetilde K=K_{Q,Q}+\operatorname{diag}(\varepsilon),\qquad \pi_i=m_i/V .
\]
The reflected chain \(\widetilde K\) is stochastic, reversible with stationary law \(\pi\) and positive semidefinite, since \(2\widetilde K-I_{\rm id}\) is a reversible stochastic matrix. We have \(0\le \varepsilon_i\le1/2\) and \(2\sum_{i\in Q}m_i \varepsilon_i=V-G_{\mathrm c}(Q,Q)\le\eta t'\).

Start at stationarity. The starting vertex remains the color of the path. At vertex \(i\) distinguish an identity step of mass \(1/2+\varepsilon_i\) from a non-lazy transition to \(k\in Q\) of mass \(W(i,k)/2\), including any loop. The identity step adds \(\log(1+2\varepsilon_i)\) to a running log likelihood and a non-lazy move adds zero.

\subsection{Filtering Paths under the Comparison Chain}

Discard a path when this running total exceeds \(\log\sqrt{\mathsf{F}}\). A surviving prefix has likelihood at most \(\sqrt{\mathsf{F}}\) times its ambient \(K\)-probability, distinguishing the two types of steps. The untrimmed stationary chain has expected increment per step at most
\[
 \sum_i\pi_i(1/2+\varepsilon_i)\log(1+2\varepsilon_i)\le 2\sum_i\pi_i\varepsilon_i\le4\eta .
\]
Through time \(4T\) Markov bounds the discarded probability by \(16\theta/\log\sqrt{\mathsf{F}}\le1/(32\log 2)<3/64\).

At time \(2T\) additionally require at least \(T/4\) non-lazy steps and at most \(T/16\) visits to \(\mathsf{H}\) in each of the two \(T\)-step segments, including both endpoints of each segment. There is no such test after \(2T\).

\stage{1}{Under \(K\), the choice of step type uses a fair coin. By the likelihood bound the probability of dropping for too few non-lazy steps is at most \(2\sqrt{\mathsf{F}}\exp(-T/8)<1/256\) eventually, since \(\log \mathsf{F}=o(T)\).}
\stage{2}{The expected number of visits over the two segments in the untrimmed chain is \(2(T+1)m(Q\cap \mathsf{H})/V\), counting the shared endpoint twice. The probability of excessive visits is at most \(32(1+1/T)2^{-14}<1/256\) eventually.}

A surviving segment projects onto a word of \(j\ge T/4\) non-lazy steps with at most \(T/16\le j/4\) marked positions. At the shared endpoint the marks are fixed, so \(\Pi_A\Pi_B=\mathbf{1}_{\{A=B\}}\Pi_A\) for \(A,B\in\{U,\mathsf{H}\}\). Summing over identity placements thus gives domination by \(N^2\) under \(K\) for the two segments. Let \(y_{u,v}(i)\) be the surviving mass at vertex \(i\) from starting vertex \(v\), divided by \(\pi_i\). For \(i,v\in Q\) and \(2T\le u\le4T\), use \eqref{eq:walk-convolution} with \(s=u-2T\) to obtain
\begin{equation}\label{eq:reflected-mass}
 \begin{aligned}
 0\le y_{u,v}(i)
 &\le\sqrt{\mathsf{F}}\,\pi_v\frac{(N^2K^{u-2T})(v,i)}{\pi_i}
 \le \mathsf{F}\pi_v V/t' ,\\
 y_{u,v}(i)&\le \mathsf{F}\,\pi_v K^u(v,i)/\pi_i,\qquad
 \sum_v y_{u,v}(i)\le 1 .
 \end{aligned}
\end{equation}

We used \((T+1)^2\le\sqrt{\mathsf{F}}\) eventually. Dropping the extra constraints gives the second bound, and stationarity gives the sum bound. For \(q_j=\pi_j\) define the entropy
\[
 D_u=\sum_{i,j}\pi_i y_{u,j}(i)\log(y_{u,j}(i)/q_j).
\]

Use zero summands for zero entries. We have \(D_{2T}\le\log(128\mathsf{F})\) since \(V<2t'\), and \(D_u\ge-2/e\) since \(\sum q_j=1\). After \(2T\), first propagate by \(\widetilde K\), then delete the paths exceeding the likelihood budget. Reversibility gives propagated columns \(\widetilde K y_{u,j}\).

For a nonnegative random variable \(Z\) of mean \(\bar z>0\),
\[
 \mathbb E[Z\log Z]-\bar z\log\bar z
 \ge\mathbb E(\sqrt Z-\sqrt{\bar z})^2\ge\operatorname{Var}(\sqrt Z).
\]
Indeed \(z\log z-z+1\ge(\sqrt z-1)^2\) follows from \(r\log r-r+1\ge0\) with \(r=\sqrt z\). The case \(\bar z=0\) is immediate. Apply the inequality under each row of \(\widetilde K\) and use stationarity. Propagation decreases entropy by at least
\[
 \sum_j\langle\sqrt{y_{u,j}},(I_{\rm id}-\widetilde K^2)\sqrt{y_{u,j}}\rangle_\pi
 \ge \sum_j\langle\sqrt{y_{u,j}},(I_{\rm id}-\widetilde K)\sqrt{y_{u,j}}\rangle_\pi
 =:D'_u .
\]

Removing mass \(\delta_u\) from propagated entries raises the entropy by at most \(\delta_u\log(1/\delta_u)\). This follows because \(z\log(z/q)\) is superadditive on nonnegative arguments and the log-sum inequality applies to the removed entries with weights \(\pi_i q_j\) summing to one. Since total loss is at most one, concavity gives total increase at most \(2[1+\log(2T)]\).

Put \(b_{u,j}=\sqrt{y_{u,j}/V}\), extended by zero outside \(Q\). Write \(\mathcal E_1(z)=z^\top(\mathsf{M}-G_{\mathrm c})z\). On \(Q\), \(2(I_{\rm id}-\widetilde K)=I_{\rm id}-W_{Q,Q}-2\operatorname{diag}(\varepsilon)\), so
\[
 \sum_j{\cal E}_1(b_{u,j})
 \le 2D'_u+2\sum_i\pi_i \varepsilon_i\le 2D'_u+4\eta .
\]
Telescope and average. For some common \(u\in[2T,4T)\),
\begin{equation}\label{eq:entropy-step}
 \sum_j {\cal E}_1(b_{u,j})
 \le\frac{\log(128\mathsf{F})+2/e+2[1+\log(2T)]}{T}+4\eta
 \le 2^{12}\eta .
\end{equation}
The last inequality uses \(f\le1024\eta T+1\) and \(\log T=o(\eta T)\).

At that time put \(h_j=(b_{u,j}-\sqrt{2^{-20}q_j/t'})_+\). Truncation contracts pair differences and decreases missing-row terms, so \eqref{eq:entropy-step} also holds for \(h_j\). Before truncation the surviving trace is at least \(1-3/64-2/256\). The loss on truncation is at most \(2\sqrt{2^{-20}(\sum_j q_j)V/t'}\le1/32\) by Cauchy--Schwarz. Consequently
\begin{equation}\label{eq:vector-bounds}
 \frac9{10}\le\sum_j\|h_j\|_m^2\le1,\qquad
 \sum_j h_j(i)^2\le1/V,\qquad
 \sum_j\max_i h_j(i)^2\le 5\mathsf{F}/t' .
\end{equation}

For the last inequality, \(b_{u,v}(i)^2\le \mathsf{F}\pi_v/t'\). The algorithm constructs, for all \(v\in\mathcal V\) and \(2T\le u<4T\), the regions
\begin{equation}\label{eq:walk-regions}
        I_{u,v}=\{i\in\mathcal V: K^u(v,i)/m_i\ge 2^{-20}/(t'\mathsf{F})\}.
\end{equation}
The second bound in \eqref{eq:reflected-mass} implies \(\operatorname{supp}(h_v)\subseteq I_{u,v}\). Summing the row of \(K^u\) gives \(m(I_{u,v})\le2^{20}t'\mathsf{F}\le \mathsf{F}^2t'\) eventually. All regions use integer powers of the frozen rational matrix. No knowledge of \(Q\), the retained paths or the witness time enters their construction.

\section{Several Output Volumes from a Single Semidefinite Solution}\label{app:round}

The input at this stage is the frozen graph from Appendix~\ref{app:walk}, with final marked set \(\mathsf{H}\). The matrix \(X\) below is local to the search, and \(\vartheta\) is its weighted trace. Treat each nonempty region \(I_{u,v}\) as an indexed block, even when two regions coincide. Extend all regional matrices by zero outside their own support. Find one rational feasible point for
\begin{equation}\label{eq:joint-program}
\begin{gathered}
 X=\sum_I X_I,\qquad X_I\succeq0,\quad X_I\ge0\ \text{entrywise},\qquad
 \sum_I\max_i (X_I)_{ii}\le64\mathsf{F}/t',\\
 1/4\le\vartheta=\operatorname{tr}(\mathsf{M}X)\le3,\quad
 m^\top X m\le2^{11}t',\qquad E=\operatorname{tr}((\mathsf{M}-G_{\mathrm c})X)\le2^{18}\eta,\\
 X_{ii}\le8/t',\qquad \sum_{i\in \mathsf{H}}m_iX_{ii}\le1/64 .
\end{gathered}
\end{equation}

The order of coordinates in each block is fixed. Nonnegativity in \eqref{eq:joint-program} is entrywise, in addition to positive semidefiniteness. The average in \eqref{eq:entropy-step} is taken after summing over all colors. At the same time \(u\) for all \(v\), put \(X_{I_{u,v}}=h_vh_v^\top\), using zero blocks elsewhere. The support is in \(Q\cap I_{u,v}\) by \eqref{eq:walk-regions}. The algorithm includes every time and seed. The weighted trace \(\operatorname{tr}(\mathsf{M}X)\) lies in \([0.9,1]\). The block peaks sum to at most \(5\mathsf{F}/t'\) and the energy is at most \(2^{12}\eta\). By \eqref{eq:volume-witness}, \eqref{eq:residual-witness} and \eqref{eq:vector-bounds},
\[
 m^\top X m=\sum_v(m^\top h_v)^2\le V\sum_v\|h_v\|_m^2\le V<2t',
 \qquad X_{ii}\le1/V\le1/t' .
\]
Here \(t'\) denotes the volume guess, so \(t'\le V<2t'\). The marked contribution \(\sum_{i\in \mathsf{H}}m_i X_{ii}\) is at most \(m(\mathsf{H}\cap Q)/V\le2^{-14}\). These margins suffice for the finite procedure in Appendix~\ref{app:bit}.

\subsection{Diagonal Levels on One Solution}
Maintain a fresh mask \(\mathsf{R}=\varnothing\) of selected chunks at this target. It never changes the walk or the feasible point.
While \(m(\mathsf{R})<\delta t'\), forbid \(\mathsf{H}\cup \mathsf{R}\). For each nonzero \(X_I\), write \(a_i=(X_I)_{ii}\) locally and \(\rho_{ij}=(X_I)_{ij}/\sqrt{a_i a_j}\) for positive diagonals. These correlations lie in \([0,1]\). For each \(x>0\) form the allowed level \(U=\{i\in I\setminus(\mathsf{H}\cup \mathsf{R}):a_i\ge x\}\). Let \(\omega=m(U)\) be the level volume and define
\[
 D_U=\sum_{i,j\in U:\rho_{ij}\ge 1-2^{24}\eta}(G_{\mathrm c})_{ij},\qquad
 B_U=\sum_{i,j\in U:\rho_{ij}>\eta}m_i m_j .
\]
There is a nonempty such level satisfying
\begin{equation}\label{eq:diagonal-level}
              D_U\ge \omega/64,\qquad B_U\le 2^{17}t' \omega/\eta.
\end{equation}

To see this, integrate in \(dx\) and sum over blocks. The integral of \(\omega\) is at most \(\vartheta\le3\). Before masking, the integrated internal ordered mass is at least \(\vartheta-E-\sqrt{2\vartheta E}\). In fact \(\sum_{I,i,j}(G_{\mathrm c})_{ij}\|v_{I,i}-v_{I,j}\|^2=2E\), where \(v_{I,i}\) are Gram rows. Replacing each endpoint average by the smaller diagonal costs at most \(\sqrt{2\vartheta E}\) by Cauchy--Schwarz on the differences and sums of row norms. The loss to low correlations is at most \(E/(2^{24}\eta)\le1/64\), since
\[
 \sum_{I,i,j}(G_{\mathrm c})_{ij}\sqrt{a_i a_j}(1-\rho_{ij})\le E.
\]
Zero rows give zero. Masking loses at most \(2\sum_{i\in \mathsf{H}\cup \mathsf{R}}m_iX_{ii}\le2(1/64+8\delta)\) by the aggregate diagonal bound. Thus the integral of \(D_U\) exceeds \(1/8\) eventually.

The integrated correlated-pair mass satisfies
\[
 \sum_I\int B_U\,dx\le \eta^{-1}m^\top X m\le2^{11}t'/\eta ,
\]
by \(\min(a_i,a_j)\rho_{ij}\le(X_I)_{ij}\) and entrywise nonnegativity. The levels failing the first condition in \eqref{eq:diagonal-level} cost at most \(3/64\) of integrated \(D_U\). Those failing the second cost at most \(2^{-6}\), since \(D_U\le \omega\). The sum is below \(1/8\). Enumerate midpoints between consecutive distinct diagonal values including zero. Use rational squaring for correlation tests. Require \(\omega>0\) and take the first passing level in fixed order.

\subsection{Three Output Rules}
\stage{1}{If \(\omega\le t'\), add \(U\) to \(\mathsf{R}\) and repeat on the same solution. On reaching \(m(\mathsf{R})\ge\delta t'\), output \(\mathsf{R}\) and stop this target. The mass is at most \((1+\delta)t'\). Constituents are disjoint and have \(G_{\mathrm c}(U,U)\ge \omega/64\).}
\stage{2}{If \(t'<\omega\le2^{4K_0}t'\), output \(U\) alone and stop this target.}
\stage{3}{If \(\omega>2^{4K_0}t'\), discard the incomplete \(\mathsf{R}\) and use the following construction on \(U\).}
In each case \(\omega\le \mathsf{F}^2t'\) by \eqref{eq:walk-regions}. At most \(n\) nonempty levels are chosen in sequence. All rules exclude the initial marks.

\subsection{Several Thresholds from One Large Level}
For \(a=1,\ldots,K_0\), use the threshold \(z=\sqrt{a}\), and write \(q_a=\Pr(Z\ge\sqrt{a})\) for a standard normal \(Z\). For \(a=1,2,3\), the respective expected volume shares are approximately \(15.87\%\), \(7.86\%\) and \(4.16\%\). In this argument \(Y\) denotes a set of chunks. Take a standard Gaussian vector \(g\) and the unit Gram directions \(u_i=v_{I,i}/\sqrt{a_i}\) of this level. The random set for analysis is \(Y=\{i\in U:\langle g,u_i\rangle\ge z\}\). Put \(q=q_a\), \(w_0=q\omega\). All analytic estimates that follow are conditional on the coarse graph and the chosen level.

For a pair with correlation \(\rho\ge1-2^{24}\eta\), conditioning on the first normal being at least \(z\) gives joint probability at least \((q/8)\exp[-(1-\rho)z^2]\ge q/16\). In fact, for \(\rho<1\) integrate a standard normal from \(z\sqrt{(1-\rho)/(1+\rho)}\) to one unit above that value. For \(\rho=1\) the joint probability is \(q\). Here \(2^{24}\eta a\le1/2\). Thus by \eqref{eq:diagonal-level}
\begin{equation}\label{eq:projected-mean}
            \mathbb E G_{\mathrm c}(Y,Y)\ge q\omega/1024=4\tau w_0,\qquad
            \mathbb E m(Y)=w_0 .
\end{equation}

For \(0\le\rho\le\eta\), the joint tail \(p_\rho\) satisfies
\begin{equation}\label{eq:joint-tail}
 p_\rho\le
 \frac{(1+\rho)^2}{2\pi a\sqrt{1-\rho^2}}\exp[-a/(1+\rho)]
 \le 2^{13}q^2 .
\end{equation}
The first inequality is the bivariate specialization of \citet[Eq.~(I)]{savage62}. Use the tangent plane to the convex negative log density at \((z,z)\), then integrate the resulting product of two exponentials on \([z,\infty)^2\). For the second use \(q\ge e^{-a/2}/[16(1+\sqrt{a})]\), \((1+\sqrt{a})^2/a\le4\), \(\rho\le1/2\), and \(\rho a\le1\). The scalar lower bound follows by integrating on \([z,z+1/(1+z)]\). In particular \(q\ge2^{-2a-4}\) since \(1+\sqrt{a}\le2^a\) for positive integer \(a\). The pairs with \(\rho>\eta\), including the diagonal, have joint tail at most \(q\). Combining the two ranges of correlations gives

\begin{equation}\label{eq:volume-moment}
 \mathbb E[m(Y)^2]\le 2^{13}w_0^2+q B_U
 \le 2^{13}w_0^2+2^{17}t' w_0/\eta\le 2^{14}w_0^2
\end{equation}
eventually, uniformly in \(a\), since \(w_0>2^{2K_0-4}t'\) and \(\eta^{-1}=O(K_0)\). In particular none of these target volumes is below \(t'\).

\subsection{A Rational Objective}
For each threshold index \(a\), enumerate dyadic \(s\) from one to the first power of two at least the total positive volume. With \(G_{\mathrm c}\) the coarse adjacency matrix, use
\begin{equation}\label{eq:rounding-payoff}
       \mathcal H_s(Y)=G_{\mathrm c}(Y,Y)-\tau m(Y)
                  -\frac{\tau}{2^{16}s}m(Y)^2 .
\end{equation}

There is a guess with \(s/2<w_0\le s\), since \(1<w_0\le m(\mathcal V)\). Hence by \eqref{eq:projected-mean}--\eqref{eq:volume-moment},
\[
 \mathbb E\mathcal H_s(Y)\ge(11/4)\tau w_0>(11/8)\tau s .
\]
For each \(a,s\) use the deterministic procedure in Appendix~\ref{app:bit} to lose at most \(\tau/8\) in absolute value. Retain the returned set from each call that has actual objective at least \(\tau s\). At least one passes at the indicated guess per \(a\). For every retained set, \(G_{\mathrm c}(Y,Y)\le m(Y)\) gives
\begin{equation}\label{eq:rounding-output}
       G_{\mathrm c}(Y,Y)\ge\tau m(Y),\qquad \tau s\le m(Y)<2^{16}s/\tau .
\end{equation}
Use these volume tests and the general output checks even for a target without a witness. Count items only after expanding the chunks. For every permitted chunk, \(m_i\le D|C_i|\) by its original degree bound \(D\). A retained set from the indicated guess satisfies \(q_a\omega\le s<2q_a\omega\). By \eqref{eq:chunk-masses} and \eqref{eq:rounding-output} the expanded set of original items \(Y_{\rm sites}\) has
\[
 \frac{\tau}{D}q_a\omega\le |Y_{\rm sites}|<
           \frac{2^{17}B}{\tau M_0}q_a\omega  .
\]
Both factors are independent of the target and \(a\).

\subsection{What This Stage Guarantees}
At a target satisfying \eqref{eq:volume-witness}, either the sweeps or the first two rules give a volume between \(\delta t'\) and \(\max(2^{4K_0},\delta+4/\lambda)t'\), or the last rule gives at least one volume in each of the above bands. For \(a\le K_0\) the band centers are all above \(t'\) and at most \(\mathsf{F}^2t'\). Appendix~\ref{app:bit} gives the finite arithmetic behind the search. Appendix~\ref{app:assemble} counts the number of distinct sizes that can be credited across targets.

\section{Deterministic Computation with Rational Inputs}\label{app:bit}

\subsection{A Finite Search for \texorpdfstring{\eqref{eq:joint-program}}{the Joint Program}}
Abandon a call with no nonempty region. Take independent upper triangular entries as coordinates of total dimension \(d_0\le n^5\). There are \(O(nT)\le n^3\) blocks eventually. Total row mass and the largest entry of \(G_{\mathrm c}\) are \(O_{p,c}(n)\). Check observable size and dimension bounds before search.

Add \(n^{-30}(I_{\rm id}+\mathbf{1}\mathbf{1}^\top)\) to each block of the analytic witness. The Euclidean ball of radius \(\xi=n^{-34}\) around this point \(o\) lies in \eqref{eq:joint-program}. A perturbation in the ball changes entries by at most \(\xi\), each block in operator norm by at most \(n\xi\), preserving both kinds of positivity. The peak sum changes by at most \(3n^{-30}n^3\). Each scalar linear functional changes by \(O_{p,c}(n^{-30}n^5 n^2)< n^{-20}\), including both orientations of an off-diagonal. These changes fit the margins for \eqref{eq:joint-program}, since \(\mathsf{F}/t'\ge 1/n\), \(V\ge t'\), \(t'\le n\) and \(\eta\gg n^{-20}\).
Start at \(y=0\) and accept only a trial point passing all tests exactly.
For a failed maxima test, choose a maximizing diagonal in each block and
separate by their sum. For the positive semidefinite test, take Schur
complements at positive diagonal pivots. A negative diagonal gives a
negative quadratic form. If all remaining diagonals vanish and an off-diagonal
is nonzero, a sum or difference of the two coordinate vectors gives one.
A zero residual passes. Lift any negative direction by back substitution,
giving a rational separating inequality in the independent entries.
Reduce rational results by gcd at every step, including back substitution.
After clearing the common denominator, a \(j\)-row minor with \(b_1\)-bit
entries has at most \(jb_1+O(j\log(j+1))\) bits by the determinant expansion.
For \(r\) pivots let \(\Delta_k\) be the leading minor of order \(k\) in
pivot order after clearing denominators, with \(\Delta_0=1\). At step \(k\) each Schur
entry is a bordered minor divided by \(\Delta_{k-1}\). Dividing the row by
its pivot \(\Delta_k/\Delta_{k-1}\) gives a common denominator \(|\Delta_k|\).
Since the nonpivot coordinates are \(0,\pm1\), Cramer's rule gives the
lifted coordinates a common denominator \(|\Delta_r|\). Thus all partial
sums in row \(k\) of back substitution share the denominator
\(|\Delta_k\Delta_r|\). Each numerator is a sum of \(O(n)\) signed products
of minors.
Temporary sums and products of two reduced operands use polynomial space.
This convention also applies to the rational Gram factorization. All pivots are
of polynomial bit length. The other tests are linear. A violated constant
inequality permits immediate failure.

Normalize an inward separating normal \(b\) to \(\|b\|_\infty=1\).
Truncate toward zero on a fixed dyadic mesh of width at most
\(\xi/(100d_0)\), obtaining \(b'\). Update
\(y\leftarrow y+(\xi/d_0)b'\). Positivity and the trace bound give
\(|(X_I)_{ik}|\le3<8\) throughout the feasible set.
Thus initially \(\|o-y\|_2\le8\sqrt{d_0}\). While this holds, the ball gives
\[
 b\cdot(o-y)\ge\xi\|b\|_2\ge\xi,\qquad
 |(b-b')\cdot(o-y)|\le 8\xi/100 .
\]
Since \(\|b'\|_2^2\le d_0\), squared distance drops by at least
\(0.8\xi^2/d_0\) per failed test. This preserves the distance bound and
forces success within \(\lceil100d_0^2/\xi^2\rceil\) steps when the ball
exists. Otherwise the call may fail at the budget. Use the coarsest dyadic
mesh meeting the stated bound, so all updates share a denominator of
polynomial bit length. The step budget bounds numerator growth even on
failed calls. Neither the witness nor the center enters the algorithm.
\subsection{Coordinates for \texorpdfstring{\eqref{eq:rounding-payoff}}{the Rounding Payoff}}
Use rational symmetric elimination \(X_I=\mathsf L\mathsf D\mathsf L^\top\), with permutations if
needed and zero residual rows omitted. For each positive pivot \(a/b\),
expand \(ab\) in binary. Each even exponent gives one square, and an odd
exponent gives two equal squares at the next lower exponent. Dividing the
square roots by \(b\) expresses \(a/b\) as a sum of rational squares.
Splitting the corresponding column of \(\mathsf L\) accordingly gives a rational
Gram representation of polynomial dimension \(D_G\) and polynomial bit size,
by the same minor bounds as in the feasibility algorithm. Test inclusion as
\(\langle g,v_{I,i}\rangle\ge \sqrt{a\,a_i}\).
Here \(g\) is the standard Gaussian vector of \eqref{eq:projected-mean}, \(v_{I,i}\) is a rational Gram row, \(a_i=\|v_{I,i}\|^2\), and \(a\) is the threshold index. Retain the unnormalized form of each threshold. Since total mass is \(O_{p,c}(n)\), \(s\ge1\), the absolute coefficient sum of the linear combination of single and pair indicators is \(O_{p,c}(n^2)\), at most \(C_0=2^{20}n^5\) eventually.

\subsection{Conditional Expectations at Finite Precision}

Let \(\delta_{\rm num}=\tau/[1024 C_0(D_G+1)]\) be the numerical tolerance.
Fix the Gaussian coordinates one at a time. For any fixed prefix of rational
values use the product law of the remaining coordinates to define the
conditional payoff. With all other coordinates fixed, each single or pair
event is an interval in the next coordinate, possibly a singleton, empty
or unbounded. Clip a standard normal to \([-4/\delta_{\rm num},4/\delta_{\rm num}]\) and
round on an equal rational grid of width at most \(\delta_{\rm num}/8\).
The probability of disagreement is at most
\(4\delta_{\rm num}/8+\delta_{\rm num}^2/16<\delta_{\rm num}\), by the density bound near both endpoints
and the second moment in the two tails. Averaging over the remaining
coordinates shows that the best grid value loses at most \(C_0\delta_{\rm num}\).

To compare grid choices evaluate each single or pair separately. Subtract
the known rational means from the thresholds. The remaining two linear
forms have rational variances \(v,w\) and covariance \(c\), all local to this calculation. When \(v>0\)
their joint law is represented by
\[
 \left(\sqrt v\,Z_1,\ \frac{c}{\sqrt v}Z_1+
                  \sqrt{w-c^2/v}\,Z_2\right)
\]
for independent standard normals \(Z_1,Z_2\). If a variance is zero its
form is constant. Rank one uses just one normal. For a pair \(i,j\) with
\(v>0\), write \(1/\sqrt v=\sqrt v/v\). At a rational grid point the second comparison
uses at most three radicals, \(\sqrt v,\sqrt{w-c^2/v},\sqrt{a\,a_j}\),
and the first uses at most two. Reducing squares leaves at most eight
squarefree monomials with rational coefficients. Determine
the sign of \(b_0+b_1\sqrt r\), \(r>0\), recursively from the signs of \(b_0,b_1\)
over the remaining radicals. For opposite signs compare \(b_0^2\) with
\(rb_1^2\), retaining equality. Each recursion removes a radical, so a
constant number of rational operations on polynomially many bits suffices.
This also handles arbitrarily small nonzero
pivots and residual variances.

For each marginal integrate on \([-4/\delta_{\rm num},4/\delta_{\rm num}]\) with equal rational
cells of width at most \(\delta_{\rm num}^2/128\). Use midpoint density times width
with nonnegative rational density estimates of absolute error at most
\(\delta_{\rm num}^2/128\). The standard density has derivative bounded by one, so
the total absolute marginal mass error, including tails, is at most
\[
 (8/\delta_{\rm num})\,2\delta_{\rm num}^2/128+\delta_{\rm num}^2/16<\delta_{\rm num} .
\]
One may assign the exact tails to the end cells for the comparison with
the rounded law and omit them in the computed weights. For two marginals
the product mass error is at most \(2\delta_{\rm num}+\delta_{\rm num}^2\). Rounding the two
coordinates costs at most \(2\delta_{\rm num}\) by the interval argument. Thus every
computed probability has error at most \(6\delta_{\rm num}\), uniformly over the
conditional means and covariances.

For explicit density estimates, use the Taylor polynomial for \(e^{-y}\)
at zero, \(0\le y\le8/\delta_{\rm num}^2\). The error after \(k\) terms is at most
\(y^k/k!\le(ey/k)^k\). Take \(k\ge48/\delta_{\rm num}^2\) with
\(2^{-k}\le\delta_{\rm num}^2/1024\). Truncating the alternating series
for \(\arctan(1)\) after \(N=\lceil8192/\delta_{\rm num}^2\rceil\) terms
and multiplying by four gives \(\pi\) to within \(4/(2N+1)\).
The product of the first \(N\) odd integers gives a common denominator
of \(O(N\log(N+1))\) bits. Since \(x\mapsto1/\sqrt{2x}\) is 1-Lipschitz
on \([2,4]\), rational bisection to precision \(\delta_{\rm num}^2/2048\)
in \(O(1+\log(1/\delta_{\rm num}))\) steps gives total error below
\(\delta_{\rm num}^2/1024\) for \(1/\sqrt{2\pi}\). Multiplication and clipping
negative density estimates to zero meet the stated accuracy. The grids
may use the smallest integer cell counts meeting the width bounds.
All computations take polynomially many bit operations in the input length and \(1/\delta_{\rm num}\), both polynomial in \(n\). Only one- and two-dimensional sums are evaluated.

Choosing the best approximate conditional value loses at most \((1+2\cdot6)C_0\delta_{\rm num}\) per coordinate. For the payoff \(\mathcal H_s\) of \eqref{eq:rounding-payoff}, the total loss is
\[
    13D_GC_0\delta_{\rm num}=\frac{13\tau D_G}{1024(D_G+1)}<\tau/8 .
\]
At the indicated guess \(s\ge1\), the returned payoff exceeds \((11s-1)\tau/8\ge5\tau s/4\). Hence it passes the exact \(\tau s\) test. Check \eqref{eq:rounding-output} using rational arithmetic, including \(G_{\mathrm c}(Y,Y)\ge\tau m(Y)\ge4\lambda m(Y)\). Each call has a polynomial cap, including on inputs with no promised witness.

\section{Counting Sizes, Ordering Items and Validating the Result}\label{app:assemble}

\subsection{Population Weight at Expanded Sizes}
For every set of chunks \(\mathcal U\) returned by Appendices~\ref{app:walk} and~\ref{app:round}, require positive mass, no initial marks and
\[
       G_{\mathrm c}(\mathcal U,\mathcal U)\ge4\lambda m(\mathcal U).
\]
The sweeps guarantee ordered density at least \(15\lambda\) by \eqref{eq:swept-block}, ordinary levels at least \(1/64\), and Gaussian outputs at least \(\tau=16\lambda\). Split \(\mathcal U\) into components of the coarse support for analysis. Components of ordered density below \(2\mu_0\) account for at most \(2\mu_0 m(\mathcal U)\) internal mass. The other components have combined volume at least \((4\lambda-2\mu_0)m(\mathcal U)\), since ordered internal mass is at most volume. Each expands to more than \(h_0\) items by maximality of the small packing and has the surplus in \eqref{eq:tree-surplus}.

Let \(A\) be the expansion of \(\mathcal U\). For every permitted chunk \(C_i\), \(m_i\le D|C_i|\) by the original degree bound. The dense components thus cover at least \((4\lambda-2\mu_0)m(\mathcal U)/D\) items. Their expansions are disjoint and have maximum degree at most \(D\). On the simultaneous large-set event in Appendix~\ref{app:coarse}, each has \(v\)-weight at least \(\alpha/2\) times its size. Summing and using \eqref{eq:chunk-masses} gives
\[
 \frac{m(\mathcal U)}D\le |A|\le\frac{B m(\mathcal U)}{M_0},
 \qquad e_v(A)\ge c'|A|,\qquad
 c'=\frac{\alpha(4\lambda-2\mu_0)M_0}{2DB}>0.
\]
This conclusion holds after selection for every output passing the tests, even from a target without a witness.

Suppose \(d<L^{-1/8}\) and \(J_x<R_s\epsilon_0\eta/32\). At each of the at least \(3R_s/4\) witnessed scales, the joint surplus and cut event including the total degree bound has probability at least \(\kappa\). The high-degree and small-set exceptions each cost at most \(\kappa/8\). Let \(Z_s\) count scales satisfying all these local bounds. Then \(\mathbb E Z_s\ge3\kappa R_s/8\). Since \(Z_s\le R_s\),
\[
 \mathbb E Z_s/R_s\le 3\kappa/16+
 \Pr\{Z_s\ge3\kappa R_s/16\},\qquad
 \Pr\{Z_s\ge3\kappa R_s/16\}\ge3\kappa/16 .
\]
Intersect with the global large-set event and absence of overflow, losing only \(o(1)\) probability. This uses no independence across scales. If any success supplies disjoint small witnesses, the small-set argument below applies. Otherwise \(\Omega(L)\) different scales give large outputs.

\subsection{Counting Dyadic Buckets}
Keep one representative \(A_j\) per occupied bucket \(2^j\le |A_j|<2^{j+1}\) satisfying
\[
                \lceil n^{1/4}\rceil\le2^j,\qquad 2^{j+3}\le n/L^3 .
\]
Use fixed ties. Every guess satisfies \(\sigma t/2\le t'\le 2Ct\), so \(\log_2 t'\) differs from \(\log_2 t\) by at most a constant. In the case of \(\Omega(L)\) successful large-set scales, at least one of the following cases accounts for \(\Omega(L)\) of them.

\stage{1}{A sweep, an accumulation of small levels or a single moderate level returns volume between \(\delta t'\) and \(\max(2^{4K_0},\delta+4/\lambda)t'\). The bucket index lies in an interval of width \(4K_0+O(1)\) starting at \(\log_2 t-O(1)\). A fixed index can serve only \(O(1+K_0)\) scales, giving \(\Omega(L/K_0)\) distinct buckets.}
\stage{2}{For each oversized level, the relevant sizes are within fixed factors of \(q_a\omega\) for \(1\le a\le K_0\) by \eqref{eq:rounding-output} and the expansion bounds. Translate the standard normal density by \(\sqrt{a+1}-\sqrt a\). Its ratio to the original density on the first tail is at most \(e^{-1/2}\), so \(q_{a+1}/q_a\le e^{-1/2}\). Each bucket captures only \(O(1)\) indices \(a\) for that scale. Each scale supplies \(\Omega(K_0)\) buckets, between \(\log_2 t-O(1)\) and \(\log_2 t+2f+O(1)\). A fixed bucket can serve at most \(O(f)\) scales.}

All credited buckets eventually meet the cutoffs since \(L-2R_s\le\log_2 t\le L-R_s\), while \(f+K_0+\log L=o(R_s)\). Thus the number \(B'\) of occupied eligible buckets satisfies
\[
       B'=\Omega(\min\{L/K_0,LK_0/f\})=\Omega(L^{2/3}).
\]

\subsection{Reserving Ranks for Large Sets}
Visit the buckets in increasing order. Place the previously unplaced items of \(A_j\), in index order, at the start of the rank interval \([2^{j+1},2^{j+2})\). There is room for all of them. Let \(\mathcal I\) consist of the positions occupied this way. Fill the other positions in increasing rank order with the remaining items, trying every cyclic shift of their index order.

Each \(A_j\) lies within the first \(2^{j+2}\) positions, even if representatives overlap. For prefixes \(S'_i\) of any completed ranking, telescoping gives
\[
       P_v=\frac{e_v([n])}n+\sum_{i=1}^{n-1}\frac{e_v(S'_i)}{i(i+1)} .
\]
The disjoint intervals \([2^{j+2},2^{j+3})\) each contribute at least \(c'2^j(2^{-j-2}-2^{-j-3})=c'/8\). On the other hand, the sum of reciprocal ranks in \(\mathcal I\) is at most \(B'\), giving a diagonal loss of at most \(dB'\) there. By the upper bucket cutoff, \(|\mathcal I|\le n/L^3\). The remaining items have mean marginal weight at least
\[
           \frac{n-M|\mathcal I|}{n-|\mathcal I|}
                =1-O_{D_*}(L^{-3}).
\]
Averaging over completions puts this mean at each unreserved rank. Thus some completion satisfies
\[
 U\ge H+\left(\frac{(p-1)c'}8-d\right)B'-O_{D_*}(H/L^3)
       \ge H+\Omega(L^{2/3})
\]
when the large-set count holds, since \(d<L^{-1/8}\). Reserving only these positions avoids charging a loss of \(dH\), which could exceed the target gain.

\subsection{When Small Sets Cover Many Items}
Condition on successful extraction as in Appendix~\ref{app:inputs}. If a scale supplies disjoint small witnesses, fix one such family using only batch 1 and the population for analysis. It covers at least \(\chi k\ge\chi t\) original items before testing. Some \(2\le h\le h_0\) has at least \(\chi t/h_0^2\) disjoint \(h\)-sets with \(a_v\) at least \(\alpha\). Test all listed sets against batch 2, counting a pass at \(k_0\) or more internal pair reports. Let \(m^{(2)}=\lfloor c_2n\rfloor\). A set with \(a_v=z\) has count \(\operatorname{Bin}(m^{(2)},zh/n)\).

At \(z=\alpha\), write \(p_h\) for the tail probability and \(v_h=m^{(2)}\alpha h/n\ge c_2\alpha h/2\). Lower the mean to \(\min(v_h,k_0)\) and take the mass at \(k_0\). Since \(\binom{m^{(2)}}{k_0}\ge(m^{(2)}/k_0)^{k_0}\) and \(1-x\ge e^{-2x}\) for \(0\le x\le1/2\), for all sufficiently large \(n\),
\[
 p_h\ge[\min(1,v_h/k_0)]^{k_0} e^{-2k_0}\ge n^{-1/16}.
\]
For \(z<\beta\), the binomial upper tail at \(k_0\) is at most \((e m^{(2)}\beta h/(n k_0))^{k_0}\). Dividing by the preceding lower bound gives
\[
 \Pr_z({\rm pass})/p_h\le
 \big[e^3\max\{\beta/\alpha,c_2\beta h_0/k_0\}\big]^{k_0}
 \le 2^{-L/1024} .
\]
Indeed the maximum is \(O(L^{-1/10}\ell)\). Taking logarithms to base two, the exponent is bounded above by
\[
 k_0[-(\log_2 L)/10+\log_2\ell+O(1)]=-(1/640+o(1))L .
\] Call a passing set low-density if \(a_v<\beta\). Averaging over both batches, the expected list bound of Appendix~\ref{app:coarse} gives at most \(np_h2^{L/8192-L/1024}\) low-density passing sets of size \(h\). Markov and a union bound over sizes give at most \(np_h2^{-L/2048}\) simultaneously except with probability \(o(1)\).

Conditional on successful extraction and batch 1, counts for the disjoint witnesses are multinomial cells. Conditioning on one cell count makes the probability of another cell passing nonincreasing in that count. Thus pass indicators have nonpositive pairwise covariance. Chebyshev gives at least \(\chi t p_h/(2h_0^2)\) passing witnesses with conditional failure \(o(1)\). This comparison does not condition on any other proposal failing.

\subsection{Packing and Cyclic Shifts}
For each size, greedily pack a maximal disjoint collection of passing sets, using fixed ties. A selected set meets at most \(h\) disjoint witnesses. At the witnessing size there are therefore at least
\[
        D_h\ge\frac{\chi t p_h}{2h_0^3}\ge n^{4/5}
\]
selected sets. Since \(t\ge n2^{-2R_s}\) and \(2R_s\le L/32768\), the fraction of selected sets with \(a_v\) below \(\beta\) is at most
\[
          (2h_0^3/\chi)\,2^{2R_s-L/2048}=o(1).
\]
Use all cyclic shifts of the ordered blocks with an arbitrary fixed within-block order, appending all remaining items. For block position \(j\), a block with \(a_v\ge\beta\) contributes at least \((\beta h/2)/(jh)=\beta/(2j)\) in \(P_v\) from its internal pairs. Over all shifts, each block occupies each position once. Thus some shift has
\[
  P_v\ge (1-o(1))\frac{\beta}{2}\sum_{j=1}^{D_h}\frac1j
   =\Omega(\beta L)=\Omega(L^{9/10}).
\]
For this shift \(T_x\ge H-dH\), with \(dH=O(L^{7/8})=o(\beta L)\). Consequently \(U\ge H+\Omega(L^{9/10})\). The witness family, its size index and the densities enter only the proof.

\subsection{List Size and Finite Arithmetic}
Each small size contributes at most \(\lfloor n/h\rfloor\) shifts. There are at most \(n\) large-set completions, \(n\) shifts of the full index order and one frequency order. The total number of candidates is therefore at most
\[
        2n+1+\sum_{h=2}^{h_0}\lfloor n/h\rfloor\le nh_0+2n+1 .
\]
Even on list overflow, the frequency order and full index shifts remain. Freeze the list before batch 3. The estimator of Lemma~\ref{lem:validation}, with \(B_{\rm val}=\lceil L^3\rceil\), uses the original reports. For sufficiently large \(n\), \(B_{\rm val}\le n\), so its scores can be compared using the common denominator \(p!\,m^{(3)}n!\) of \(O(n\log n)\) bits.

The bounded comparison pools, capped enumeration and greedy packing take polynomial time. In particular, each stored set has at most \(n\) one-item extensions to check. Each of \(O(L)\) volume guesses uses at most \(n\) restarts, \(n\) seeds per restart and \(2^{O(T)}=n^{O(1)}\) binary visit patterns per seed. The finite feasibility search and conditional expectations in Appendix~\ref{app:bit} have polynomial bit complexity including on unsuccessful targets. Powers, integer roots and dyadic cutoffs can all be evaluated with integer comparisons. In the finite initial range where a prescribed range is ill-defined, use the index order.

\subsection{Selection on Independent Reports}
Let \(\mathcal L\) denote the candidate list under successful extraction. The cyclic index orders give \(\max_{\pi\in\mathcal L}U(\pi)\ge H\) on every input, since their mean \(T_x\) is \(H\). By Lemma~\ref{lem:validation},
\[
 \mathbb E[nA(\widehat\pi)]\ge\mathbb E U(\widehat\pi)
      \ge \mathbb E\max_{\pi\in\mathcal L} U(\pi)-O(\ell).
\]
This includes the negligible expected cost of extraction failure. When \(d\ge L^{-1/8}\), Lemma~\ref{lem:frequency} and \(U(\pi_F)\ge T_x(\pi_F)\) imply
\[
 \frac{\mathbb E A(\widehat\pi)}{\mathrm{OPT}}\ge
 \frac bM+\Omega(d^2/\ell)-O(\ell/L)
 \ge \frac bM+\Omega(L^{-1/3}),
\]
using \(n\mathrm{OPT}\ge H\) and \(L^{-1/4}/\ell\gg L^{-1/3}\).

For \(d<L^{-1/8}\), if \(J_x\ge R_s\epsilon_0\eta/32\), the term \(b(p-1)J_x/M\) in \eqref{eq:gain} is \(\Omega(L^{2/3})\), while \(\mathbb E U(\widehat\pi)-H\ge-O(\ell)\). Otherwise the large-set or small-set construction gives \(\max_{\pi\in\mathcal L}U(\pi)\ge H+\Omega(L^{2/3})\) with probability at least \(3\kappa/16-o(1)\). On all other lists the cyclic baseline remains. Hence \(\mathbb E U(\widehat\pi)\ge H+\Omega(L^{2/3})\) in this case. Applying \eqref{eq:gain} and \(n\mathrm{OPT}\le MH/b=O(L)\) proves \eqref{eq:bit-guarantee} uniformly over the prescribed radii. The search and validation rules are the same in every case.

\section{Information Lost by Component Summaries}\label{app:summary}

\begin{proposition}[Final component summary]\label{prop:summary}
In the exact two-positive model under balance there is a subsequence with \(m=20n\) on which every rule given just the labeled vertex partition into sample components and each component's edge count (including multiplicity) has a worst-law AP ratio at most
\begin{equation}\label{eq:summary-bound}
                    2/3+O(\log\log n/\log n).
\end{equation}
This is the final summary, without access to earlier summaries.
\end{proposition}
The total cycle rank is at least \(19n\) deterministically. Even a rule adapted to the prior below is covered. No incidence list, per-vertex degree or vertex-to-edge map is given. The upper bound concerns this one budget and this summary only.

\subsection{Law and Score}

Let \(a\in\mathbb N\) tend to infinity and set \(h=a^6,\ q=2^a,\ n=qh,\ \epsilon=1/a\). Uniformly hide a partition into \(q\) labeled groups of size \(h\). Conditional on it, each trial independently samples a uniform group and uniform distinct pair therein with probability \(1-\epsilon\), otherwise a uniform distinct pair from all \(n\) vertices. Hence \(x_i=1\) and
\[
 w_{ij}=(1-\epsilon)\mathbf{1}_{g_i=g_j}/(h-1)+\epsilon/(n-1)
 \quad(i\ne j),\qquad \Pr(\{i,j\})=2w_{ij}/n .
\]
The symmetric matrix has zero diagonal and unit row sums. For ranks \(r_i\), \(nA=H_n+P,\ P=\sum_{i<j}w_{ij}/\max(r_i,r_j)\). The order listing the hidden groups consecutively gives \(P_*\ge(1-\epsilon)H_q/2=H_n/2-O(\log a)\) by charging group \(j\) at denominator \(jh\). Every law in this prior has the same optimum by a relabeling. It suffices to bound prior-averaged \(P\) for a summary-based order.

\subsection{One Merged Component}

In the first \(10n\) trials retain just the trials using the within-group mechanism. In any group a subset of size \(h/10\le s\le h/2\) has probability at most
\[
 \exp[-20(1-\epsilon)s(h-s)/(h-1)]
\]
of no crossing. A union bound over \(q2^h\) choices gives failure \(o(n^{-2})\). Thus each group has a connected core of more than \(0.9h\) vertices. Otherwise the largest component or an accumulation of smaller ones gives a prohibited cut, taking the complement if needed.

Use only the uniform-noise trials of the remaining \(10n\) trials to join the cores. Conditional on the cores, the probability that a fixed \(j\) of them have no noise edge to the other cores is at most \(\exp(-8\epsilon h j)\) for \(1\le j\le q/2\), by their volumes. Summing with \(\binom qj\le q^j\) gives \(o(n^{-2})\). The resulting unique largest component contains more than \(0.9h\) vertices from each group. Each outside component therefore contains at most \(0.1h\) from each group. All estimates below use the original fixed number of trials, without conditioning the remaining edges on the good event.
\subsection{Few Exceptional Outside Vertices in Every Group}

Write \(K=\lceil4\ln h\rceil\). Outside the largest component mark as bad all components of size greater than \(K\) and all components with a cycle, counting a parallel pair as a cycle. With failure probability \(o(n^{-2})\), each hidden group has at most \(2h/a^2\) vertices in bad components. Here are details of the tail bound.

Fix the hidden partition. Consider a family of \(\ell\) disjoint components of sizes \(k_i\), each meeting a specified hidden group, each having at most \(0.1h\) items from any one group. Put \(s=\sum k_i\le n\). For each proposed component \(Y\), \(w(Y,Y^c)\ge0.85|Y|\) eventually. One trial violates at least one component cut with probability at least \(0.85s/n\), since a crossing trial contributes to at most two cuts. Witness connectivity by a spanning tree for each set. We may also require one extra internal edge per set for cyclic sets. All witness trials are distinct and at most \(s\) in total. The other at least \(19n\) trials must respect the cuts, at cost at most \(e^{-16s}\).

For a tree of size \(k\), choose a root in the specified group in at most \(h\) ways. For a fixed root the total tree cost over sets, trees, and witness assignments is at most
\[
              40^{k-1}\frac{k^{k-2}}{(k-1)!}\le(40e)^k .
\]
Indeed each edge costs at most \(20n(2/n)w_{ij}\) in the sum over trial assignments. Index the other \(k-1\) vertices, sum the products of weights outward from the root using row sums one, and divide by the number of indexings. For \(k=1\) take tree cost one. In the cyclic case an extra edge costs at most \(40k^2/h\) since \(\max w_{ij}\le2/h\). Ignoring disjointness in the weight sum is legal after applying the uniform cut bound to disjoint witnesses.

For all \(k_i>K\), \(h^\ell\le e^{s/4}\). There are at most \(2^s\) ordered compositions of \(s\). The probability of such a family with \(s\ge h/a^2\) is at most \(\sum_{s\ge h/a^2}2^s e^{s/4}(40e)^s e^{-16s}\), negligible even after summing over groups. For cyclic sets of size at most \(K\), the extra edge factor cancels the \(h\) from each root. Count unordered families by dividing the ordered count by \(\ell!\). For any fixed \(\ell\) the bound is
\[
       \frac{1}{\ell!}\left(\sum_{k\ge2}40 k^2(40e)^k e^{-16k}\right)^\ell .
\]
If a group contains more than \(h/a^2\) items in such components it meets at least \(\lceil h/(Ka^2)\rceil\) of them. The tail is negligible after a union bound over \(q\). All these estimates count witnesses in the unconditioned sample. On the core event the actual outside families have the required group occupancies.

\subsection{What Can Be Recovered from the Summary}

Condition on the revealed summary and independent learner coins. The conditional mean matrix \(\bar w\) still has unit row sums and is invariant under every vertex permutation preserving the summary. In particular all vertices in the unique largest component are exchangeable. To avoid ties in defining it, only perform the following accounting when its size \(g>0.9n\), a summary-measurable event. Its complement costs \(o(1)\) since \(P\le H_n/2\).

Charge each pair to its later vertex. For a later vertex in the giant, each earlier vertex assigns at most \(1/(g-1)\) expected weight to it by exchangeability, giving total at most \(g/(g-1)\). Group the remaining good vertices by tree size \(k\le K\). For \(N_k\) components of that size, an earlier vertex outside the later vertex's component assigns at most \(1/[k(N_k-1)]\) expected weight to the later vertex if \(N_k\ge2\). This uses exchangeability of all other tree components of that size and of all items inside each. For \(N_k=1\) an outside vertex assigns at most \(1/k\). Thus the cross-component charge is at most two per size. Within a tree the total charge over all such vertices is at most \(2KH_n/h\) using the entry bound. This calculation conditions only on the summary, without conditioning on any hidden-group success event.

For pairs involving a bad vertex use a separate pointwise bound, allowing double counting. On the good tail event every row sends \(O(a^{-2})\) weight to bad vertices by the group occupancy bound and its sum over groups. Sum \(1/r_i\) times the row mass to bad vertices over all i, since \(1/\max(r_i,r_j)\le1/r_i\). This is \(O(H_n/a^2)\). Failures cost \(o(1)\) in expectation. We obtain \(\mathbb E P=O(K)=O(\log a)\), proving the claim by averaging over hidden partitions.

\paragraph{Scope.} This obstruction already applies with a fixed sample multiplier very far above \(1/2\). The excess count is the multigraph cycle rank \(m-n+\#\text{components}\). The argument does not assert that all uses of the full graph, a spanning forest, labeled degrees, all queryable induced-subgraph excesses or a particular prior algorithm are limited in the same way. It only rules out a reduction that compresses everything to the stated summary.

\subsection{A Second Test Using the Same Prior}
For each hidden partition from the preceding construction, the maximum population pair score is \(H_n/2-O(\log\log n)\). Keep the diagonal fixed at its known value. Define the empirical pair score, for observed pairs \(\{i_s,j_s\}\), by
\[
 \widehat P(\pi)=\frac{n}{2m}\sum_{s=1}^m\frac{1}{\max(r_{i_s},r_{j_s})}.
\]
For a fixed order this is unbiased. With probability \(1-e^{-\Omega(n)}\), there exists an order for which
\begin{equation}\label{eq:summary-counterexample}
              \widehat P(\pi)=\Omega(\log n),\qquad P(\pi)=O(1).
\end{equation}
The order in this existence statement may depend on the sample.

\subsection{A Matching of Trial Endpoints}
Among the first \(\lfloor n/16\rfloor\) trials, greedily retain pairs disjoint from all previously retained pairs. At each step at most \(n/8\) vertices have been used. An item has incidence probability \(2/n\), so the conditional success probability is at least \(3/4\). Coupling by independent uniform quantiles shows that the number \(D\) of retained pairs dominates a binomial count with these trial and probability parameters. In particular \(D\ge n/40\) with the claimed probability.

Put the \(D\) adjacent pairs first as blocks. Place the remaining items at the end. Counting just the retained trials and using \(m=20n\), for every permutation of those blocks we have
\[
                \widehat P\ge \frac1{40}\sum_{j=1}^D\frac1{2j}=H_D/80 .
\]

\subsection{True Weight after Permuting Whole Blocks}
Fix the training data and the partition. Uniformly permute the \(D\) blocks. Their internal edges contribute at most \(H_D/h\) by the bound \(w_{ij}\le2/h\). For two distinct blocks the larger block rank \(B\) has
\[
 \Pr(B=j)=\frac{2(j-1)}{D(D-1)},\qquad
 \mathbb E[1/B]=\frac{2(D-H_D)}{D(D-1)}\le 2/D .
\]
For a cross-block edge the later position is at least \(B\), and these edges have total weight at most \(D\). All edges involving the tail have denominator at least \(2D+1\) and total weight at most \(n/2\). Hence
\[
 \mathbb E_{\rm blocks}P\le H_D/h+2+n/(4D+2)\le12+o(1).
\]
At least one permutation satisfies both bounds of \eqref{eq:summary-counterexample}. The conclusion concerns uniform estimation over orders. It leaves open the population performance of an exact empirical maximizer and of procedures using independent validation.

\section{What Can Fail When Shorter Reports Favor Particular Items}\label{app:biased}

We give an observation rule violating \eqref{eq:balance} on short records. The rule still samples uniformly from full-size records. Even knowledge of the entire report distribution can leave the excess over \(b/(1+d)\) at \(O(\ell/L)\), which is \(o(1/\ell)\).

Take \(p=7\), \(d=1/2\), \(M=3/2\), \(b=1/4\) and \(R=2\). Publicly divide the items into \(s=\lfloor n/(7L)\rfloor\) groups of seven and a background of size \(N=n-7s\). Designate a uniform subset of \(q=\lfloor s/32\rfloor\) groups as special, once and for all. For each trial select any particular group with probability \(7M/n\). A special group yields all seven of its items. An ordinary group yields two uniform items from that group plus four uniform background items drawn independently of that pair. With the remaining probability draw seven uniform background items. These are legitimate full records for sufficiently large \(n\).

The reporting rule on sets of seven is uniform pair sampling. On sets of six containing two items of a single public group and four background items it reports the two group items. On all other inputs choose a uniform subset of size \(\min(2,S_Y)\). The rule never reads the hidden designation. A selected group produces the same uniform pair law whether special or ordinary. Thus the entire sequence of reports is independent of the special subset.

The true \(x_i\) equals \(3/2\) at a special item and \(7M(2/7)/6=1/2\) at an ordinary one. By symmetry and normalization the background marginal is
\[
                x_{\rm bg}=1+7(s-2q)/(2N)=1+O(1/L)\le 3/2 .
\]
In contrast, choosing a uniform endpoint from the reported pair gives normalized weight \(3/2\) at every group item. This is where \eqref{eq:balance} fails.

For a special group the diagonal and within-group contribution to \(nA\) per reciprocal rank is at most \(M/b=6\). For an ordinary group the corresponding coefficient is at most \(1/2+(1/2)/2=3/4\), since exactly one other group item accompanies a positive item there. These bounds use the average of the endpoint reciprocal ranks. The posterior probability of being special is \(q/s\), so the average coefficient is at most
\[
                         3/4+(6-3/4)/32=117/128<1.
\]
Distinct groups have no common records. The weight \(w_{ij}\) of an ordinary item and a background item is \(x_i\,4/(6N)\). Background pair weights are at most \(M/(N-1)\) by symmetry and the row bound. These remaining pairs contribute \(O(1)\) to \(nA\) for every order, by charging each to the later endpoint.

It follows that the prior mean of the learner's scaled score is at most \(H+O(1)\), since \(H=O(L)\). The oracle lists the special groups first, one group at a time, obtaining \(n\OPT\ge 6H_q\). Now \(H-H_q=O(\log L)\). Dividing by this common lower bound gives some law with ratio at most \(1/6+O(\ell/L)\) for any learner. Uniform random ordering still guarantees \(1/6\). The example concerns the loss of marginal information on shorter records. It leaves the exact-size experiment unchanged.

\clearpage

\section{A Lower Threshold Can Give Lower AP after Three Reports}\label{app:finite}

\paragraph{The threshold at a fixed mean length}
With \(p\) positives, fix \(a=\E R\) and recall \(\mu=\E[R(R-1)]\). The identity
\[
 2+(p+1)(a-2)-\mu=\E[(R-2)(p-R)]\ge0
\]
gives the smallest critical multiplier \(1/[2+(p+1)(a-2)]\). For \(p>2\), assign probability \((a-2)/(p-2)\) to \(p\) and the rest to two. For \(p=2\) there is only one law. This applies the variance bound of \citet{bd} to AP. The same endpoint design occurs in network optimization \citep{valente,pan}.

\paragraph{A finite comparison}
Consider the two reporting rules from the introduction, now with five positives per record. Suppose the library can store at most four marks per record and three on average. A fair choice between two and four minimizes \(c_*\) under these constraints, since \(R(R-1)\le 5R-8\) for \(2\le R\le4\), with equality at the endpoints. Yet always storing three gives higher expected AP in the following example.

Draw a single hidden partition of twelve items into two groups of six, uniformly over the \(\binom{12}{6}/2=462\) possibilities. Conditional on this partition, each record independently chooses either group with probability \(1/2\) and takes a uniform five-subset of that group. Every item is positive with probability \(5/12\). For each training record, independently draw \(R\) from \(\nu\) and report a uniform \(R\)-subset of its positives. After three reports, the learner chooses one order for a fresh record scored on all five positives.

\begin{table}[ht]
\centering
\caption{Optimal expected AP under the partition prior, rounded to nine decimals. The vector gives the probabilities of sizes \(2,3,4,5\), in that order. Pair counts include repeated occurrences across reports.}
\label{tab:finite}
\begin{tabular}{@{}lcccc@{}}
\toprule
\(\nu\) & \(\E R\) & \(\E\binom R2\) & \(c_*\) & Expected AP \\
\midrule
\((0,1,0,0)\) & \(3\) & \(3\) & \(1/6\) & \(0.576389598\) \\
\((1/2,0,1/2,0)\) & \(3\) & \(7/2\) & \(1/7\) & \(0.575924846\) \\
\midrule
\((1/4,0,3/4,0)\) & \(7/2\) & \(19/4\) & \(2/19\) & \(0.582315455\) \\
\((0,3/4,0,1/4)\) & \(7/2\) & \(19/4\) & \(2/19\) & \(0.582424928\) \\
\bottomrule
\end{tabular}
\end{table}

In Table~\ref{tab:finite}, fixed triples improve on the fair mixture by exactly \(48697421/104781600000\) in expected AP. They uniquely identify the partition \emph{less} often, with probability \(9/100\) versus \(25/144\). Since every known partition gives the same optimal score by symmetry, triples must do better on average when the partition remains uncertain. The last two rows give an exploratory comparison allowing reports of size five. Matching both the expected length and the expected number of pairs per report still leaves different scores.

\paragraph{Exact calculation}
For a history \(h\), let \(N(h)\) count partitions in which each report lies wholly in one group. A size-\(r\) report has likelihood \(\nu_r/[2\binom6r]\) under each compatible partition and zero otherwise. Thus the posterior is uniform over the \(N(h)\) possibilities. Starting with unit mass on the empty history, extend each history by every possible report \(z\) of size \(r\) with conditional probability
\[
 \Pr(Z=z\mid h)=\frac{\nu_r N(h,z)}{2\binom6r N(h)}.
\]
For each resulting history of length three, let \(q_{ij}\) be the fraction of compatible partitions placing \(i,j\) together. Given that \(i\) is positive, a distinct item \(j\) is positive with probability \(4q_{ij}/5\). Let \(B_h(S)\) be the largest posterior expected AP contribution of a prefix with item set \(S\). Choosing its last item gives
\[
 B_h(\varnothing)=0,\qquad
 B_h(S)=\max_{i\in S}\left\{
 B_h(S\setminus\{i\})+
 \frac{1+(4/5)\sum_{j\in S\setminus\{i\}}q_{ij}}{12|S|}
 \right\}.
\]
Average \(B_h([12])\) using the history probabilities above. For efficiency, merge items that occur together, taking the transitive closure. Histories with the same multiset of component sizes agree up to relabeling in their posterior and optimal score. This calculation optimizes the ranking for one prior. It does not estimate the minimax value in \eqref{eq:minimax}.

\clearpage

\section{A Policy Reversal in Equal Hidden Groups}\label{app:equal}

The two policies in Figure~\ref{fig:thresholds} have the same limiting ratio over the full balanced class. To see when the limit itself can distinguish them, suppose that every record comes from one of several disjoint groups. A chain of reports then certifies common membership. The learner still has to decide where to place items whose reports never link them.

\paragraph{Restricted experiment}
Let \(n=s^2\) and fix an unknown partition of \([n]\) into \(s\) groups of size \(s\ge p\). Each record independently chooses a group uniformly and draws a uniform \(p\)-subset \(Y\) of that group. Draw \(R\sim\nu\) independently and reveal a uniform \(R\)-subset \(Z\) of \(Y\). Only the reports are observed. Write \(V_{\rm eq}(s,c)\) for \eqref{eq:minimax} at \(m=\lfloor cs^2\rfloor\) with the infimum restricted to these partitions. The oracle knows the partition. Both rankings are fixed before the fresh record is drawn.

\begin{proposition}[Equal hidden groups]\label{prop:equal}
Fix \(p\ge2\), a law \(\nu\) on \(\{2,\ldots,p\}\) and \(0\le c<\infty\). Let \(\theta(c)\) be the survival probability for the branching process with offspring \(D_c\) in \eqref{eq:children}. Then
\begin{equation}\label{eq:equal-limit}
 \lim_{s\to\infty}V_{\rm eq}(s,c)=\frac{4+(p-1)\theta(c)}{p+3}.
\end{equation}
In the co-occurrence graph, select the \(s\) largest components, counting isolated items. Place these components first, in increasing order of size, keeping each contiguous. Append all remaining items. This rule attains the limit with arbitrary fixed tie breaking and within-component orders.
\end{proposition}

\subsection{How Much of Each Group Becomes Visible?}\label{app:equal-graph}

Within one group the reports generate the clique layers of \citet{bl}, with layer size \(R\) and edge probability one. We give the argument for simultaneous control across the \(s\) groups, since a ranking can put exceptional groups first. Conditional on its group and length \(r\), a report is uniform over the \(\binom sr\) possible subsets. All observed components therefore lie within groups.

Let \(T_c\) be the total progeny of this branching process, including the root. The extinction probability \(q_c=1-\theta(c)\) is the smallest fixed point in \([0,1]\) of
\begin{equation}\label{eq:equal-pgf}
 G_c(z)=\exp\!\left(c\sum_{r=2}^p r\nu_r(z^{r-1}-1)\right).
\end{equation}
Indeed, iteration from zero gives extinction by successive generations. For \(c>0\), \(G_c\) is strictly convex, \(G_c(0)>0\) and \(G_c'(1)=c\mu\). Thus \(\theta(c)=0\) for \(c\le c_*\), including equality, and the smaller root is simple for \(c>c_*\). At \(c=0\) every item is isolated.

\paragraph{A fixed cutoff}
Let \(N_{>K}(g)\) count items of group \(g\) in components larger than a fixed integer \(K\). We claim
\begin{equation}\label{eq:equal-mass}
 \max_{g\le s}\left|N_{>K}(g)/s-\Pr(T_c>K)\right|\ \longrightarrow\ 0
 \quad\text{in probability}.
\end{equation}
For \(c>0\), binomial concentration and a union bound put every group report count \(M_g\) within \(s^{2/3}\) of \(cs\) with probability tending to one. Condition on such counts. In one group, explore from a uniform root as in Appendix~\ref{app:endpoint}. After \(j\) processed items, each unseen report is independently conditioned to avoid them. Its probability of hitting the next item with length \(r\) is
\[
 \frac{(r\nu_r/s)\binom{s-1-j}{r-1}/\binom{s-1}{r-1}}
 {\sum_{a=2}^p \nu_a\binom{s-j}{a}/\binom{s}{a}}
 =\frac{r\nu_r}{s}\big(1+O_p(K/s)\big).
\]
Stop at the first collision, an empty queue or more than \(K\) discovered items. Before each step at most \(K\) reports have hit, since each collision-free hit adds an item. Replacing the multinomial hit counts by independent Poisson counts of means \(cr\nu_r\) costs \(O_{p,c}(K/s+|M_g/s-c|)\) in total variation per step. The sum of squared per-trial hit probabilities costs \(O_{p,c}(1/s)\), and the rest bounds the change of means. At most \(K\) reports need inspection before stopping, each with collision probability \(O_p(K/s)\). Thus the conditional mean of \(N_{>K}(g)/s\) converges to \(\Pr(T_c>K)\) uniformly in the count window.

Deleting a report splits a component into at most \(p\) pieces. Only pieces of size at most \(K\) can change status, so replacing one report changes \(N_{>K}(g)\) by at most \(2pK\). Bounded differences over the \(M_g\) reports gives an exponentially small tail in \(s\) for each fixed fractional deviation. A union bound over groups proves \eqref{eq:equal-mass}.

\subsection{How Much Pair Weight Can a Ranking Recover?}\label{app:equal-bounds}

\paragraph{Oracle score}
Every item has marginal weight one. By \eqref{eq:weights}, \(w_{ij}=1/(s-1)\) for distinct items in the same group and zero otherwise. Hence \(nA=H_n+(p-1)P_w\). If \(W_k\) is the internal \(w\)-weight of the first \(k\) items, then
\begin{equation}\label{eq:equal-prefix}
 P_w=\frac{W_n}{n}+\sum_{k<n}\frac{W_k}{k(k+1)},\qquad
 2W_k\le\min\{k,k(k-1)/(s-1)\}.
\end{equation}
Filling one group at a time maximizes every \(W_k\) by convexity of the pair count. Group \(j\) then contributes at least \(1/(2j)\). Splitting the upper sum at \(s\) gives \(P_*=\tfrac12\log s+O(1)\), so \(n\OPT=(2+(p-1)/2)\log s+O(1)\) for every partition.

\paragraph{Why small components cannot improve the leading term}
Take a uniform prior over labeled partitions. Under any compatible partition the likelihood of the report sequence is \(\prod_{\ell=1}^m \nu_{|Z_\ell|}/[s\binom{s}{|Z_\ell|}]\). The posterior is uniform over assignments of whole components respecting capacities. Fix the reports, the learner's coins and the counts \(N_{gk}\) of size-\(k\) components in each group \(g\). This fixes the ranking. Components of the same size are exchangeable, even when their shapes differ.

Write \(S\) for items in components of size at most \(K\), \(D\) for the rest, and \(P_{SS},P_{DD},P_{SD}\) for the three parts of \(P_w\), counting mixed pairs once. For a pair in distinct components with later item in a size-\(k\) component, further condition on the earlier item's group \(g\). Put \(N_k=\sum_g N_{gk}\) and let \(\delta\) indicate that the earlier component also has size \(k\). The conditional probability of sharing a group equals
\[
 \frac{N_{gk}-\delta}{N_k-\delta}\le\frac{N_{gk}}{N_k}\le\frac{s}{kN_k}.
\]
If \(\delta=1\) then \(N_k\ge2\). There are fewer predecessors than the later rank, and \(kN_k\) possible later items of this size. Summing first over predecessors and then over later items costs at most \(s/(s-1)\) per observed size. Within a small component each item has at most \(K-1\) partners. Consequently
\[
 \E P_{SS}\le Ks/(s-1)+(K-1)H_n/(s-1)=O_K(1).
\]

\paragraph{Mixed pairs have lower order}
Restore the diagonal in the kernel \(\ind_{\{i,j\text{ in the same group}\}}\min(1/r_i,1/r_j)/(s-1)\). This is a Gram matrix of interval indicators \(\ind_{[0,1/r_i]}/\sqrt{s-1}\) in separate copies of \(L^2\) for the groups. Its diagonal sums to \(H_n/(s-1)\). Applying Cauchy--Schwarz to the kernel and then to expectations gives
\[
 \E P_{SD}\le
 \sqrt{(2\E P_{SS}+H_n/(s-1))(2\E P_{DD}+H_n/(s-1))}
 =O_K(\sqrt{\log s}).
\]
For any \(\varepsilon>0\), choose \(K\) with \(\Pr(T_c>K)<\theta(c)+\varepsilon/2\). By \eqref{eq:equal-mass}, with high probability every group contains at most \((\theta(c)+\varepsilon)s\) items of \(D\). The weight among such items in any \(k\)-prefix is at most \(k\min\{k-1,(\theta(c)+\varepsilon)s\}/[2(s-1)]\). Splitting \eqref{eq:equal-prefix} at \(s\) and using \(P_w\le P_*\) on failure gives \(\E P_{DD}\le(\theta(c)+\varepsilon)\log s/2+o(\log s)\). Taking \(s\to\infty\) before \(\varepsilon\downarrow0\) gives \(\limsup_{s\to\infty}\sup_{\mathcal L}\E P_w/\log s\le\theta(c)/2\) under the prior. Since \(\OPT\) is common to all partitions, this bounds the worst-case ratio from above.

\paragraph{Finding one large component per group}
For \(c\le c_*\), nonnegativity of \(P_w\) suffices for the lower bound. Otherwise choose \(c_*<c'<c\) and \(0<4\varepsilon<\theta(c')\). Apply \eqref{eq:equal-mass} to the first \(\lfloor c'n\rfloor\) reports. In each group, components larger than \(K\) cover at least \((\theta(c')-\varepsilon)s\) items simultaneously with high probability. There are at most \(s/K\) such components per group.

For any split of these components into two sides each covering at least \(\varepsilon s\) items, a fresh report crosses the split with probability at least \(2\varepsilon^2/s\). Indeed it picks this group with probability \(1/s\), and a uniform pair within the report is uniform in that group. Conditional on the first sample, the probability that some such split receives no crossing report is at most
\[
 s\,2^{s/K}\exp\{-2\varepsilon^2(c-c')s+O(1/s)\}=o(1)
\]
for fixed \(K>\log(2)/[2\varepsilon^2(c-c')]\). In a given group, combine the original large components according to their final components. If no part contains all but \(\varepsilon s\) of their mass, a part of size at least \(\varepsilon s\) and its complement give a forbidden split. If all parts are smaller, accumulate them until first reaching \(\varepsilon s\). Their sum is below \(2\varepsilon s\) and the total exceeds \(3\varepsilon s\), again giving a forbidden split.

\paragraph{Converting component size to ranks}
Thus with high probability the \(s\) largest observed components each have size at least \((\theta(c')-2\varepsilon)s\). The learner need not identify the groups. Ordered by increasing size, the \(j\)th selected block has size \(b_j\) and ends by rank \(jb_j\). Its internal pairs alone contribute at least
\[
 \frac{\binom{b_j}{2}}{(s-1)jb_j}
 =\frac{b_j-1}{2j(s-1)}
 \ge\frac{(\theta(c')-2\varepsilon)s-1}{2j(s-1)}.
\]
One factor of block size cancels against rank, which explains the linear dependence on survival. Summing over \(j\), letting \(s\to\infty\), then \(\varepsilon\downarrow0\) and \(c'\uparrow c\), gives \(\liminf \E P_w/\log s\ge\theta(c)/2\) uniformly over partitions. Here \(\theta\) is continuous above \(c_*\) by simplicity of the smaller root. Combining both bounds with \(H_n=2\log s+O(1)\) and the oracle score proves \eqref{eq:equal-limit}.

\subsection{Which Policy Wins at the Same Mean Length?}\label{app:equal-policy}

Take \(p=4\) as in Figure~\ref{fig:thresholds}. All report-size distributions with \(\E R=3\) have \((\nu_2,\nu_3,\nu_4)=(a,1-2a,a)\) for \(0\le a\le1/2\). The critical multiplier is \(1/(6+2a)\), smallest for the fair mixture. To compare fixed policies at a given \(c\), write the exponent of \eqref{eq:equal-pgf} as \(c\,B_a(z)\). Then
\begin{equation}\label{eq:equal-switch}
 B_a(z)=3(z^2-1)+2a\,z(z-1)(2z-1),\qquad
 B_a(1/2)=-9/4 .
\end{equation}
At \(c_\times=4\log(2)/9\), every law has \(G_c(1/2)=1/2\). Since \(c_\times>1/6\), this is the smaller fixed point and the common limiting ratio is \(11/14\).

To compare the roots, let \(f_a(z)=\exp(cB_a(z))-z\). Above the threshold for a given \(a\), this function is positive below its smaller root and negative between that root and one. For \(0<c<c_\times\), \(f_a(1/2)>0\), so any smaller root is above \(1/2\). Increasing \(a\) strictly decreases \(f_a\) on \((1/2,1)\), moving such a root to the left. A law still at or below its threshold has survival probability zero. For \(c>c_\times\) all smaller roots lie below \(1/2\), where increasing \(a\) strictly increases \(f_a\). The ordering reverses. By \eqref{eq:equal-limit}, the smaller extinction probability gives the higher limiting ratio.

\begin{figure}[ht]
\centering
\includegraphics[width=.98\linewidth]{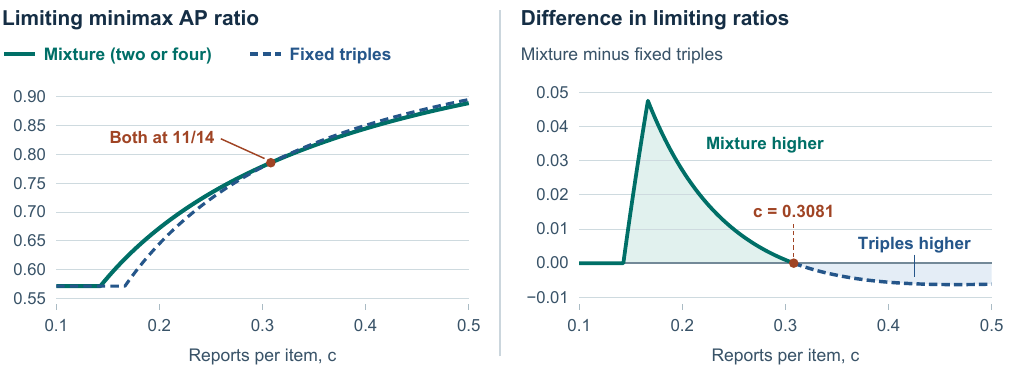}
\caption{Equal hidden groups with four positives per record. The left panel shows \eqref{eq:equal-limit} for the two policies in Figure~\ref{fig:thresholds}. The right panel shows their difference, which changes sign at \(c_\times\). The curves are theoretical limits over the restricted family.}
\label{fig:equal-reversal}
\end{figure}

Thus all fixed laws with \(\E R=3\) tie at \(4/7\) for \(c\le1/7\). The fair mixture uniquely maximizes the limit for \(1/7<c<c_\times\), and fixed triples uniquely maximize it for \(c>c_\times\). At \(c=0.15\) the limiting ratios are approximately \(0.58672\) for the mixture and \(0.57143\) for triples. At \(c=0.40\) they are \(0.84510\) and \(0.85067\), respectively (Figure~\ref{fig:equal-reversal}).

The ranking rule relies on reports staying within groups. In Appendix~\ref{app:summary} even a small fraction of reports linking different groups can invalidate this inference. Over all of \(\mathcal C_0\), Theorem~\ref{thm:stat} still gives the common limit \(2/5\) for both policies at \(p=4\). The difference here concerns the normalized ratio. Population AP remains of order \((\log n)/n\). Appendix~\ref{app:finite} compares finite-sample Bayes scores under one prior.

\clearpage

\section{When Does the Gain Stay Bounded Away from Zero?}\label{app:gain}

On the full balanced class \(\mathcal C_0\), the excess vanishes on both sides of the threshold in Theorem~\ref{thm:stat}. How many reports keep the AP ratio above \(b\) by a positive constant, even with admissible short records?

\begin{proposition}[Constant gain at balance]\label{prop:gain}
Fix \(p\ge2\) and the reporting rule of Section~\ref{sec:experiment}. Allow unrestricted computation. For any sequence of nonnegative integer budgets \(m=m_n\),
\begin{equation}\label{eq:gain-scale}
 \liminf_{n\to\infty}\bigl(V_0(n,m)-b\bigr)>0
 \quad\Longleftrightarrow\quad
 \liminf_{n\to\infty}\frac{m}{n\log n}>0 .
\end{equation}
In fact \(V_0(n,m)\to b\) if \(m=o(n\log n)\). For every fixed \(a>0\), if \(m\ge a n\log n\) eventually, then
\begin{equation}\label{eq:gain-bound}
 \liminf_{n\to\infty} V_0(n,m)\ge b+\frac{b^2}{20}\min\{a,1\}.
\end{equation}
\end{proposition}

For instance, \(m=\lfloor n\sqrt{\log n}\rfloor\) exceeds every fixed linear budget eventually, yet its excess still vanishes.

\subsection{Why Fewer Reports Cannot Guarantee a Constant Gain}\label{app:gain-necessary}

At balance, \(nA(\pi)=H+(p-1)P_w(\pi)\) by \eqref{eq:pair}. Since \(n\OPT\le H/b\), every ranking has AP ratio at least \(b\). For \(m=o(n\log n)\), we hide groups whose items the oracle ranks first. All items have the same marginal.

\paragraph{A balanced population}
Fix \(0<\epsilon<1/2\). Form \(s=\lfloor n/(2p^2)\rfloor\) public disjoint groups \(B_j\) of size \(p\), leaving \(N=n-ps\) background items. Independently mark each group special with probability \(\rho=n^{-\epsilon}\) once, before sampling. Given these marks, generate each record independently. All background subsets below are uniform.

Select at most one group per record, assigning probability \(p^2/n\) to each. If none is chosen, draw \(p\) background items. If group \(j\) is chosen, toss a coin with probability of heads \(a_j=1\) if special and \(a_j=\epsilon\) otherwise.
On heads, take the whole group with probability \(1/p\) and \(p\) background items otherwise. On tails, take one uniform group item and \(p-1\) background items.

Conditional on its group being chosen, each item appears with probability \(1/p\) under either outcome. Its marginal is \(p/n\), as is each background marginal by symmetry and fixed record size. Every fixed choice of marks thus gives an admissible law.

\paragraph{Bounding the posterior after selection}
Reveal all \(m\) full records, selected group indices and coin outcomes, denoted by \(\mathcal D\). These suffice to simulate the reports. Given the indices and outcomes, the records carry no further information about the marks. Apply Bayes' rule to each coin as in \citet[Lemma~6]{ck14}. Here one tail rules out a special group. If all \(K_j\) tosses for group \(j\) are heads, the posterior probability that it is special is \(\rho/[\rho+(1-\rho)\epsilon^{K_j}]\). With \(r=2/\epsilon\),
\begin{equation}\label{eq:gain-posterior}
 \E\max_j\Pr(j\text{ special}\mid\mathcal D)
 \le \frac{\rho}{1-\rho}\left(\sum_{j=1}^s\E\epsilon^{-rK_j}\right)^{1/r}
 =\frac{\rho}{1-\rho}
 \left[s\left(1+\frac{p^2}{n}(\epsilon^{-r}-1)\right)^m\right]^{1/r}
 =n^{-\epsilon/2+o(1)} .
\end{equation}
Here we bound the maximum by the \(r\)-norm and apply Jensen's inequality. Each \(K_j\) is binomial with parameters \(m,p^2/n\). The counts need not be independent. For fixed \(\epsilon\), the log of the moment is \(O_{p,\epsilon}(m/n)=o(\log n)\).

\paragraph{How much weight can a ranking assign to special groups?}
Fix the data and the learner's coins. The weights \(\sum_{i\in B_j}1/r_i\) sum to at most \(H\) across groups. Thus the conditional expected weight on all special groups combined is at most \(H\max_j\Pr(j\text{ special}\mid\mathcal D)\). Averaging over the data gives \(o(H)\) by \eqref{eq:gain-posterior}.

By \eqref{eq:weights}, pairs within group \(j\) have weight \(a_j/(p-1)\), and pairs across groups have weight zero. A group item and a background item have weight \((1-a_j)/N\). Background pairs have weight at most \(1/(N-1)\) by symmetry and the row sum bound. These last two types contribute \(O_p(1)\) to \(P_w\) since each later endpoint has fewer predecessors than its rank. Within each group, bound the later reciprocal rank by the mean of the two reciprocals. The coefficient of \(1/r_i\) in \((p-1)P_w\) from these pairs is then at most \((p-1)a_j/2\), so
\[
 \E[nA(\widehat\pi)]\le H[1+(p-1)\epsilon/2+o(1)].
\]

The oracle can put all \(N_*\) special groups first in contiguous blocks. The \(j\)th block contributes at least \(\binom p2/[(p-1)jp]=1/(2j)\) to \(P_w\). As \(N_*\sim\operatorname{Bin}(s,\rho)\), \(N_*\ge s\rho/2\) with high probability, so \(\E H_{N_*}\ge(1-\epsilon-o(1))H\). The ratio of prior means averages the individual ratios with weights proportional to \(\OPT\), so it bounds their minimum from above. Thus
\[
 \limsup_n V_0(n,m)\le \frac{1+(p-1)\epsilon/2}{1+(p-1)(1-\epsilon)/2}.
\]
This bound holds for all learners. Let \(\epsilon\downarrow0\). The proof applies along any subsequence with \(m/(n\log n)\to0\).

\subsection{Why Any Fixed Positive Multiple Suffices}\label{app:gain-sufficient}

Suppose \(m\ge a n\log n\) for fixed \(a>0\). Large prefixes retain a constant share of the harmonic sum. For large \(k\), the term \(k^{-1}\log\binom nk\) is small enough to control the estimation error even for small \(a\).

\paragraph{An observable score}
For \(B\subseteq[n]\) of size \(k\), let \(z(B)=n\Pr(Z\subseteq B,\ |Z|\ge2)\). We claim
\begin{equation}\label{eq:gain-visible}
 k-(p-1)F(B)\le n\Pr(Y\subseteq B,\ S_Y=p)\le z(B)\le p(p-1)e_w(B).
\end{equation}
Indeed, for \(j=|Y\cap B|\), balance gives \(k=n\E[j/S_Y]\) and \((p-1)F(B)=n\E[j(p-j)/S_Y]\). When \(j<p\), \(j(p-j)\ge j\). Every full record in \(B\) reports at least two items there. Conversely, each event counted by \(z(B)\) contains a true pair in \(B\), and \(S_Y\le p\) gives the last inequality by \eqref{eq:weights}.

\paragraph{Choosing a single ranking}
Let \(\alpha=\min\{a/4,1\}\), \(K=\lceil n^{1-\alpha}\rceil\) and \(A_K=H_n-H_K\sim\alpha\log n\). For the first \(k\) items \(S_k(\pi)\) of an order \(\pi\), define
\[
 Q(\pi)=\sum_{k=K}^{n-1}\frac{z(S_k(\pi))}{k(k+1)} .
\]
Replace the probability in \(z\) by its empirical frequency to get \(\widehat z\) and \(\widehat Q\). Choose \(\widehat\pi\) to maximize \(\widehat Q\) over all permutations, breaking ties deterministically. This enforces nested prefixes and may require exhaustive search.

\paragraph{Controlling selection bias}
As in sampling arguments for dense subgraphs \citep{mcg15}, we count candidates by size. Put \(t=\log 2\). For any fixed \(B\), the binomial moment formula gives
\[
 \E \exp\{(m/n)(t\widehat z(B)-z(B))\}
 =e^{-mz(B)/n}(1+z(B)/n)^m\le1 .
\]
Bounding a maximum of exponentials by their sum and applying Jensen's inequality gives
\[
 \E\max_{|B|=k}\{t\widehat z(B)-z(B)\}
 \le \frac nm\log\binom nk\le\frac nm k(1+\alpha\log n),\qquad k\ge K .
\]
This covers data-dependent prefixes. Summing with weights \(1/[k(k+1)]\) costs at most \((\alpha/a+1/(a\log n))A_K\). Thus
\begin{equation}\label{eq:gain-select}
 \E Q(\widehat\pi)\ge t\E\widehat Q(\widehat\pi)-(\alpha/a+o(1))A_K
 \ge t Q(\pi_*)-(\alpha/a+o(1))A_K .
\end{equation}
The second inequality uses \(\widehat Q(\widehat\pi)\ge\widehat Q(\pi_*)\) and \(\E\widehat Q(\pi_*)=Q(\pi_*)\) for the fixed oracle order.

\paragraph{Returning to AP}
By \eqref{eq:gain-visible} and \eqref{eq:def}, \(Q(\pi_*)\ge A_K-2(p-1)J\). Each pair contributes to every prefix from its later rank onward. Hence for any ranking,
\[
 P_w(\pi)=\frac{e_w([n])}{n}+\sum_{k=1}^{n-1}\frac{e_w(S_k(\pi))}{k(k+1)}
 \ge \frac{Q(\pi)}{p(p-1)}\ge \frac{b Q(\pi)}{2(p-1)}.
\]
Combine these bounds with \eqref{eq:gain-select} and drop the nonnegative term \(b(1-t)J\) to obtain
\[
 \E P_w(\widehat\pi)+bJ\ge\frac{b}{2(p-1)}(t-\alpha/a-o(1))A_K .
\]
Now \eqref{eq:balanced} and \(n\OPT\le H/b\) give a limiting lower bound on the excess of \(b^2\alpha(\log 2-1/4)/2\), at least \(b^2\min\{a,1\}/20\). All error bounds are uniform in the law. This proves \eqref{eq:gain-bound} and completes the proof of Proposition~\ref{prop:gain}.

\clearpage

\section{Exact AP Decoding with Equal Marginals}\label{app:decode}

We prove Proposition~\ref{prop:decode}. Here the input specifies the entire population. There is no sampling error, and the learner need not infer any pair probabilities. The difficulty lies in choosing one order for all records.

\subsection{The decoder and the reduction}\label{app:q-construction}

Suppose the population is uniform on \(M\) distinct \(p\)-sets of \(N\) items. Write \(r_i\) for the rank of item \(i\), and let \(r_{a,1}<\cdots<r_{a,p}\) be the positive ranks in record \(Y^{(a)}\). Counting each pair at its later rank gives
\begin{equation}\label{eq:q-decoder}
 A(\pi)=\frac{1}{pM}\sum_{a=1}^M\sum_{\ell=1}^p\frac{\ell}{r_{a,\ell}}
       =\sum_{i\ge j}\frac{u_{ij}}{\max(r_i,r_j)},\qquad
 u_{ij}=\frac{1}{pM}\sum_{a=1}^M Y_i^{(a)}Y_j^{(a)} .
\end{equation}
In the notation of \eqref{eq:weights}, \(Nu_{ii}=x_i\) and \(Nu_{ij}=(p-1)w_{ij}\) for \(i\ne j\). Maximizing the sum over \(i\ge j\) is the full mean average precision (MAP) decoding problem conjectured to be NP-hard by \citet[Section~6]{ramaswamy2013}. \citet[Section~3.2 and supplementary Eq.~(80)]{nowak2019} state hardness and give a quadratic assignment formulation. Hardness of general quadratic assignment alone leaves open the case of this fixed reciprocal-rank kernel. We construct the moments from records with equal item frequencies.

\paragraph{Why groups and padding?}
We reduce from Simple Optimal Linear Arrangement \citep[Theorem~1.5]{garey1976}. Given a simple graph on \(q\) vertices with \(m_0\ge1\) unit-weight edges and an integer \(B\), we ask whether an order \(\sigma\) has
\[
 \mathcal L(\sigma)=\sum_{uv\in E}|\sigma(u)-\sigma(v)|\le B .
\]
Compressing distinct integer labels into consecutive ranks never increases an edge length. Each vertex will become a group of items. Dense co-occurrences within a group make it costly to scatter its items. A few exchanges between groups encode the original edges without changing any marginal. Finally, padding places the real groups in a range where the change in reciprocal rank per position is nearly constant. We must still bound orders that interleave the groups or move the padding.

\paragraph{Records.}
Use \(q\) real groups and \(K\) dummy groups, each of size \(s\), where
\begin{equation}\label{eq:q-parameters}
 s=2(q+p+1)+32p m_0^2,\qquad K=32m_0q^2,\qquad
 T=sK,\qquad N=s(K+q).
\end{equation}
Initially list every \(p\)-subset of each group once. In each real group reserve a disjoint \(p\)-set for each incident edge, possible since \(pm_0<s\). For \(uv\in E\), write the two reserved sets as \(\{u_0\}\cup U'\) and \(\{v_0\}\cup V'\), distinguishing one item in each. Replace these two records by
\[
                        \{u_0\}\cup V',\qquad \{v_0\}\cup U'.
\]
These records repartition the same items. They are distinct even for \(p=2\), and the two groups identify the edge. No other edge can produce the same record. Thus
\[
 M=(K+q)\binom{s}{p},\qquad D=\binom{s-1}{p-1},\qquad
 pM=ND ,
\]
where \(D\) is the common item frequency. Thus \(u_{ii}=1/N\), \(x_i=1\), and full reporting gives a law in \(\mathcal C_0\).

\subsection{How much can interleaving save?}\label{app:q-interleave}

Let \(C_k\) count pairs across the first \(k\) positions and the rest, with multiplicity across records. Before the exchanges, each pair in a group occurs \(\lambda=\binom{s-2}{p-2}\) times. If \(t_i\) items of group \(i\) are in the prefix, its original contribution is \(\lambda f(t_i)\), where \(f(t)=t(s-t)\). Listing whole groups consecutively would give \(\lambda f(k\bmod s)\) in total. Measure the excess over that reference by
\begin{equation}\label{eq:q-cut}
 F_k=\sum_i f(t_i)-f(k\bmod s),\qquad
 e_k=C_k-\lambda f(k\bmod s)=\lambda F_k+\sum_{uv\in E} E_{uv,k}.
\end{equation}
Here \(E_{uv,k}\) is the change due to the exchange for \(uv\). Let \(x,y\) indicate whether \(u_0,v_0\) belong to the prefix and let \(a,a'\) count the selected items of \(U',V'\). Only pairs incident to a distinguished item change. Subtracting the old cut counts from the new gives
\begin{equation}\label{eq:q-swap}
 E_{uv,k}=2(x-y)(a-a'),\qquad |E_{uv,k}|\le h:=2(p-1).
\end{equation}
This change is \(h\) when one group is complete and the other untouched. It can be negative only when both groups are partially selected.

\paragraph{From cuts to AP.}
Each item has total pair degree \((p-1)D\). For ranks \(i<j\), the difference \(1/i-1/j\) is the sum of \(\delta_k=1/[k(k+1)]\) over the cuts \(i\le k<j\). Applying \(2\min(x,y)=x+y-|x-y|\) to each pair of reciprocal ranks in \eqref{eq:q-decoder} and adding the diagonal gives
\begin{equation}\label{eq:q-score}
 2pM A(\pi)=B_*-\frac{\Phi(\pi)}{T^2},\qquad
 B_*=(p+1)D H_N-\lambda\sum_{k<N}\delta_k f(k\bmod s),\qquad
 \Phi(\pi)=T^2\sum_{k<N}\delta_k e_k .
\end{equation}
Here \(H_N=\sum_{i=1}^N 1/i\). For \(p=2\), maximizing AP is equivalent to minimizing the sum of the later endpoint labels \(1-1/i\) on a regular graph, a case of MinSumEnds \citep{damaschke2020}. AP fixes the label at each rank \(i\).

\paragraph{No prefix has negative excess.}
Fix \(k\) and keep only the \(j\) partially selected real groups when computing \(F_k\), recomputing the residue from the retained counts. Adding any omitted group cannot lower the result. Indeed, for current residue \(z\), the increment from count \(t\) is
\[
 f(z)+f(t)-f((z+t)\bmod s)=2\min\{zt,(s-z)(s-t)\}.
\]
It is nonnegative and concave in \(t\). Holding the other counts fixed, we can therefore minimize over the \(j\) partial counts by moving each to \(1\) or \(s-1\). Their sum is congruent modulo \(s\) to an integer of absolute value at most \(j\le q\le s/2\). The residue term is then at most \(j(s-j)\), so \(F_k\ge j(s-1)-j(s-j)=j(j-1)\). At most \(\binom j2\) exchanges can contribute negatively. Since \(\lambda\ge p-1\),
\begin{equation}\label{eq:q-positive}
 e_k\ge\lambda j(j-1)-h\binom j2\ge0 .
\end{equation}

\paragraph{Reading an order from scattered groups.}
For each group \(i\), including dummies, let \(\ell_i,r_i^+\) be the first and last ranks it occupies and let \(g_i=r_i^+-\ell_i+1-s\) count foreign items between them. Put \(G=\sum_i g_i\). For each \(1\le t<s\), group \(i\) contributes \(f(t)\) at its \(t\)-th item and once more for every foreign item before its next item. The first occurrences over all groups cancel the residue terms in \eqref{eq:q-cut}. Each extra occurrence costs at least \(s-1\). Thus
\begin{equation}\label{eq:q-gaps}
                         \sum_{k<N} F_k\ge(s-1)G .
\end{equation}

Order the groups by the rank \(m_i\) of their \(s/2\)-th item. Let \(m_i^0\) be its rank if we list the groups consecutively in this order, keeping their internal orders. Removing dummy groups from the group order yields \(\sigma\). We claim
\begin{equation}\label{eq:q-med}
                       \sum_i|m_i-m_i^0|\le2G .
\end{equation}
For each pair, let \(G_{ij}=G_{ji}\) count items of either group inside the span of the other. Suppose \(m_i<m_j\). At most \(G_{ij}\) items of \(j\) precede \(m_i\). If \(j\) starts later than \(i\), these items lie inside the span of \(i\). Otherwise the span of \(j\) contains the first \(s/2\) items of \(i\), whereas fewer than \(s/2\) items of \(j\) precede \(m_i\). Likewise at most \(G_{ij}\) items of \(i\) follow \(m_j\). If \(i\) ends first, these items lie inside the span of \(j\). Otherwise the span of \(i\) contains at least the last \(s/2\) items of \(j\). Each median displacement is the number of early arrivals from later groups minus the number of late arrivals from earlier groups. Summing their absolute bounds gives \eqref{eq:q-med} since \(\sum_{i<j}G_{ij}=G\).

\paragraph{Charging all possible savings.}
For a source edge with \(m_i<m_j\), the number of cuts with group \(i\) complete and group \(j\) untouched is
\[
 \max\{0,\ell_j-r_i^+\}\ge m_j-m_i-(s-1)-g_i-g_j .
\]
Indeed \(r_i^+-m_i\le s/2+g_i\) and \(m_j-\ell_j\le s/2-1+g_j\). In the consecutive order the median distances along source edges sum to at least \(s\mathcal L(\sigma)\), since removing dummy groups can only shorten them. By \eqref{eq:q-med} and the degree bound \(m_0\), replacing these medians costs at most \(2m_0G\) in total distance. The two endpoint gaps cost at most another \(m_0G\).

At most \(G\) cuts have two or more partial groups. At each such cut, the item just placed lies strictly inside the span of another partial group and counts toward \(G\). Hence all negative exchanges together cost at most \(hm_0G\). Combining the costs of fully separating the endpoints with \eqref{eq:q-gaps} gives
\begin{align}
 J:=\sum_{k<N} e_k
 &\ge h[s\mathcal L(\sigma)-m_0(s-1)]+[\lambda(s-1)-4hm_0]G
 \ \ge\ W(\mathcal L(\sigma)),\label{eq:q-sandwich}\\
 W(z)&:=h[sz-m_0(s-1)].\nonumber
\end{align}
The coefficient of \(G\) is nonnegative since \(\lambda\ge h/2\) and \(s-1\ge8m_0\). Thus the extra cost of scattering items covers any savings on the exchanged records. We can read a source order from every interleaving without assuming that an optimal AP order keeps the groups intact.

\subsection{Separating the two decision outcomes}\label{app:q-gap}

\paragraph{An order with small cost.}
For any source order \(\sigma\), put all dummy groups first and all groups consecutively. In each real group, place the reserved sets for earlier neighbors first and those for later neighbors last. Disjointness makes both choices possible. Now \(F_k=0\). For an edge at group distance \(a\), exactly \(sa-(s-1)\) cuts fully separate its ends. Any further change is confined to the last \(pm_0\) insertions in the earlier group or the first \(pm_0\) in the later group. All nonzero changes occur after rank \(T\), where \(T^2\delta_k\le1\). Thus
\[
 \Phi\le J\le W(\mathcal L(\sigma))+2hpm_0^2
          \le W(\mathcal L(\sigma))+hs/16 .
\]

\paragraph{A bound for every order.}
By \eqref{eq:q-positive}, we may replace each weight \(T^2\delta_k\) by \((T/N)^2\) to get a lower bound. For the extracted \(\sigma\), put \(L'=\mathcal L(\sigma)\). Using \eqref{eq:q-sandwich}, \(0\le W(L')\le hs\,m_0(q-1)\) and \eqref{eq:q-parameters},
\[
 \Phi\ge (1+q/K)^{-2}W(L')\ge W(L')-(2q/K)hs\,m_0(q-1)>W(L')-hs/16 .
\]
The padding has made the two costs comparable. Increasing the integer arrangement cost by one increases \(W\) by \(hs\), while the error in each direction is at most \(hs/16\).

\paragraph{Threshold and complexity.}
Choose
\[
 \tau=\frac{B_*-W(B+1/2)/T^2}{2pM}.
\]
By \eqref{eq:q-score}, smaller \(\Phi\) means larger AP. The half-step in the threshold leaves a margin of \(1/2-1/16=7/16\) of one step on each side. With \(\Delta=7hs/(32pMT^2)\), we obtain
\[
 \begin{aligned}
 \min_\sigma\mathcal L(\sigma)\le B &\ \Longrightarrow\ \text{the consecutive construction attains } A\ge\tau+\Delta,\\
 \min_\sigma\mathcal L(\sigma)\ge B+1 &\ \Longrightarrow\ \text{every order satisfies } A<\tau-\Delta .
 \end{aligned}
\]
For fixed \(p\) we can write all \(MN\) binary entries in polynomial time. The denominator \(2pMT^2 N!\) clears the constructed scores and threshold and has polynomial bit length. For an arbitrary rational threshold, a permutation is a certificate verifiable by exact evaluation of \eqref{eq:q-decoder} and cross multiplication. This proves Proposition~\ref{prop:decode}.

Computing the moments in \eqref{eq:q-decoder} from the list also takes polynomial time. An exact decoder given just these moments would return an order whose score decides the original arrangement problem.

The inverse-polynomial gap also rules out a deterministic fully polynomial-time approximation scheme unless \(\mathsf P=\mathsf{NP}\). At relative error \(hs/(8pMT^2)\), the additive loss is smaller than the gap on the yes side since \(\OPT\le1\). The gap shrinks with the instance size. It gives no constant-factor hardness bound and leaves open whether a polynomial-time learner can attain the above-threshold rate in Theorem~\ref{thm:stat}.

\end{document}

%% file: authors.tex
\newcommand{\AuthorNames}{Binhan Luo, Wenhua Nie, Ching-Wen Ma}
\newcommand{\AuthorLine}{Binhan Luo\textsuperscript{1}\qquad Wenhua Nie\textsuperscript{2}\qquad Ching-Wen Ma\textsuperscript{1,*}}
\newcommand{\AffiliationLines}{\textsuperscript{1}National Yang Ming Chiao Tung University\qquad \textsuperscript{2}National Taiwan University}
\newcommand{\ContactLine}{{\small\texttt{tarkoy.ai14@nycu.edu.tw}\quad\texttt{d13944014@ntu.edu.tw}\quad\texttt{machingwen@nycu.edu.tw}\par}{\small\textsuperscript{*}Corresponding author\par}}